\documentclass[final,twocolumn,3p,times,authoryear]{elsarticle}

\usepackage{blindtext}

\usepackage{lastpage}

\usepackage{amsmath,amssymb,graphicx,latexsym,soul,color,hyperref,setspace,mathrsfs,framed,pdflscape,xcolor,bbm,mathtools,booktabs}

\hypersetup{pdftex,colorlinks=true,linkcolor=blue,citecolor=blue,filecolor=blue,urlcolor=blue}

\newcommand\e{\mathop{{\rm e}}\nolimits}

\def\tr{{\raise0pt\hbox{$\scriptscriptstyle\top$}}}

\renewcommand{\le}{\leqslant}
\renewcommand{\ge}{\geqslant}
\newcommand{\Real}{\mathbb{R}}
\newtheorem{example}{Example}
\newtheorem{proposition}{Proposition}
\newtheorem{theorem}{Theorem}
\newtheorem{problem}[theorem]{Problem}
\newtheorem{lemma}{Lemma}
\newtheorem{corollary}{Corollary}
\newtheorem{definition}{Definition}
\newtheorem{remark}{Remark}

\numberwithin{theorem}{section}

\makeatletter
\let\c@example\c@theorem

\makeatother

\def\eop{\hfill{$\Box$}\medskip}

\def\prob{\mathbb{P}}

\journal{TBD}

\newenvironment{proof}{\paragraph{Proof}}{\hfill$\square$}

\usepackage{etoolbox,xurl}
\DeclareRobustCommand{\revision}[1]{{\color{black}\hypersetup{allcolors=black}#1}}
\newenvironment{revisionblock}
  {\par\begingroup\color{black}\hypersetup{allcolors=black}}
  {\par\endgroup}

\begin{document}

\begin{frontmatter}

\title{One-Shot Separation Theorems}

\author[1]{Bogdan Grechuk} 
\author[2,4]{Alexander N. Gorban}
\author[3]{Evgeny Mirkes}
\author[2,3]{Ivan Y. Tyukin}

\affiliation[1]{organization={School of Computing and Mathematical Sciences, University of Leicester},
            addressline={University Road}, 
            city={Leicester},
            postcode={LE1 7RH}, 
            state={},
            country={United Kingdom}}

\affiliation[2]{organization={Department of Mathematics, King's College London},
            addressline={University Road}, 
            city={London},
            postcode={WC2R 2LS}, 
            country={United Kingdom}}

\affiliation[3]{organization={Applied AI Institute},
            city={Moscow},
            postcode={121205}, 
            country={Russia}}
            
\affiliation[4]{organization={Central University},
            addressline={Gasheka str. 7}, 
            city={Moscow},
            postcode={129226}, 
            country={Russia}}

\begin{abstract}Modern AI models are routinely tasked to classify inputs
from just a handful of labeled examples or none at all. However, a theoretical justification of why a model could be expected to solve such tasks is not yet available.  We argue that a possible
mechanism explaining the phenomenon is that in appropriately high dimensions,  many
random points could in fact be linearly separable by hyperplanes that depend only
on the point being separated from the rest.  To formally assess the plausibility of this intuition  we introduce a framework of
 \emph{one-shot separability} and show that its exponential version \emph{is necessary and
sufficient} for linear separability of exponentially many i.i.d.\ samples.
We establish it for arbitrary product distributions with non-negative
components, for products of log-concave distributions with an explicit 
universal constant and an explicit distribution-agnostic formula for separating hyperplanes,
and, via the recent resolution of Bourgain's hyperplane conjecture
by Klartag and Lehec, for general log-concave distributions. We also show that one-shot
separability is learnable by deep neural networks with explicit
generalization bounds, yet, in the distribution-free setting, learning separation of exponentially many points requires exponentially many training points. If, however, one knows that the underlying data distribution is a product of isotropic log-concave distributions, a simple universal closed-form formula is given here that ensures separation of exponentially many points with high probability. The theory explains why and when zero-shot learning works and when it does not, and paves the way for better understanding of its capabilities and limitations.
\end{abstract}


\end{frontmatter}

\section{Introduction}

Recent years have been marked by the rapid growth of Artificial Intelligence systems in terms of their capabilities and reach. Examples of these new capabilities have been recognized by the 2024 Nobel Prize in Chemistry for protein structure prediction  (Demis Hassabis and John Jumper) and AI's automatic resolution of some famous mathematical conjectures \cite{alexeev2026primitive, alon2026remarks}. 
As the size of AI models grows as well as the spectrum of tasks they are intended to address, so does the demand for meticulously labeled and carefully prepared large datasets covering all possible relevant eventualities. The problem, however, is that the availability of such datasets is limited. In fact, as has been pointed out in numerous sources \cite{jones2024ai}, the ever-growing size of AI models may soon reach a point when the number of parameters in the models equals or even exceeds the number of samples available for training these models. Combined with the high costs of producing and maintaining high-quality labeled ground truth data, these put a bound on how many tasks such a model can learn in a fully supervised manner. Other pressing issues related to prior unavailability of supervisory information include the need for post-training alignment \cite{ji2023ai},  correction of inevitable errors  or vulnerabilities detected at model run-time \cite{Gorbetal2018}. Altogether, these issues call for new algorithms capable of learning new tasks from mere one or even zero samples.

To date, a large body of largely empirical work has been produced on the topic of few-, one-, and even zero-shot learning \cite{parnami2022learning}, \cite{romera2015embarrassingly}, \cite{pourpanah2022review}, \cite{vinyals2016matching}, including a  framework \cite{radford2021learning}  summarizing a host of various approaches  -- Contrastive Language Image Pretraining (CLIP). Empirical evidence demonstrates that successful recognition of a new class or a concept at runtime does not necessarily require a complete detailed specification of this task at  training. Instead, one can train an appropriate AI model to be able to match data samples or images within a batch to their textual annotations. At runtime, one just needs to define a list of words corresponding to intended ``new'' unseen labels, and the model, when presented with an image, would be able to associate the image successfully with the label without actually learning this new classification task. This remarkable phenomenon is an example of the so-called zero-shot learning, whereby an AI model at runtime solves new tasks which it was formally not trained on.

More formally, the approach can be expressed as follows. Let $z\in\mathcal{T}$ be a textual label and $u\in\mathcal{I}$ be an image. Mappings  $g:\mathcal{T}\rightarrow\Real^n$ and $f: \mathcal{I}\rightarrow\Real^n$ constitute textual and image embeddings encoding textual annotations  and images as vectors in $\Real^n$. For a new set of textual labels $Z=\{z_1,\dots,z_m\}$ and a query image $u$, CLIP-trained AI model computes inner products 
\[
(g(z_1),f(u)), \ (g(z_2),f(u)), \cdots,(g(z_m),f(u)),
\]
and associates image $u$ with its textual annotation according to the rule: $\arg \max_{z\in Z} (g(z),f(u))$. If a single new label/text, $z\in\mathcal{T}$, is given then the task of assigning this label to an image can be posed as follows: assign label $z$ to the input image $u$ if $(g(z),f(u))\geq \theta$, where $\theta\in\Real$ is some threshold. Geometrically, this process can be interpreted as determining whether a query point $f(u)$ belongs to the half-space 

\[
\{x\in\Real^n | \ (g(z),x)-\theta\geq 0\}. 
\]

We checked this intuition on a concrete instance of the open-source implementation of CLIP \cite{ilharco2021openclip}  and $10{,}000$ test images of CIFAR-100 \cite{krizhevsky2009cifar} with  corresponding textual labels ``a photo of a \{\}''   from CIFAR-100 class names, the $1{,}000$ ImageNet class names and $113{,}293$ WordNet nouns \cite{miller1995wordnet}. For every class $z$,  halfspaces $\{u:(g(z),f(u))\ge\theta\}$, $\theta\in\Real$ separate image embeddings $f(u)$ of class $z$ from the image embeddings of all other classes with ROC AUC $0.98$, on average (see Section~\ref{sec:clip-examples} for further details). CLIP learns an embedding in which, for the captions it has seen, images rank correctly against sampled alternatives. One then hopes that halfspaces of $m$ new labels will not capture each other’s representatives. However, the questions when and how this can be guaranteed, and for how many different class labels $m$ remained open to date.  

Moreover, the new scheme  has been extremely popular and successful in various domains including in medical imaging  \cite{zhao2025clip} and robotics \cite{kawaharazuka2024real}.   Yet,  empirical evidence \cite{udandarao2024no} suggests that determining mappings $g$ and $f$ may not be an easy task and may require exponentially large datasets. Moreover, the authors conclude that ``key to `zero-shot' generalization capabilities under large-scale training paradigms remains to be found.''

In this paper we address all these controversies within a unified theoretical framework of one-shot separability. In particular, we present a comprehensive theoretical justification of zero- and one-shot learning schemes, including the analysis of their generalization capabilities. 
To  achieve this, we introduce a novel theoretical framework for understanding and justification of zero- and one-shot learning. The framework  generalizes earlier work presented in \cite{GorbTyu2017,Gorbetal2018, grechuk2021general,gorban2021high,tyukin2021demystification} by  replacing simple Fisher separability with a more normative notion of one-shot separability. We show that one-shot separability of exponentially many points holds for very broad families of distributions, including those for which Fisher separability is known to fail, and those for which even linear separability has not been previously known.  This includes, for example, arbitrary log-concave distributions, as well as product distributions with identical non-negative components, no matter how heavy-tailed. 
An important feature of the proposed  one-shot separability is that it allows  constructing separating hyperplanes without precise knowledge of these distributions.  Strikingly, we found that the ability to ensure separability of exponentially large number of points for general log-concave distributions is related to the famous Bourgain hyperplane conjecture. We revealed the link in our preliminary exploratory work \cite{MR4524330}. Very recently, the conjecture has been shown to hold true \cite{MR4956618}. Using this result, we present a theory for all distributions that can be majorated by general log-concave ones. 

In addition,  we present a distribution-agnostic framework for learning one-shot separability with deep neural networks, along with generalization bounds.  We  demonstrate that one-shot separability can be learned by deep neural networks from data without any prior knowledge of the distribution from which the data are sampled. We also show that unfortunately, in distribution-free setting, learning how to separate exponentially (in dimension) large numbers of points requires exponentially large training sets. This settles the conjecture raised in \cite{udandarao2024no} that high-quality and high-capacity zero-shot models may require exponentially large training datasets.  The results enable a formal understanding  when zero-shot or one-shot learning, including within the popular CLIP and related frameworks,  may work with appropriate mathematical guarantees.

The contribution of our work is as follows (see Table~\ref{tab:roadmap} for a detailed summary). In Section \ref{sec:preliminary} we formally introduce relevant preliminary results and overview standard stochastic separation theorems. We also describe their limitations in terms of separability ``capacity'' (see e.g. Theorem \ref{th:logconcave} and Example \ref{ex:logprod}). In Section \ref{sec:one-shot:general} we formally present the overall approach, present necessary and sufficient conditions leading to one-shot separability with exponentially  large separability capacity. We also show that the latter property persists even when data  distributions change. This enables  drawing conclusions about one-shot separability of samples from families of unknown distributions using  standard distributions as relevant proxies. Motivated by these results, in Sections \ref{sec:one-shot:special}, \ref{sec:one-shot:log-concave}, \ref{sec:one-shot:general_log_concave} we analyze relevant special cases: product distributions, product log-concave, and general log-concave distributions. In Section \ref{sec:learnability} we discuss the possibility of learning one-shot separability from empirical data and without  prior knowledge of the distribution the data is sampled from, apart from the standard i.i.d. assumption on the sample.  In Section \ref{sec:all-examples} we provide illustrative examples and numerical simulations that support the theory, and Section 
\ref{sec:conclusion} concludes the paper. 
 
\begin{table}[ht]
\centering
\small
\caption{Main theoretical results. Section~\ref{sec:preliminary}
additionally surveys relevant prior work
(Theorems~\ref{th:ballknown}--\ref{th:separation}) on which our current
framework builds; these are restated as background and are not listed
here.}
\label{tab:roadmap}
\begin{tabular}{@{}llp{0.70\columnwidth}@{}}
\toprule
Result & Section & Content \\
\midrule
\multicolumn{3}{@{}l}{\textbf{I.\ Framework: characterising one-shot separability}} \\[2pt]

Thm.~\ref{th:linear-oneshot}      & \S\ref{sec:one-shot:general}
  & Exponential $\alpha$-one-shot separability is \emph{necessary and
    sufficient} for exponential $\alpha$-linear separability of i.i.d.\ samples. \\[2pt]
Prop.~\ref{prop:oneshotperturb}   & \S\ref{sec:one-shot:general}
  & Stability: one-shot separability transfers under bounded
    multiplicative perturbations of the density. \\[4pt]
\midrule
\multicolumn{3}{@{}l}{\textbf{II.\ One-Shot Separability for Families of distributions}} \\[2pt]
\multicolumn{3}{@{}l}{\quad\textit{(a) Product distributions}} \\[2pt]
Thm.~\ref{th:oneshotprodgen}         & \S\ref{sec:one-shot:special}
  & General product distributions \\[2pt]
Cor.~\ref{cor:nonneg}             & \S\ref{sec:one-shot:special}
  & Any product distribution with identical non-constant nonnegative component distribution \\[4pt]
\multicolumn{3}{@{}l}{\quad\textit{(b) Products of log-concave distributions}} \\[2pt]
Thm.~\ref{th:oneshotprod2}        & \S\ref{sec:one-shot:log-concave}
  & Uniform separability across families of product distributions. \\[2pt]
Thm.~\ref{th:logprod}             & \S\ref{sec:one-shot:log-concave}
  & Products of (possibly non-identical) log-concave distributions. \\[4pt]
\multicolumn{3}{@{}l}{\quad\textit{(c) General log-concave distributions}} \\[2pt]
Thm.~\ref{th:logconc}             & \S\ref{sec:one-shot:general_log_concave}
  & General (not necessarily product) log-concave distributions, via the
    Klartag--Lehec resolution of Bourgain's hyperplane conjecture. \\[4pt]
\midrule
\multicolumn{3}{@{}l}{\textbf{III.\ Distribution-free learnability}} \\[2pt]
Thm.~\ref{thm:learning_one_shot},   & \S\ref{sec:learnability}
  & In the distribution-free setting, one-shot separability is learnable
    by deep neural networks with explicit generalization bounds. \\
Thm. \ref{thm:lower_bound_one_shot} & \S\ref{sec:learnability}
  & In the distribution-free setting, guaranteed one-shot separability requires exponentially many training points\\
\bottomrule
\end{tabular}
\end{table}

\section{Preliminary results and prior work}\label{sec:preliminary}
\subsection{Linear and Fisher separability}

Let $(\cdot,\cdot)$ denote the standard scalar product in ${\mathbb R}^n$.

\begin{definition}
A finite set $\boldsymbol{F} \subset \mathbb{R}^n$ is called {Fisher separable with threshold} $\alpha \in (0, 1]$, or $\alpha$-Fisher separable, if inequality 
$$
(X,Y) < \alpha (X,X) 
$$
holds for all $X, Y \in \boldsymbol{F}$ such that $X \ne Y$. $1$-Fisher separable sets will be called simply {Fisher-separable}.
\end{definition}

\begin{definition}\label{def:linsep}
A point $X \in \mathbb{R}^n$ is {linearly separable} from a set $\boldsymbol{Y} \subset \mathbb{R}^n$ if there exists a closed  half-space $\boldsymbol{H} \subset \mathbb{R}^n$ such that $X \in \boldsymbol{H}$ and $\boldsymbol{Y} \cap \boldsymbol{H} = \emptyset$. A set $\boldsymbol{S} \subset \mathbb{R}^n$ is \emph{linearly separable} if each $X \in \boldsymbol{S}$ is linearly separable from $\boldsymbol{S} \setminus \{X\}$.
\end{definition}

The hyperplane separation theorem implies that a finite set $\boldsymbol{S}$ is linearly separable if and only if each point $X \in \boldsymbol{S}$ lies outside of the convex hull of all other points.

It is obvious from the definitions that any Fisher-separable set is linearly separable, but not vice versa.

We next introduce the notion of linear separability with threshold.

\begin{definition}\label{def:linsepth}
A set (or multiset) $\boldsymbol{S} \subset \mathbb{R}^n$ is {linearly separable with threshold} $\alpha \in (0, 1]$, or $\alpha$-linearly separable, if for each $X \in \boldsymbol{S}$ point $\alpha X$ is linearly separable from $\boldsymbol{S} \setminus \{X\}$.
\end{definition}

We next list the following easy observations.
\begin{itemize}
\item A set $\boldsymbol{S} \subset \mathbb{R}^n$ is linearly separable if and only if it is $1$-linearly separable.
\item The notion of linear separability is invariant under invertible affine transformations, e.g. under rigid motions and scaling. In contrast, for any $\alpha \in (0,1)$, the notion of $\alpha$-linear separability is invariant under invertible linear transformations but not under rigid motions, because the position of the coordinate centre matters. The $\alpha$-Fisher separability for any $\alpha \in (0,1]$ is invariant under positive scalar rescalings, but not under arbitrary invertible linear transformations.
\item If the coordinate centre is outside the convex hull of $\boldsymbol{S}$, Definition \ref{def:linsepth} becomes non-interesting, because every such $\boldsymbol{S}$ is $\alpha$-linearly separable with sufficiently small $\alpha$.
\item In contrast, if the coordinate centre is inside the convex hull of $\boldsymbol{S}$, the notion of $\alpha$-linear separability becomes monotone in $\alpha$: if $\boldsymbol{S} \subset \mathbb{R}^n$ is $\alpha_0$-linearly separable for some $\alpha_0 \in (0, 1]$, then it is $\alpha$-linearly separable for every $\alpha_0 \leq \alpha \leq 1$. In particular, $\alpha$-linearly separability with any threshold $\alpha \in (0, 1]$ implies linear separability in Definition \ref{def:linsep}. 
\item For any $\alpha \in (0, 1]$, $\alpha$-Fisher separability implies $\alpha$-linearly separability with the same threshold, but not vice versa.

\item  For all practical purposes one typically works with centred data, in which case the centre of the data naturally constitutes the  coordinate centre, i.e. the origin. 
\end{itemize}

\subsection{A brief overview of stochastic separation theorems}

The simplest examples of stochastic separation theorems describe separation properties of i.i.d. (independent identically distributed) points from simple distributions, such as the uniform distribution in a ball or standard normal distribution.

\begin{theorem}\label{th:ballknown} \cite[Theorem 2, Corollary 6]{grechuk2021general} 
Assume that positive integers $m,n$ and real numbers $\alpha,\delta$ satisfy either
$$
m < \sqrt{2\delta} (2\alpha)^{n/2}, \quad \alpha\in(1/2,1], \quad \delta>0
$$
or
$$
\begin{array}{l}
m \leq \sqrt[4]{2\pi} \sqrt{\delta \alpha (1 - 2\alpha^2)}\frac{n - 3}{n^{3/4}} \left(\frac{1}{1 - \alpha^2}\right)^{\frac{n+3}{4}},\\
 n>3, \quad \alpha \in \left(0, \frac{1}{\sqrt{2}}\right), \quad \delta>0.
\end{array}
$$
Then the set of $m$ i.i.d. points uniformly distributed in the (unit) ball ${\mathbb B}_n \subset {\mathbb R}^n$ is $\alpha$-Fisher separable with probability greater than $1-\delta$.
\end{theorem}

\begin{theorem}\label{th:normalknown} \cite[Corollary 5]{grechuk2021general} 
For any $\delta>0$, any $\alpha\in(0,1]$, and any positive integers $m,n$ such that
\begin{equation}\label{eq:normalknown}
m < \sqrt[4]{\frac{2\pi n \alpha^2 \delta^2}{1 + \alpha^2}} \left(1 + \alpha^2\right)^{n/4}
\end{equation}
the set of $m$ i.i.d. points from the standard normal distribution in ${\mathbb R}^n$ is $\alpha$-Fisher separable with probability greater than $1-\delta$.
\end{theorem}

Uniform distribution in a ball and standard normal distribution are examples of rotation invariant log-concave distributions. We say that a distribution with density $\rho:{\mathbb R}^n \to [0,\infty)$ is \emph{log-concave}, if set 
$$
\boldsymbol{D}=\{Z\in{\mathbb R}^n \,|\, \rho(Z)>0\}
$$ 
is convex and $g(Z)=-\log(\rho(Z))$ is a convex function on $\boldsymbol{D}$. We say that a distribution is rotation invariant if
\begin{equation}\label{eq:sphinv}
\rho(X)=C_n\hat{\rho}(||X||), \quad \forall X \in {\mathbb R}^n 
\end{equation} 
for some function $\hat{\rho}:{\mathbb R}_+ \to {\mathbb R}_+$, where $||X||$ is the Euclidean norm of $X$, and the factor $C_n$ is selected such that the density integrates to $1$. 

\begin{theorem}\label{th:rotinvgen} \cite[Theorem 17]{grechuk2021general} 
Let $\delta > 0$, $\alpha \in \left(\frac{1}{2}, 1\right]$. If
$$
m < \sqrt{\frac{\delta}{2}} \exp\left( \frac{n (2\alpha - 1)^2}{8(2\alpha + 1)^2} \right), 
$$
then the set of $m$ i.i.d. random points from any rotation invariant log-concave distribution in $\mathbb{R}^n$ is $\alpha$-Fisher separable with probability greater than $1 - \delta$.
\end{theorem}

In the special case $\alpha=1$, we also have the following result.

\begin{theorem}\label{th:rotinv} \cite[Theorem 17, Corollary 8]{grechuk2021general} 
For any $\delta>0$, and any positive integers $m,n$ satisfying either
\begin{equation}\label{eq:salpha1}
m < \sqrt{\frac{\delta}{2}} \exp\left(\frac{n}{72}\right),  \quad 1\leq n 
\end{equation}
or 
\begin{equation}\label{eq:alpha1}
m < \sqrt{\delta} \exp\left(0.07 n\right), \quad 1 \leq n \leq 4000, 
\end{equation}
the set of $m$ i.i.d. points from any rotation invariant log-concave distribution in ${\mathbb R}^n$ is Fisher separable with probability greater than $1-\delta$.
\end{theorem}

Another important sub-family of log-concave distributions are isotropic strongly log-concave distributions. We say that density $\rho$ is whitened, or \emph{isotropic}, if ${\mathbb E}[X]=0$, and the covariance matrix ${\mathbb E}[XX^T]$ is the identity matrix. This is equivalent \cite[Lemma 3.2.3]{MR3837109} to ${\mathbb E}[X]=0$ and
\begin{equation}\label{eq:isot}
{\mathbb E}[({X},\theta)^2]=1\quad\quad \forall \theta \in \mathbb{S}^{n-1},
\end{equation}
where $\mathbb{S}^{n-1}$ is the unit sphere in ${\mathbb R}^n$, ${\mathbb E}$ denotes the expectation, and $(\cdot,\cdot)$ is the scalar product. We say that $\rho:{\mathbb R}^n \to [0,\infty)$ is strongly log-concave with constant $\gamma>0$, or $\gamma$-SLC in short, if $g(Z)=-\log(\rho(Z))$ is strongly convex, that is, $g(Z)-\frac{\gamma}{2}||Z||^2$ is a convex function on $\boldsymbol{D}$.

\begin{theorem}\label{th:explstrong} \cite[Theorem 8]{grechuk2021general}
For any $\delta>0$, $\alpha\in(0,1]$, $\gamma>0$ and any positive integers $m,n$ satisfying
$$
m < \sqrt{\frac{\delta}{2}} \exp\left(\frac{\alpha^2(\gamma n - 1)}{4(1+\alpha)^2}\right), 
$$
the set of $m$ i.i.d. points from any isotropic $\gamma$-SLC distribution in ${\mathbb R}^n$ is $\alpha$-Fisher separable with probability greater than $1-\delta$.
\end{theorem}

One more important family of distributions is the product distributions, the simplest example is the uniform distribution in the unit cube.

\begin{theorem}\label{cor:unifcube} \cite[Corollary 13]{grechuk2021general}
For any $\delta>0$, $\alpha\in(0,1]$, and any positive integers $m,n$ such that
\begin{equation}\label{eq:unifcube}
m < \sqrt{\delta}\exp\left(\gamma(\alpha) n\right), 
\end{equation}
where
$$
\gamma(\alpha) = \frac{1}{2} \sup_{\lambda \geq 0} \left( -\log \left[ \int_{-1/2}^{1/2} \int_{-1/2}^{1/2} e^{\lambda(xy - \alpha x^2)} \, dx \, dy \right] \right)
$$
the set of $m$ i.i.d. points from the uniform distribution in the centred $n$-dimensional cube $[-1/2,1/2]^n$ is $\alpha$-Fisher separable with probability greater than $1-\delta$.
\end{theorem}

The constant $\gamma(\alpha)$ in Theorem \ref{cor:unifcube} is easy to compute numerically. For example, $\gamma(1)=0.23319...$. 

In all examples above, $m$ is allowed to grow exponentially fast with $n$, and this is crucial for applications. However, Fisher separability for general isotropic log-concave distributions holds only if $m$ grows much slower with $n$.

\begin{theorem}\label{th:logconcave} \cite[Corollary 2]{Gorbetal2018}
For any $\delta>0$, there exist constants $a>0$ and $b>0$ depending only on $\delta$, such that for any positive integers $m,n$ such that
\begin{equation}\label{eq:logknown}
m \leq a e^{b\sqrt{n}},
\end{equation}
the set of $m$ i.i.d. points from an isotropic log-concave distribution in ${\mathbb R}^n$ is Fisher separable with probability greater than $1-\delta$.
\end{theorem}

The following Example demonstrates that $\sqrt{n}$ in \eqref{eq:logknown} cannot be replaced by $n^{0.5+\epsilon}$ for any $\epsilon>0$, even if points are selected from a product distribution with identical log-concave components.

\begin{example}\label{ex:logprod} \cite[Example 4]{grechuk2021general}
Let $||X||_1 = \sum_{i=1}^n|x_i|$ denote the $l_1$ norm of $X=(x_1,x_2,\dots,x_n) \in {\mathbb R}^n$. Let points $X_1, \dots, X_m$ be i.i.d. points from (isotropic log-concave) distribution in ${\mathbb R}^n$ with density
$$
\rho(X)=2^{-n/2}e^{-\sqrt{2}||X||_1}.
$$
For any $\alpha\in(0,1]$, $a>0$, $b>0$, and $\epsilon>0$, if
\begin{equation}\label{eq:mbig}
m \geq a \exp\left(b\cdot n^{0.5+\epsilon}\right),
\end{equation}
then set $\{X_1, \ldots , X_m\}$ is not $\alpha$-Fisher separable with probability tending to $1$ as $n\to\infty$.
\end{example}

Example \ref{ex:logprod} shows a significant limitation of Fisher separability.

If we consider general linear separability, the following result is well-known. Consider a  \emph{two-parameter family} of distributions, one for each pair of positive integers $m$ and $n$. 

\begin{definition}\label{Def:SmAC} \cite{Gorbetal2018}
The joint distribution of points $X_1, X_2, \dots, X_m$ in ${\mathbb R}^n$ has SmAC property if there exist constants $\epsilon>0$, $A>0$, and {$B\in(0,1)$}, such that for every positive integer $n$, any convex set $\boldsymbol{S} \subset {\mathbb R}^n$ such that
$$
\frac{\text{Vol}(\boldsymbol{S})}{\text{Vol}({\mathbb{B}}_n)} \leq \epsilon^n,
$$
any index $i\in\{1,2,\dots,m\}$, and any points $Y_1, \dots, Y_{i-1}, Y_{i+1}, \dots, Y_m$ in ${\mathbb R}^n$,
we have
{\begin{equation}\label{eq:condstar}
\prob(X_i \in {\mathbb{B}}_n \setminus \boldsymbol{S}\, | \, X_j= Y_j, \forall j \neq i) \geq 1-A B^n.
\end{equation}}
\end{definition}

\begin{theorem}\label{th:separation} \cite{Gorbetal2018}
Let $\{X_1, \ldots , X_m\}$ be a set of random points in ${\mathbb R}^n$ from a distribution that has SmAC property. Let $\delta\in(0,1)$ be fixed. Then there exist constants $a>0$ and $d>1$ such that if $m<ad^n$ then points $\{X_1, \ldots , X_m\}$ are linearly separable with probability greater than $1-\delta$.
\end{theorem}

The SmAC property is very general, but it still requires that tails decay about as fast as they do for normal distribution. In particular, SmAC property fails in Example \ref{ex:logprod}, and, before this work, it was not known whether exponentially many points from the distribution in Example \ref{ex:logprod} are linearly separable. In this work we show that they are, and, moreover, they have a much stronger property of one-shot separability.

\section{One-shot separability}\label{sec:one-shot:general}

Under the SmAC condition, exponentially many random points $X_1, \dots, X_m$ in ${\mathbb R}^n$ are linearly separable. This means that for each $i\in\{1,\dots,m\}$, there exists a hyperplane $\boldsymbol{H}_i$ passing through $X_i$ such that all other points are on the same side of $\boldsymbol{H}_i$. Any hyperplane $\boldsymbol{H}$ in $\Real^n$ can be presented as the set $\boldsymbol{H}=\left\{X\in\Real^n\,:\, (X,c) = 1-v \right\}$, where $c=(c_1,\ldots,c_n)$ and $v$  are some appropriately chosen parameters. If $(x_{j1}, \dots, x_{jn})$ are the coordinates of point $X_j$, $j=1,\dots,m$, then the equation of $\boldsymbol{H}$ can be found through solving the following  quadratic program 
\begin{eqnarray}\label{eq:findH}
& & \min\limits_{c_1, \dots, c_n,v} (\|c\|^2+v^2), \quad \text{subject to}  \\
& & \sum_{k=1}^n c_k x_{jk} + v \leq - 1, \ \quad j\neq i; \quad \sum_{k=1}^n c_k x_{ik} + v =  1. \nonumber
\end{eqnarray}
If $c^*=(c^*_1, \dots, c^*_n), v^\ast$ is the solution to \eqref{eq:findH}, then 
$$
\boldsymbol{H} = \left\{(x_1, \dots, x_n) \in {\mathbb R}^n \,:\, 1-v^\ast = \sum_{k=1}^n c^*_k x_{k} \right\}.
$$

The above programme is essentially equivalent to finding a support vector machine (SVM) classifier separating $X_i$ from all other points \cite{boser1992training}. The worst-case computational complexity of solving this problem is $O(\max(n+1,m)\min(n+1,m)^2)$ \cite{MR2309267}.
Given that $m$ might be exponentially large in $n$, the worst-case complexity may grow exponentially with $n$. In addition, solving (\ref{eq:findH}) requires full knowledge of all points $X_j$, $j=1,\dots,m$, which may not be the case in the task of {\it correcting AI errors}. In this context, $X_i$ represents the already detected AI ``error'', while $X_j$, $j\neq i$ stand for ``correct or expected'' past and, possibly, future AI behaviour, and are therefore typically unavailable. 
The question, therefore, is: how to construct $\boldsymbol{H}$ separating $X_i$ from the remaining points without knowing their positions?

The idea is very simple: if we know only the probability distribution and the position of point $X$ but not the positions of other points, let us select the hyperplane going through $X$ that divides ${\mathbb R}^n$ into maximally unequal parts with respect to the probability distribution. Then there is a hope that with high probability all other points happen to be in the ``large'' part. 

More formally, let ${\mathbb P}_n$ be an arbitrary probability measure in ${\mathbb R}^n$. Let $X\in{\mathbb R}^n$ be an arbitrary point. Let ${\mathbb H}_X$ be the set of closed halfspaces of ${\mathbb R}^n$ whose boundary contains $X$. Let $\phi({\mathbb P}_n, X)$ be the Tukey's halfspace depth \cite{tukey1975mathematics,MR1731769} defined as
\begin{equation}\label{eq:oneshotphi}
\phi({\mathbb P}_n, X) := \inf_{\boldsymbol{H} \in {\mathbb H}_X} {\mathbb P}_n(\boldsymbol{H}). 
\end{equation}
The map $X \to \phi({\mathbb P}_n, X)$ is upper-semicontinuous and hence measurable \cite[Proposition~4]{MR1731769}.

If there exists a minimizer $\boldsymbol{H}^*(X)$ in \eqref{eq:oneshotphi}, then the boundary of $\boldsymbol{H}^*(X)$ is a desired hyperplane going through $X$ that divides ${\mathbb P}_n$ into maximally unequal parts. The problem, however, is that a minimizer in \eqref{eq:oneshotphi} may not exist: while half-spaces $\boldsymbol{H} \in {\mathbb H}_X$ can be parametrized by unit vectors $u$ orthogonal to $\boldsymbol{H}$ whose domain is the unit sphere, which is a compact set, the map sending $u$ into  ${\mathbb P}_n(\boldsymbol{H}(u))$ may be discontinuous and not achieving its infimum, see \cite[Remark 1]{MR1731769}. Moreover, even if the infimum in \eqref{eq:oneshotphi} is achieved, the minimizer may not be unique, and its computation may still be possible only approximately. Practically, all we may have is a fixed accuracy parameter $\epsilon\geq 0$ and a measurable map ${\boldsymbol{F}_\epsilon}$ that, on input $X\in{\mathbb R}^n$, returns a halfspace $\boldsymbol{H} = {\boldsymbol{F}_\epsilon}(X) \in {\mathbb H}_X$ such that ${\mathbb P}_n(\boldsymbol{H}) \leq \phi({\mathbb P}_n, X) + \epsilon$. We will call ${\boldsymbol{F}_\epsilon}$ a \emph{halfspace-map}. 
We remark that a halfspace-map may or may not exist for $\epsilon=0$, but it always exists\footnote{This follows from the standard measurable selection theorems surveyed in \cite{MR577971}.} for any $\epsilon>0$.

Now, interpret $X$ as a random variable distributed according to ${\mathbb P}_n$, and, for every $\alpha\in(0,1]$, denote 
\begin{equation}\label{eq:expected_separability_error}
c({\mathbb P}_n, \alpha) := {\mathbb E}[\phi({\mathbb P}_n, \alpha X)].
\end{equation}

\begin{proposition}\label{prop:oneshot}
Let ${\mathbb P}_n$ be a probability measure in ${\mathbb R}^n$, $\delta\in(0,1)$, $\alpha\in(0,1]$, let $m$ be a positive integer satisfying 
\begin{equation}\label{eq:mbound}
	m^2 c({\mathbb P}_n, \alpha) < \delta,
\end{equation} 
let ${\boldsymbol{F}_\epsilon}$ be any halfspace-map with $0\leq \epsilon < \frac{\delta}{m^2}-c({\mathbb P}_n,\alpha)$,  
and let $\boldsymbol{S}=\{X_1, \dots, X_m\}$ be i.i.d. points\footnote{We remark that $\boldsymbol{S}$ is a multiset, not set; if ${\mathbb P}_n$ has atoms, some points may coincide with non-zero probability.} from ${\mathbb P}_n$.
Then, with probability greater than $1-\delta$, each point $\alpha X_i$ can be separated from all other points $\boldsymbol{S} \setminus \{X_i\}$ by the boundary hyperplane of ${\boldsymbol{F}_\epsilon}(\alpha X_i)$. 
In particular, points $X_1, \dots, X_m$ are $\alpha$-linearly separable.
\end{proposition} 
\begin{proof}
	For any $i\neq j$, let $A_{ij}$ be the event that
	$
	X_j\in {\boldsymbol{F}_\epsilon}(\alpha X_i),
	$
	and let $I_{ij}$ be the corresponding indicator function. Since
	$X_j$ is independent of $X_i$, we have
	$$
    \begin{array}{l}
		{\mathbb P}(A_{ij}) = {\mathbb E}[I_{ij}] = {\mathbb E}\bigl[{\mathbb E}[I_{ij}\mid X_i]\bigr] \notag =
		{\mathbb E}\bigl[{\mathbb P}_n({\boldsymbol{F}_\epsilon}(\alpha X_i))\bigr] \notag \\
        \leq
		{\mathbb E}\bigl[\phi({\mathbb P}_n,\alpha X_i)+\epsilon\bigr] \notag = c({\mathbb P}_n,\alpha)+\epsilon.
    \end{array}
	$$
	There are fewer than $m^2$ ordered pairs $(i,j)$ with $i\neq j$. Hence, by the union bound,
	\[
	{\mathbb P}\left(\bigcup_{i\neq j} A_{ij}\right) \leq m^2\bigl(c({\mathbb P}_n,\alpha)+\epsilon\bigr) < \delta.
	\]
	Therefore, with probability greater than $1-\delta$, none of the events $A_{ij}$ occurs. On this event, for every $i$, the halfspace ${\boldsymbol{F}_\epsilon}(\alpha X_i)$ contains $\alpha X_i$ and contains none of the points $X_j$, $j\neq i$. Hence the boundary hyperplane of ${\boldsymbol{F}_\epsilon}(\alpha X_i)$ separates $\alpha X_i$ from all points $X_j$, $j\neq i$. Thus the sample is $\alpha$-linearly separable.
\end{proof}

Proposition \ref{prop:oneshot} motivates the following definitions.

\begin{definition}\label{def:oneshotiid}
Let ${\mathbb P}=\{{\mathbb P}_1, \dots, {\mathbb P}_n, \dots\}$ be a family of probability measures, where ${\mathbb P}_n$ is the probability measure on ${\mathbb R}^n$, and let $\alpha\in(0,1]$. We say that ${\mathbb P}$ has exponential one-shot separability with threshold $\alpha$, or exponential $\alpha$-one-shot separability, if 
\begin{equation}\label{eq:oneshotiid}
c({\mathbb P}_n,\alpha) \leq a_{{\mathbb P},\alpha}(c_{{\mathbb P},\alpha})^n, \quad n=1,2,\dots
\end{equation}
for some constants $0<a_{{\mathbb P},\alpha}<\infty$, $c_{{\mathbb P},\alpha} \in (0,1)$.
\end{definition}

If $\alpha=1$, exponential $1$-one-shot separability will be called just ``exponential one-shot separability''.

Condition \eqref{eq:oneshotiid} in Definition \ref{def:oneshotiid} can be replaced by an equivalent condition that there exists $q\in (0,1)$ and a polynomial $Q(n)$ with positive leading term such that
\begin{equation}\label{eq:oneshotiidpol}
	c({\mathbb P}_n,\alpha) \leq Q(n) q^n, \quad n=1,2,\dots.
\end{equation}
Indeed, if \eqref{eq:oneshotiid} holds, then \eqref{eq:oneshotiidpol} is true with $Q(n)=a_{{\mathbb P},\alpha}$ and $q=c_{{\mathbb P},\alpha}$, while if \eqref{eq:oneshotiidpol} holds, then \eqref{eq:oneshotiid} is true for $c_{{\mathbb P},\alpha}=q+\epsilon$ for any $0<\epsilon<1-q$ and sufficiently large $a_{{\mathbb P},\alpha}$.  

Further, by the root-test characterization of exponential decay, family ${\mathbb P}$ has exponential $\alpha$-one-shot separability if and only if quantity
\begin{equation}\label{eq:oneshot_optimal}
	c^*_{{\mathbb P},\alpha} := \limsup_{n \to \infty} c({\mathbb P}_n,\alpha)^{1/n}
\end{equation}
satisfies
$$
c^*_{{\mathbb P},\alpha} <1.
$$
When this condition holds, $c^*_{{\mathbb P},\alpha}$ is the infimum of all exponents $c_{{\mathbb P},\alpha}$ satisfying \eqref{eq:oneshotiid} for some $a_{{\mathbb P},\alpha}<\infty$. Motivated by this, we will call constant $c^*_{{\mathbb P},\alpha}$ \emph{the optimal one-shot separability exponent}.

The quantity $c({\mathbb P}_n,\alpha)$, and consequently exponential one-shot separability with threshold $\alpha$, is invariant under invertible linear transformations for every $\alpha\in(0,1]$. It is invariant under invertible affine transformations when $\alpha=1$ \cite[Remark~1]{MR1731769}. For $\alpha<1$, however, it is not invariant under translations.


If family ${\mathbb P}$ satisfies Definition \ref{def:oneshotiid} for some $\alpha\in(0,1]$, then, by Proposition \ref{prop:oneshot}, $m$ i.i.d. points from ${\mathbb P}_n$ are $\alpha$-linearly separable with probability greater than $1-\delta$ provided that
$$
m < \sqrt{\frac{\delta}{a_{{\mathbb P},\alpha}}} \left(\frac{1}{\sqrt{c_{{\mathbb P},\alpha}}}\right)^n.
$$  
Because $c_{{\mathbb P},\alpha}<1$, we have $\frac{1}{\sqrt{c_{{\mathbb P},\alpha}}}>1$, hence the growth of $m$ is exponential in $n$. 

We next prove the converse to Proposition \ref{prop:oneshot}, which states that if $c({\mathbb P}_n,\alpha)$ decays slower than exponentially in $n$, then $\alpha$-linear separability of exponentially many points is impossible.

\begin{proposition}\label{prop:subexp}
    Let ${\mathbb P}=\{{\mathbb P}_1, \dots, {\mathbb P}_n, \dots\}$ be a family of probability measures, where ${\mathbb P}_n$ is the probability measure on ${\mathbb R}^n$, and let $\alpha\in(0,1]$. 
	Assume that $c({\mathbb P}_n,\alpha)>0$ for all $n\geq 1$ and that
	\[
	\log \frac{1}{c({\mathbb P}_n,\alpha)}=o(n).
	\]
	Then there is a sequence $m_n=e^{o(n)}$ such that an i.i.d. sample of size $m_n$ from ${\mathbb P}_n$ fails to be $\alpha$-linearly separable with probability tending to $1$ as $n \to \infty$.
	In fact, we can choose
	\[
	m_n:=\left\lceil \frac{6n}{c({\mathbb P}_n,\alpha)}\right\rceil+1,
	\]
	where $\left\lceil z\right\rceil$ denotes the smallest integer $k$ satisfying $k\geq z$.
\end{proposition}
\begin{proof}
 Let $m\geq 3n+1$, and let $(X_1,\dots,X_m)$ be i.i.d. sample from ${\mathbb P}_n$. Let $L_{n,m}^{(\alpha)}$ be the event that the sample $(X_1,\dots,X_m)$ is $\alpha$-linearly separable.

 Select any $t\in(0,1]$ satisfying $m-1\geq \frac{3n}{t}$. Define the events
 \[
 G_i(t):=\bigl\{\phi({\mathbb P}_n,\alpha X_i)\ge t\bigr\},
 \ 
 V_i:=\bigl\{\alpha X_i\notin \text{conv}\{X_j:j\neq i\}\bigr\}.
 \]
 Because the $X_i$ are identically distributed, the probability
 \[
 p_{n,\alpha}(t):= {\mathbb P}(G_i(t)) = {\mathbb P}_{X\sim{\mathbb P}_n} \{\phi({\mathbb P}_n,\alpha X)\geq t\}
 \]
 is independent of $i$.
 Since $L_{n,m}^{(\alpha)}=\bigcap_{i=1}^m V_i$, we have the set inclusion
 \[
 L_{n,m}^{(\alpha)}
 \subseteq
 \bigcap_{i=1}^m G_i(t)^c
 \;\cup\;
 \bigcup_{i=1}^m\bigl(G_i(t)\cap V_i\bigr).
 \]
 Therefore,
 \begin{equation}\label{eq:decomp}
 	{\mathbb P}\bigl(L_{n,m}^{(\alpha)}\bigr)
 	\le
 	{\mathbb P}\Bigl(\bigcap_{i=1}^m G_i(t)^c\Bigr)
 	+
 	\sum_{i=1}^m {\mathbb P}\bigl(G_i(t)\cap V_i\bigr).
 \end{equation}
 The first term equals $(1-p_{n,\alpha}(t))^m$ because the events $G_i(t)$ are independent.
 
 Fix $i$. Conditionally on $X_i=x$, the remaining variables $(X_j)_{j\neq i}$ are still i.i.d.
 with law ${\mathbb P}_n$. If $x$ satisfies $\phi({\mathbb P}_n,\alpha x)\ge t$, then 
 \[
 m-1\ge \frac{3n}{t}\ge \frac{3n}{\phi({\mathbb P}_n,\alpha x)}.
 \]
 and \cite[Theorem 14]{MR4556280} implies that
 \[
 {\mathbb P}\bigl(\alpha x\in\text{conv}\{X_j:j\neq i\}\mid X_i=x\bigr)>1-2^{-n}.
 \]
 Equivalently,
 \[
 {\mathbb P}\bigl(V_i\mid X_i=x\bigr)<2^{-n}
 \qquad\text{whenever }\phi({\mathbb P}_n,\alpha x)\ge t.
 \]
 Hence
 \[
 {\mathbb P}\bigl(G_i(t)\cap V_i\bigr)
 =
 {\mathbb E}\Bigl[\mathbf 1_{G_i(t)}{\mathbb P}\bigl(V_i\mid X_i\bigr)\Bigr]
 \le 2^{-n}.
 \]
 Substituting this into~\eqref{eq:decomp} proves that
 \begin{equation}\label{eq:lnmmainbound}
 {\mathbb P}\bigl(L_{n,m}^{(\alpha)}\bigr)
 \le
 \bigl(1-p_{n,\alpha}(t)\bigr)^m + m2^{-n}.
 \end{equation}

  Recall that $c({\mathbb P}_n,\alpha):={\mathbb E}\,\phi({\mathbb P}_n,\alpha X)$, where $X$ is selected from ${\mathbb P}_n$. Put
  $Z:=\phi({\mathbb P}_n,\alpha X)$ and $p:={\mathbb P}\bigl(Z\ge c({\mathbb P}_n,\alpha)/2\bigr)$. 
  Since $0\le Z\le 1$ and ${\mathbb E} Z=c({\mathbb P}_n,\alpha)$,
  \[
  c({\mathbb P}_n,\alpha)
  ={\mathbb E} Z
  \le \frac{c({\mathbb P}_n,\alpha)}{2}(1-p)+1\cdot p,
  \]
  so
  \[
  p\ge \frac{c({\mathbb P}_n,\alpha)}{2-c({\mathbb P}_n,\alpha)}\ge \frac{c({\mathbb P}_n,\alpha)}{2}.
  \]
  Therefore
  \[
  \bigl(1-p\bigr)^m\le \left(1-\frac{c({\mathbb P}_n,\alpha)}2\right)^m
  \le \exp\!\left(-\frac{m c({\mathbb P}_n,\alpha)}2\right),
  \]
  Applying \eqref{eq:lnmmainbound} with $t=c({\mathbb P}_n,\alpha)/2$, we obtain
  $$
  {\mathbb P}\bigl(L_{n,m}^{(\alpha)}\bigr) \le (1-p)^m + m2^{-n} \le \exp\!\left(-\frac{m c({\mathbb P}_n,\alpha)}{2}\right)+m2^{-n},
  $$
  provided that $m-1 \geq \frac{3n}{t} = \frac{6 n}{c({\mathbb P}_n,\alpha)}$. 
  Applying this with $m=m_n$, we obtain
\[
{\mathbb P}\bigl(L_{n,m_n}^{(\alpha)}\bigr)
\le
\exp\!\left(-\frac{m_n c({\mathbb P}_n,\alpha)}2\right)+m_n2^{-n}.
\]
Since $m_n c({\mathbb P}_n,\alpha)\ge 6n$, the first term is at most $e^{-3n}$ and therefore tends to
$0$.

Also, $
\log m_n
\le \log\!\left(2+\frac{6n}{c({\mathbb P}_n,\alpha)}\right)
= O\!\left(\log n+\log\frac{1}{c({\mathbb P}_n,\alpha)}\right)
=o(n)$.
Hence $m_n=e^{o(n)}$, and
\[
m_n2^{-n}=\exp\bigl(\log m_n-n\log 2\bigr)\longrightarrow 0.
\]
Therefore ${\mathbb P}(L_{n,m_n}^{(\alpha)})\to 0$. 
\end{proof}

Propositions \ref{prop:oneshot} and \ref{prop:subexp} imply that the exponential $\alpha$-one-shot separability in Definition \ref{def:oneshotiid} is 
a necessary and sufficient condition for $\alpha$-linear separability of exponentially many points. 

\begin{theorem}\label{th:linear-oneshot} 
Let ${\mathbb P}=\{{\mathbb P}_1, \dots, {\mathbb P}_n, \dots\}$ be a family of probability measures, where ${\mathbb P}_n$ is the probability measure on ${\mathbb R}^n$, and let $\alpha\in(0,1]$. Then the following statements are equivalent.
\begin{itemize}
    \item[(i)] ${\mathbb P}$ admits exponential $\alpha$-one-shot separability, as in Definition \ref{def:oneshotiid};
    \item[(ii)] there exists a constant $b>1$ such that, for every $\delta\in(0,1)$, there exists a constant $a_\delta>0$ such that if $n\geq 1$ and $m<a_\delta b^n$ then $m$ i.i.d. points from ${\mathbb P}_n$ are $\alpha$-linearly separable with probability at least $1-\delta$.
\end{itemize}
\end{theorem}
\begin{proof}
By Proposition \ref{prop:oneshot}, (i) implies (ii). Conversely, assume that (i) fails. Put $c_n:=c({\mathbb P}_n,\alpha)$. Since (i) fails, we have $c^*_{{\mathbb P},\alpha}=1$, and therefore there exists an increasing sequence $n_k\to\infty$ such that $c_{n_k}>0$ for all $k$, and
\[
c_{n_k}^{1/n_k}\to 1, \qquad\text{equivalently}\qquad \log(1/c_{n_k})=o(n_k).
\]
Applying the proof of Proposition~\ref{prop:subexp} along this subsequence, we obtain integers $m_k=e^{o(n_k)}$ such that the success probability for $\alpha$-linear separability tends to $0$.

Now fix any $b>1$ and any $a_\delta>0$. Since $m_k=e^{o(n_k)}$, eventually
\[
m_k<a_\delta b^{n_k}.
\]
Taking, for instance, $\delta=1/2$, this contradicts statement (ii), because (ii) would require success probability at least $1/2$ for all sufficiently large $k$.	
\end{proof}

We next introduce an algorithmic version of Definition \ref{def:oneshotiid}. 

\begin{definition} 
	We say that ${\mathbb P}$ admits exponential $\alpha$-one-shot separability algorithmically, if there is an algorithm $\mathcal{A}$ that, given $n$ and $X \in {\mathbb R}^n$, outputs measurable $\mathcal{A}(n, X)\in\mathbb{H}_X$ such that 
\[
{\mathbb E}_{X \sim {\mathbb P}_n}[{\mathbb P}_n(\mathcal{A}(n,\alpha X))]\leq a_{{\mathbb P},\alpha}(c_{{\mathbb P},\alpha})^n
\]
for some constants $0<a_{{\mathbb P},\alpha}<\infty$, $c_{{\mathbb P},\alpha} \in (0,1)$.
\end{definition}

{
The notion of algorithmic one-shot separability is relevant when it is necessary or even desirable to emphasize not only existence of exponential one-shot separability for the family of distributions $\mathbb{P}$ but also a technical possibility to compute appropriate halfspaces. Note that this notion does not imply that $\mathcal{A}(n,X)$ is a minimizer of (\ref{eq:oneshotphi}). However, as we show below, if $\mathcal{A}(n,X)$ is a minimizer of (\ref{eq:oneshotphi}) for some family $\mathbb{P}$ of probability measures, and the family admits exponential $\alpha$-one-shot separability, then there may exist many other families of probability measures which are exponentially $\alpha$-one-shot separable algorithmically, and for which $\mathcal{A}(n,X)$ computes appropriate separation halfspaces.}




This conclusion follows immediately from the observation that  exponential $\alpha$-one-shot separability is stable (i.e. it persists) under some perturbations of the probability measures. The latter property is formalized in Proposition \ref{prop:oneshotperturb}.

\begin{proposition}\label{prop:oneshotperturb}
Let $\alpha\in(0,1]$ be fixed, and let ${\mathbb P}=\{{\mathbb P}_1, \dots, {\mathbb P}_n, \dots\}$ and ${\mathbb P}'=\{{\mathbb P}'_1, \dots, {\mathbb P}'_n, \dots\}$ be two families of probability measures. Assume that ${\mathbb P}$ has exponential $\alpha$-one-shot separability with constant $c_{{\mathbb P},\alpha}$, and that there are constants $a<\infty$ and $b<\sqrt{1/c_{{\mathbb P},\alpha}}$ such that
$$
{\mathbb P}'_n (\boldsymbol{A}) \leq a b^n {\mathbb P}_n (\boldsymbol{A}) 
$$
for all $n\geq 1$ and all measurable sets $\boldsymbol{A} \subset {\mathbb R}^n$. Then family ${\mathbb P}'$ has exponential $\alpha$-one-shot separability with constant $c_{{\mathbb P}',\alpha}=b^2 c_{{\mathbb P},\alpha}$.
\end{proposition} 
\begin{proof}
For every $n$, and for every $X \in {\mathbb R}^n$, 
$$
\phi({\mathbb P'}_n, X) = \inf_{\boldsymbol{H} \in {\mathbb H}_{X}} {\mathbb P'}_n(\boldsymbol{H}) \leq a b^n \inf_{\boldsymbol{H} \in {\mathbb H}_{X}} {\mathbb P}_n(\boldsymbol{H}) = a b^n \phi({\mathbb P}_n, X).
$$
Hence, $
c({\mathbb P'}_n, \alpha)={\mathbb E}_{{\mathbb P'}_n}[\phi({\mathbb P'}_n, \alpha X)] \leq a b^n {\mathbb E}_{{\mathbb P'}_n}[\phi({\mathbb P}_n, \alpha X)] \leq (a b^n)^2 {\mathbb E}_{{\mathbb P}_n}[\phi({\mathbb P}_n, \alpha X)] 
= (a b^n)^2 c({\mathbb P}_n, \alpha) \leq (a b^n)^2 \cdot a_{{\mathbb P},\alpha}(c_{{\mathbb P},\alpha})^n = a^2 a_{{\mathbb P},\alpha} (b^2 c_{{\mathbb P},\alpha})^n
$.
\end{proof}

If the probability measures ${\mathbb P}_n$ and ${\mathbb P}'_n$ have densities $\rho_n$ and $\rho'_n$, respectively, then Proposition \ref{prop:oneshotperturb} is applicable provided that 
$$
\limsup_{n \to \infty} \,\, \operatorname*{ess\,sup}_{X \in {\mathbb R}^n}\sqrt[n]{\frac{\rho'_n(X)}{\rho_n(X)}} < \sqrt{\frac{1}{c_{{\mathbb P},\alpha}}},
$$
with the convention $\frac{0}{0}=0$. In particular, if 
$$
\lim_{n \to \infty} \,\, \operatorname*{ess\,sup}_{X \in {\mathbb R}^n}\sqrt[n]{\frac{\rho'_n(X)}{\rho_n(X)}} = 1,
$$
then family ${\mathbb P}'$ has exponential $\alpha$-one-shot separability, and we can choose  $c_{{\mathbb P}',\alpha}=c_{{\mathbb P},\alpha}+\epsilon$ for any $0<\epsilon<1-c_{{\mathbb P},\alpha}$. 

\section{One-shot separability for product distributions} \label{sec:one-shot:special}

Let ${\mathbb P}=\{{\mathbb P}_1, \dots, {\mathbb P}_n, \dots\}$ be a family of product distributions. Specifically, for each $n$, let ${\mathbb P}_n$ be the product measure of one-dimensional probability measures $\mu_{1,n}, \dots, \mu_{n,n}$. For arbitrary $X=(x_1, \dots, x_n) \in {\mathbb R}^n$, a hyperplane passing through $X$ has equation
\begin{equation}\label{eq:hyperplane}
\sum_{i=1}^n c_i z_i = \sum_{i=1}^n c_i x_i, 
\end{equation}
where $z_1, \dots, z_n$ are variables, and $c_1, \dots, c_n$ are coefficients, not all $0$. Then \eqref{eq:oneshotphi} can be written as
$$
\phi({\mathbb P}_n, X) 
= \inf_{c_1, \dots, c_n} {\mathbb P}_n\left(\sum_{i=1}^n c_i(z_i-x_i)\geq 0\right),
$$
where $(z_1, \dots, z_n)$ are the coordinates of random point from ${\mathbb P}_n$.
Because function $f(t)=e^{\lambda t}$ is non-decreasing for any $\lambda>0$, Markov inequality
$$
\prob[Y \geq t] \leq \frac{{\mathbb E}[Y]}{t} \quad \text{whenever} \quad Y\geq 0, \quad t>0,
$$
implies that for any random variable $Z$,
$$
\prob[Z \geq t] = \prob[e^{\lambda Z} \geq e^{\lambda t}] \leq \frac{{\mathbb E}[e^{\lambda Z}]}{e^{\lambda t}}, \quad \forall t \in {\mathbb R}.
$$
If $Z=Y_1+\dots + Y_n$ is a sum of independent random variables, then
$$
{\mathbb E}[e^{\lambda Z}] = {\mathbb E}\left[\prod_{i=1}^n e^{\lambda Y_i}\right] = \prod_{i=1}^n {\mathbb E} e^{\lambda Y_i},
$$
hence we obtain
\begin{equation}\label{markindep}
\prob[Z \geq t] \leq e^{-\lambda t}\prod_{i=1}^n {\mathbb E} e^{\lambda Y_i} 
\end{equation}
Applying this with $Y_i=c_i(z_i-x_i)$, $t=0$, and $\lambda=1$, we obtain
$$
{\mathbb P}_n\left(\sum_{i=1}^n c_i(z_i-x_i)\geq 0\right) \leq \prod_{i=1}^n {\mathbb E}[\exp(c_i(z_i-x_i))].
$$
Hence, 
\begin{equation}\label{cifind}
\begin{array}{l}
\phi({\mathbb P}_n, X) \leq \inf_{c_1, \dots, c_n} \prod_{i=1}^n {\mathbb E}[\exp(c_i(z_i-x_i))] \\
= \prod_{i=1}^n \inf_{c_i} {\mathbb E}[\exp(c_i(z_i-x_i))].
\end{array}
\end{equation}
Motivated by the last expression, let us define, for every one-dimensional probability measure $\mu$, and every $x \in {\mathbb R}$,
$$
\psi_\mu(x)= \inf_{c \in {\mathbb R}} {\mathbb E}[\exp(c(Z-x))], \quad x \in {\mathbb R},
$$
where $Z$ is a random variable with distribution $\mu$. Also, for each $\alpha\in(0,1]$, let
\begin{equation}\label{eq:cmudef}
c_\mu(\alpha) = {\mathbb E}[\psi_\mu(\alpha X)],
\end{equation}
where $X$ is a random variable with distribution $\mu$. Then
\begin{equation}\label{eq:cpnleqcmugen}
\begin{array}{l}
c({\mathbb P}_n,\alpha)={\mathbb E}[\phi({\mathbb P}_n, \alpha X)] \leq {\mathbb E}\left[\prod_{i=1}^n \psi_{\mu_{i,n}}(\alpha x_i)\right] \\
= \prod_{i=1}^n {\mathbb E}[\psi_{\mu_{i,n}}(\alpha x_i)] 
= \prod_{i=1}^n c_{\mu_{i,n}}(\alpha).
\end{array}
\end{equation}

This implies the following result.

\begin{theorem}\label{th:oneshotprodgen}
	Let $\alpha\in(0,1]$, and let ${\mathbb P}=\{{\mathbb P}_1, \dots, {\mathbb P}_n, \dots\}$ be a family of product distributions, where $\mu_{i,n}$ denotes the distribution of $i$-th component of ${\mathbb P}_n$. If 
	\begin{equation}\label{eq:gencond}
		L({\mathbb P},\alpha) := \limsup_{n \to \infty} \left(\prod_{i=1}^n c_{\mu_{i,n}}(\alpha)\right)^{1/n} < 1,
	\end{equation}
	then ${\mathbb P}$ has exponential $\alpha$-one-shot separability (see Definition \ref{def:oneshotiid}) with the optimal one-shot separability exponent \eqref{eq:oneshot_optimal} satisfying $c^*_{{\mathbb P},\alpha} \leq L({\mathbb P},\alpha)$.
	In particular, for any $\delta\in(0,1)$, if
	$$
	m^2  \prod_{i=1}^n c_{\mu_{i,n}}(\alpha) < \delta,
	$$ 
	then i.i.d. points $X_1, \dots, X_m$ from ${\mathbb P}_n$ are $\alpha$-linearly separable with probability greater than $1-\delta$. 
	
	The equation of the hyperplane separating point $(x_1, \dots, x_n) \in {\mathbb R}^n$ with margin $\alpha$ can be chosen as
	\begin{equation}\label{eq:sephyp}
	\sum_{i=1}^n c_i z_i = c_0, 
	\end{equation}
	where $z_1, \dots, z_n$ are variables, 
	\begin{equation}\label{eq:sephypci}
	c_i = \arg\min_{c} {\mathbb E}[\exp(c(Z_i-\alpha x_i))], \quad i=1,\dots, n,
	\end{equation}
	provided that the minimizers exist\footnote{Otherwise we can use approximate minimizers in \eqref{eq:sephypci} to construct slightly sub-optimal separation hyperplanes.} and are not all $0$, and $c_0 = \alpha \sum_{i=1}^n c_i x_i$, where $Z_i$ is a random variable with distribution $\mu_{i,n}$.
\end{theorem}

An obvious sufficient condition for \eqref{eq:gencond} is the uniform upper bound $c_{\mu_{i,n}}(\alpha)\leq 1-\epsilon$ for some $\epsilon>0$ independent of $i$ and $n$.

If all the components are identically distributed, $\mu_{i,n}=\mu$ for some fixed one-dimensional probability measure $\mu$, then \eqref{eq:cpnleqcmugen} reduces to 
\begin{equation}\label{eq:cpnleqcmu}
c({\mathbb P}_n, \alpha) \leq \prod_{i=1}^n c_\mu(\alpha) = (c_\mu(\alpha))^n,
\end{equation}
and Theorem \ref{th:oneshotprodgen} takes the following simpler form.

\begin{theorem}\label{th:oneshotprod}
	Let $\alpha\in(0,1]$ be fixed, and let ${\mathbb P}=\{{\mathbb P}_1, \dots, {\mathbb P}_n, \dots\}$ be a family of product distributions with the same component distribution $\mu$. If
	$$
	0< c_\mu(\alpha) <1
	$$
	then ${\mathbb P}$ has exponential $\alpha$-one-shot separability (see Definition \ref{def:oneshotiid}) with parameters $a_{{\mathbb P},\alpha}=1$ and $c_{{\mathbb P},\alpha}=c_\mu(\alpha)$. In particular, for any $\delta\in(0,1)$, if 
	$$
	m < \sqrt{\delta} \left(\frac{1}{\sqrt{c_\mu(\alpha)}}\right)^n,
	$$ 
	then i.i.d. points $X_1, \dots, X_m$ from ${\mathbb P}_n$ are $\alpha$-linearly separable with probability greater than $1-\delta$. The separation hyperplanes are given by \eqref{eq:sephyp}-\eqref{eq:sephypci}, provided that the minimizers in \eqref{eq:sephypci} exist and are not all $0$. If $c_\mu(\alpha)=0$, then for every finite $m$, $m$ i.i.d. points from ${\mathbb P}_n$ are $\alpha$-linearly separable with probability $1$.
\end{theorem} 

Inequality \eqref{eq:cpnleqcmu} implies that $c^*_{{\mathbb P},\alpha} \leq c_\mu(\alpha)$, where $c^*_{{\mathbb P},\alpha}$ is the optimal one-shot separability exponent defined in \eqref{eq:oneshot_optimal}. It can be deduced from the lower-bound part of Cramer's theorem for real-valued laws \cite[Theorem~2.2.3]{DemboZeitouni2010} that, in fact, equality holds
\begin{equation}\label{eq:cstareqcmu}
	c^*_{{\mathbb P},\alpha} = \lim_{n\to\infty}c({\mathbb P}_n,\alpha)^{1/n} = c_\mu(\alpha).
\end{equation}
Equation \eqref{eq:cstareqcmu} implies that the exponent \(c_\mu(\alpha)\) in Theorem~\ref{th:oneshotprod} is optimal, and that the family \({\mathbb P}\) has exponential \(\alpha\)-one-shot separability if and only if
\begin{equation}\label{eq:cmuless1}
c_\mu(\alpha)<1 .
\end{equation}
However, we only need ``if'' direction, which follows from Theorem \ref{th:oneshotprod}, and we omit the proof of \eqref{eq:cstareqcmu} to save space.

We next investigate for which distributions $\mu$ and which $\alpha\in(0,1]$ the inequality \eqref{eq:cmuless1} holds. Note that
$$
\begin{array}{l}
\psi_\mu(x)= \inf_{c \in {\mathbb R}} {\mathbb E}[\exp(c(z-x))] \leq {\mathbb E}[\exp(0(z-x))] \\
= {\mathbb E}[1] = 1, \quad \forall x \in {\mathbb R},
\end{array}
$$
hence 
\begin{equation}\label{eq:cmu1}
c_\mu(\alpha) = {\mathbb E}[\psi_\mu(\alpha X)] \leq 1.
\end{equation}
We need to investigate when this inequality is strict. This is not the case when $\alpha=1$ and $\mu$ is the distribution of a constant random variable. From now on, we will assume that the distribution $\mu$ is non-constant, that is, there is no constant $x_0$ such that $\mu(\{x_0\})=1$. We next formulate an easy sufficient condition for the strict inequality in \eqref{eq:cmu1}.  Recall that the moment generating function of a random variable $Z$ is
$$
M_Z(t) = {\mathbb E}[e^{tZ}], \quad t \in {\mathbb R}.
$$
The name follows from the fact that it ``generates'' moments:
\begin{equation}\label{eq:moments}
{\mathbb E}[Z^n] = \left.\frac{d^n M_Z(t)}{dt^n}\right|_{t=0},
\end{equation}
provided that $M_Z(t)<\infty$ in some open interval containing $0$. This last condition is known as the Cramer condition.

\begin{proposition}\label{prop:creamersuff}
Let $Z$ be a random variable with distribution $\mu$. Assume that $Z$ is non-constant and $M_Z(t)<\infty$ in some open interval containing $0$. Then $c_\mu(\alpha) < 1$ for all $\alpha\in(0,1]$.
\end{proposition}
\begin{proof}
Under the conditions of the proposition, \eqref{eq:moments} holds. With $n=1$, it implies that the expectation ${\mathbb E}[Z]$ exists and that $M_Z(t)$ is differentiable at $0$. This implies that, for any $x \in {\mathbb R}$, the function
$$
f(c) = {\mathbb E}[\exp(c(z-x))] = e^{-c x}M_Z(c)
$$
is differentiable at $0$, and
$$
f'(0)=-x e^{-0 x}M_Z(0) + e^{-0 x}\left.\frac{d M_Z(c)}{dc}\right|_{c=0} = -x+ {\mathbb E}[z].
$$
Hence, if $x\neq {\mathbb E}[z]$, then $f'(0)\neq 0$, and 
$$
\psi_\mu(x) = \inf_{c\in {\mathbb R}} f(c) < f(0) = 1.
$$
Also, $\psi_\mu(x) \leq 1$ for all $x$. Now, for random variable $x$ with distribution $\mu$, $\alpha x \neq {\mathbb E}[z]$ with positive probability, hence
$$
c_\mu(\alpha) = {\mathbb E}[\psi_\mu(\alpha x)] < 1.
$$
\end{proof}

In the important special case of $\alpha=1$, the proof of Proposition \ref{prop:creamersuff} can be generalized to the case when we only require that $M_Z(t)<\infty$ for \emph{some} $t \neq 0$. This condition is in fact \emph{necessary and sufficient} for $c_\mu(1) < 1$.

\begin{proposition}\label{prop:prodsuff}
Let $Z$ be a random variable with distribution $\mu$. 
Then the following statements are equivalent:
\begin{itemize}
\item[(a)] $Z$ is non-constant and $M_Z(t)<\infty$ for some $t\neq 0$.
\item[(b)] $c_\mu(1)<1$;
\end{itemize}
\end{proposition}
\begin{proof}
	We first prove that (a) implies (b).  Suppose that \(Z\sim\mu\) is
	non-constant and that \(M_Z(t)<\infty\) for some \(t\ne0\).  Put
	\[
	a_t:=\frac{1}{t}\log M_Z(t).
	\]
	Since \(t\ne0\), the random variable \(e^{tZ}\) is non-constant. Therefore, with positive probability, \(e^{tZ} > {\mathbb E}e^{tZ}=M_Z(t)=e^{t a_t}\), or, equivalently, $tZ>t a_t$. On the other hand, for every real number $x \in {\mathbb R}$ satisfying $tx>t a_t$, 
	\[
    \begin{array}{l}
	\psi_\mu(x) = \inf_{c\in{\mathbb R}} {\mathbb E}\exp\{c(Z-x)\} \le {\mathbb E}\exp\{t(Z-x)\} \\=
	e^{-tx}M_Z(t) = e^{-tx}e^{t a_t} < 1.
    \end{array}
	\]
	Further, taking \(c=0\) gives \(\psi_\mu(x)\le1\) for every
	\(x\in{\mathbb R}\).  Hence for random variable $X$ with distribution $\mu$, we have  \(\psi_\mu(X)\le1\) almost surely and \(\psi_\mu(X)<1\) on an event of positive probability.  Therefore
	\[
	c_\mu(1) = {\mathbb E}\psi_\mu(X) < 1 .
	\]
	
	We now prove the converse by contraposition.  If \(Z\) is constant, say
	\(Z=x_0\) almost surely, then, for \(X\sim\mu\), also \(X=x_0\) almost
	surely, and
	\[
	\psi_\mu(x_0)
	=
	\inf_{c\in{\mathbb R}}
	{\mathbb E}\exp\{c(Z-x_0)\}
	=
	\inf_{c\in{\mathbb R}} e^{c(x_0-x_0)}
	=
	1 .
	\]
	Consequently,
	$
	c_\mu(1)
	=
	{\mathbb E}\psi_\mu(X)
	=
	1 
	$.
	
	It remains to consider the case where \(M_Z(t)=\infty\) for every
	\(t\ne0\).  Then, for every \(x\in{\mathbb R}\) and every \(c\ne0\),
	\[
	{\mathbb E}\exp\{c(Z-x)\}
	=
	e^{-cx}M_Z(c)
	=
	\infty,
	\]
	whereas for \(c=0\),
	\[
	{\mathbb E}\exp\{0\cdot(Z-x)\}=1 .
	\]
	Thus
	\[
	\psi_\mu(x)
	=
	\inf_{c\in{\mathbb R}}
	{\mathbb E}\exp\{c(Z-x)\}
	=
	1
	\qquad \text{for every } x\in{\mathbb R}.
	\]
	Taking expectation with respect to \(X\sim\mu\), we again obtain
	$
	c_\mu(1)
	=
	{\mathbb E}\psi_\mu(X)
	=
	1 
	$.
\end{proof}

Because the real-life data are often non-negative, we emphasize that Proposition \ref{prop:prodsuff} implies the following corollary.

\begin{corollary}\label{cor:nonneg}
Let $Z$ be a non-constant non-negative random variable with distribution $\mu$. Then $c_\mu(1) < 1$.
\end{corollary}
\begin{proof}
Take any $t<0$, for example, $t=-1$. Because $t<0$ and $Z\geq 0$, $tZ \leq 0$, and $e^{tZ} \leq 1$. Then $M_Z(t) = {\mathbb E}[e^{tZ}] \leq {\mathbb E}[1] = 1 <\infty$, and the result follows from Proposition \ref{prop:prodsuff}.
\end{proof}

Together with Theorem \ref{th:oneshotprod}, Corollary \ref{cor:nonneg} implies that any family of non-constant product distributions of non-negative vectors has exponential one-shot separability, provided that the component law $\mu$ is fixed, and is independent of $n$ and coordinate.

This is not always the case if the components are not identical, as witnessed by the following simple example. Let $p\in(0,1)$ be parameter, and let $X(p)$ be a Bernoulli random variable taking values $0$ and $1$ with probabilities $1-p$ and $p$, respectively. Denote $\psi_p(x)=\inf_{c\in{\mathbb R}} E[e^{c(X-x)}]$. Then
$$
\psi_p(0)=\inf_{c\in{\mathbb R}} E[e^{c X}]=\inf_{c\in{\mathbb R}} ((1-p)e^0+p e^c) = 1-p,
$$
and
$$
\psi_p(1)=\inf_{c\in{\mathbb R}} e^{-c}E[e^{c X}]=\inf_{c\in{\mathbb R}} ((1-p)e^{-c}+p) = p.
$$
Hence,
$$
c_p = {\mathbb E}[\psi_p(X)]=(1-p)\psi_p(0)+p\psi_p(1)=(1-p)^2 + p^2 < 1
$$
for any fixed $p\in(0,1)$, but $\lim\limits_{p\to 0}c_p=1$. Now, consider a product distribution in ${\mathbb R}^n$ whose components are Bernoulli random variables with parameters $p_i=1-\exp(-2^{-(i+1)}), i=1,\dots,n$. Then random point from this distribution is in the coordinate centre with probability 
$$
\prod_{i=1}^n\exp(-2^{-(i+1)})=\exp\left(-\sum_{i=1}^n 2^{-(i+1)}\right)
> \exp(-0.5).
$$
Hence, even $m=2$ points from this distribution coincide (in the origin) with probability greater than $\exp(-0.5)^2=e^{-1}$, and are therefore not linearly separable.

\section{Uniform separation for log-concave product distributions}\label{sec:one-shot:log-concave}

Condition \eqref{eq:gencond} in Theorem \ref{th:oneshotprodgen} is guaranteed to hold if all the component distributions $\mu_{i,n}$ belong to some class ${\cal F}$ of distributions on ${\mathbb R}$ such that, for some $\alpha\in(0,1]$,
$$
c_{\cal F}(\alpha) := \sup_{\mu \in {\cal F}} c_\mu(\alpha) <1.
$$
Then Theorem \ref{th:oneshotprodgen} implies the following result.

\begin{theorem}\label{th:oneshotprod2}
	Let $\alpha\in(0,1]$, and let ${\mathbb P}=\{{\mathbb P}_1, \dots, {\mathbb P}_n, \dots\}$ be a family of product distributions such that all component distributions belong to class ${\cal F}$ for which $0 < c_{\cal F}(\alpha)<1$. Then ${\mathbb P}$ has exponential $\alpha$-one-shot separability with parameters $a_{{\mathbb P},\alpha}=1$ and $c_{{\mathbb P},\alpha}=c_{\cal F}(\alpha)$. Further, for any $\delta\in(0,1)$, if
	$$
	m < \sqrt{\delta} \left(\frac{1}{\sqrt{c_{\cal F}(\alpha)}}\right)^n
	$$ 
	then i.i.d. points $X_1, \dots, X_m$ from ${\mathbb P}_n$ are $\alpha$-linearly separable with probability greater than $1-\delta$, with separation hyperplanes given by \eqref{eq:sephyp}-\eqref{eq:sephypci} whenever the minimizers in \eqref{eq:sephypci} exist and are not all zero. 
\end{theorem}

For example, assume that we know that ${\mathbb P}_n$ is a product measure of Gamma distributions, but the parameters of the component distributions may be different and are unknown. Because Proposition \ref{prop:oneshotgamma} below implies that \(c_{\cal F}(1)\leq 1/\sqrt2\) for family ${\cal F}$ of gamma distributions, Theorem \ref{th:oneshotprod2} is applicable, and it guarantees that $m < \sqrt{\delta} \left(\sqrt[4]{2}\right)^n$ i.i.d. points from ${\mathbb P}_n$ are linearly separable with probability exceeding $1-\delta$. 

However, the information that points are linearly separable is useless unless we know  how to actually construct separating hyperplanes, and formula \eqref{eq:sephypci} for the hyperplane coefficients is applicable only if we know the component distributions exactly. For example, if the distribution of component $i$ is gamma with parameters $\theta=1$ and $k=k_i$, then Proposition \ref{prop:oneshotgamma} implies that any point $X=(x_1,\dots,x_n)\in{\mathbb R}^n$ should be separated by hyperplane \eqref{eq:sephyp} with coefficients
$$
c_i=\frac{x_i}{x_i+k_i}, \quad i=1,\dots, n, \quad c_0 = \sum_{i=1}^n c_i x_i.
$$    
Hence, the separating hyperplane can be constructed provided that the parameters $k_i$ are known. However, what if we know that the component distribution follows \emph{some} gamma distribution, but do not know the parameters $k_i$? Can we compute a separating hyperplane that would work for all gamma distributions at once? More formally, does there exist a function $h:{\mathbb R}\to{\mathbb R}$, such that any point $x=(x_1,\dots,x_n)\in{\mathbb R}^n$ from product of gamma distributions could be separated from other points with high probability by hyperplane \eqref{eq:sephyp} with
$$
c_i=h(x_i)?
$$ 
Note that function $h$ should be the same for all gamma distributions, and should not depend on its parameters.

More generally, if we only know that the component distribution belongs to some class ${\cal F}$ of distributions, can we compute the separating hyperplane that would work for \emph{all} distributions from this class. That is, construct a function $h_{\cal F,\alpha}:{\mathbb R}\to{\mathbb R}$ depending only on ${\cal F}$ and $\alpha\in(0,1]$, such that the separating hyperplane for point $X=(x_1,\dots,x_n)\in{\mathbb R}^n$ with margin $\alpha$ can be selected as \eqref{eq:sephyp} with
$$
c_i=h_{\cal F, \alpha}(x_i), \quad i=1,\dots, n.
$$  

In this section we give a positive answer to these questions in the important case when ${\cal F}$ is a family of log-concave distributions. Recall from Section \ref{sec:preliminary} that density $\rho:{\mathbb R} \to [0,\infty)$ of a random variable $X$ (and the corresponding probability distribution) is \emph{log-concave}, if the domain $\boldsymbol{D}=\{z\in{\mathbb R} \,|\, \rho(z)>0\}$ is a convex set and $g(z)=-\log(\rho(z))$ is a convex function on $\boldsymbol{D}$. 
The class of log-concave distributions is broad and contains many important distributions, such as, for example, the uniform distribution on any interval $[a,b]$, normal distribution, exponential distribution, Gamma distribution with shape parameter at least $1$, Laplace distribution, and many more. Also, if random variable $X$ has a log-concave density, then so is random variable $Y=aX+b$ for any $a\neq 0$ and $b\in{\mathbb R}$.

While the family of log-concave distributions is broad, all such distributions share some nice properties. For example, a distribution of a random variable $X$ is called unimodal if there exists $x_0 \in {\mathbb R}$ such that the cdf $F_X(x)$ is convex for $x<x_0$ and concave for $x>x_0$. If $X$ has a pdf $\rho_X(x)$, this means that it is non-decreasing for $x<x_0$ and non-increasing for $x>x_0$. Equivalently, the same is true for $\log\rho_X(x)$. Because every concave function has this property, we can conclude that every log-concave distribution is unimodal. 

Another property describes the rate of tails decay. Because $\lim_{x\to \pm \infty}\rho_X(x) =0$, we have $\lim_{x\to \pm \infty}\log\rho_X(x)=-\infty$. If a concave function $\log\rho_X(x)$ decays to $-\infty$, it must do so at a linear rate or faster. Hence, the density \(\rho_X(x)\) decays to \(0\) at least exponentially fast on every unbounded tail. In particular, this implies that moment generating function ${\mathbb E}[e^{cX}]$ exists and is finite in some neighbourhood of $0$. In turn, this implies that all moments of $X$ exist and are finite, including the mean and variance.

If $\mu$ is some fixed log-concave distribution on ${\mathbb R}$, then $c_\mu(\alpha) < 1$ for all $\alpha\in(0,1]$ by Proposition \ref{prop:creamersuff}, and family ${\mathbb P}=\{{\mathbb P}_1, \dots, {\mathbb P}_n, \dots\}$ of product distribution with component distribution $\mu$ has exponential $\alpha$-linear separability by Theorem \ref{th:oneshotprod}. We now consider a much more general case when ${\mathbb P}_n$ is the product distribution of not necessarily identical log-concave distributions. By applying affine transformation if necessary, we may ensure that all the component distributions have mean $0$ and variance $1$, in which case the product distribution is isotropic. 



Let ${\cal F}$ be the family of all isotropic log-concave random variables $X$. We will prove that for all $\alpha\in(0,1]$,
$$
c_{\cal F}(\alpha) <1,
$$
and, moreover, in Theorem \ref{th:oneshotprod2} the coefficients of the hyperplane separating any non-zero point $X=(x_1,\dots,x_n)\in{\mathbb R}^n$ with margin $\alpha$ can be chosen as
\begin{equation}\label{eq:halpha-def-short}
	c_i=h_\alpha(x_i), \  i=1,\dots, n, \  \text{where} \  h_\alpha(x) = \frac{\alpha x}{1+\alpha|x|}.
\end{equation}
It is crucial that the function $h_\alpha(x)$ is universal and does not depend on the specific distribution within family ${\cal F}$. 

The proof will require several auxiliary lemmas. 

\begin{lemma}\label{lem:univ-mgf-logconcave}
	Let \(Y\) be an isotropic log-concave random variable on \({\mathbb R}\).  Then, for every \(|t|<1\),
	\[
	{\mathbb E}e^{tY} \le \frac{e^{-|t|}}{1-|t|}.
	\]
\end{lemma}
\begin{proof}
	Let \(\Gamma=E-1\), where \(E\) is an exponential random variable of mean \(1\), and let \(\Gamma'\) be an independent copy of \(\Gamma\).  For \(0\le s\le1\), put
	\[
	\Gamma_s=s\Gamma-(1-s)\Gamma'.
	\]
	Fix \(0<t<1\).  The function \(\varphi(u)=e^{tu}\) satisfies \(\varphi^{(3)}(u)=t^3e^{tu}>0\).  Hence, the 
	\(k=3\) case of \cite[Theorem 3.2]{MR4723232} gives
	\[
	{\mathbb E}e^{tY} \le \max_{0\le s\le1}{\mathbb E}e^{t\Gamma_s}.
	\]
	The maximum over this one-parameter family can be evaluated directly.  Since
	\[
	{\mathbb E}e^{t\Gamma}=\frac{e^{-t}}{1-t},
	\qquad
	{\mathbb E}e^{-t\Gamma}=\frac{e^t}{1+t},
	\]
	we have
	\[
	M_t(s):={\mathbb E}e^{t\Gamma_s}
	=
	\frac{\exp\{t(1-2s)\}}{(1-ts)(1+t(1-s))}.
	\]
	Moreover,
	\[
	\frac{d}{ds}\log M_t(s)
	=
	t\left(
	-2+\frac{1}{1-ts}+\frac{1}{1+t(1-s)}
	\right).
	\]
	This derivative is strictly increasing in \(s\), is negative at \(s=0\), and is
	positive at \(s=1\).  Hence \(M_t\) has a single interior minimum, so its
	maximum on \([0,1]\) is attained at an endpoint.  To compare the endpoints, set
	\[
	q(t):=\log\frac{M_t(1)}{M_t(0)}
	=
	\log\frac{1+t}{1-t}-2t.
	\]
	Then \(q(0)=0\) and
	\[
	q'(t)=\frac{2t^2}{1-t^2}>0,
	\qquad 0<t<1.
	\]
	Therefore \(q(t)>0\) for \(0<t<1\), and hence
	\[
	\max_{0\le s\le1}M_t(s)=M_t(1)=\frac{e^{-t}}{1-t}.
	\]
	This proves the desired estimate for \(0<t<1\).  For \(-1<t<0\), apply the
	positive case to \(-Y\), which is again isotropic and log-concave.  The case
	\(t=0\) is trivial.
\end{proof}

\begin{proposition}\label{prob:logprod}
	For $\alpha\in(0,1]$ and every isotropic log-concave probability distribution \(\mu\) on \({\mathbb R}\), and \(X\sim\mu\),
	\[
	c_\mu(\alpha) \le {\mathbb E}[g_\alpha(|X|)], \ \text{where} \ g_\alpha(r) := (1+\alpha r)e^{-\alpha r},\ r\ge0.
	\]
	Moreover, this bound is obtained by using universal separation hyperplane \eqref{eq:halpha-def-short}.
\end{proposition}
\begin{proof}
	Let \(Z\) be a random variable with law \(\mu\).  For fixed \(x\in{\mathbb R}\), $|h_\alpha(x)|< 1$, and Lemma~\ref{lem:univ-mgf-logconcave} gives
	\[
    \begin{array}{l}
		{\mathbb E}_Z[\exp\{h_\alpha(x)(Z-\alpha x)\}] = e^{-\alpha h_\alpha(x)x}\,{\mathbb E}_Z e^{h_\alpha(x)Z}\\ 
		\le e^{-\alpha h_\alpha(x)x}\,\frac{e^{-|h_\alpha(x)|}}{1-|h_\alpha(x)|}.
   \end{array}     
	\]
	Since
	$|h_\alpha(x)|=\frac{\alpha|x|}{1+\alpha|x|},
	\qquad
	h_\alpha(x)x=\frac{\alpha x^2}{1+\alpha |x|}, 1-|h_\alpha(x)|=\frac{1}{1+\alpha|x|}$, we get
	\begin{equation}\label{eq:h0-pointwise-mgf}
		{\mathbb E}_Z[\exp\{h_\alpha(x)(Z-\alpha x)\}] \le (1+\alpha|x|)e^{-\alpha|x|} = g_\alpha(|x|).
	\end{equation}
	Therefore
	\[
    \begin{split}
	\psi_\mu(\alpha x) &= \inf_{c \in {\mathbb R}} {\mathbb E}_Z[\exp(c(Z-\alpha x))]\\
    & \le {\mathbb E}_Z[\exp\{h_\alpha(x)(Z-\alpha x)\}] \leq g_\alpha(|x|),
    \end{split}
	\]
	and hence
	\[
	c_\mu(\alpha) = {\mathbb E}\psi_\mu(\alpha X) \le {\mathbb E}[g_\alpha(|X|)].
	\]
\end{proof}

\begin{revisionblock}
We now determine the sharp uniform upper bound for
${\mathbb E}[g_\alpha(|X|)]$. Let $\mathcal L$ denote the class of
isotropic log-concave probability measures on $\mathbb R$. Let
$\mathcal L_2$ be the subclass with densities
\begin{equation}\label{eq:logconcave-two-piece}
 f(x)=e^{-\max\{\ell_1(x),\ell_2(x)\}}\mathbf 1_{[A,B]}(x),
\end{equation}
where $\ell_1,\ell_2$ are affine, possibly identical, and
$-\infty\le A<B\le\infty$. Write $\mathcal L_2^*$ for the subclass
with both endpoints finite.

\begin{lemma}\label{lem:logconcave-extremal-reduction}
Let $\mathcal P(\mathbb R)$ be the Borel probability measures with the
weak topology. If $\Phi:\mathcal P(\mathbb R)\to\mathbb R$ is convex
and weakly continuous, then
\[
 \sup_{\mu\in\mathcal L}\Phi(\mu)
 =\sup_{\mu\in\mathcal L_2}\Phi(\mu)
 =\sup_{\mu\in\mathcal L_2^*}\Phi(\mu).
\]
\end{lemma}
\begin{proof}
Fix a compact interval $K$ supporting an isotropic log-concave law,
and put
\[
 A_1(\mu)=\int x\,d\mu(x),\qquad
 A_2(\mu)=\int(x^2-1)\,d\mu(x).
\]
Let $P_+$ consist of the log-concave probabilities supported in $K$
with $A_1,A_2\ge0$, and define
\[
 C=\overline{\operatorname{conv}}P_+,\qquad
 H=\{\mu\in C: \ A_1(\mu)+A_2(\mu)=0\}.
\]
The functionals $A_1,A_2$ are continuous on probabilities supported
in $K$ and nonnegative on $C$, so $H$ is a nonempty compact face of
$C$. The Bauer maximum principle gives an extreme maximizer $\nu$
of $\Phi$ on $H$, which is also an extreme point of $C$. The
extreme-point inclusion in the proof of
\cite[Theorem~2]{FG06}, followed by
\cite[Theorem~1 and Corollary~1(A)]{FG06}, implies that $\nu$
is a point mass or has a density of the form
\eqref{eq:logconcave-two-piece}. A point mass cannot have mean zero
and variance one. Thus $\nu\in\mathcal L_2^*$ and
$\Phi(\mu)\le\Phi(\nu)$ for every $\mu\in\mathcal L$ supported in $K$.

For an arbitrary $X\sim\mu\in\mathcal L$, condition on $|X|\le R$,
then recenter and rescale to variance one. For all sufficiently large
$R$ this gives a compactly supported isotropic log-concave law
$T_R\mu$. Finite second moment implies that the truncated means and
standard deviations tend to $0$ and $1$, so $T_R\mu$ converges weakly
to $\mu$. By continuity,
\[
 \Phi(\mu)=\lim_{R\to\infty}\Phi(T_R\mu)
 \le\sup_{\eta\in\mathcal L_2^*}\Phi(\eta).
\]
The reverse inequalities follow from
$\mathcal L_2^*\subseteq\mathcal L_2\subseteq\mathcal L$.
\end{proof}

For $0<\alpha\le1$, define
\begin{equation}\label{eq:sharp-laplace-value}
 L(\alpha)=\frac{2(1+\sqrt2\,\alpha)}{(\sqrt2+\alpha)^2},
\end{equation}
and, for $0<\alpha<1$, define
\begin{equation}\label{eq:sharp-shifted-value}
 S(\alpha)=
 \frac{(1-\alpha-\alpha^2)e^{-\alpha}}{(1-\alpha)^2}
 +\frac{4\alpha^3}{e(1-\alpha^2)^2},
\end{equation}
with $S(1)=9/(4e)$. Set
\begin{equation}\label{eq:sharp-logconcave-constant}
 C_\star(\alpha)=\max\{S(\alpha),L(\alpha)\}.
\end{equation}

\begin{theorem}\label{th:sharp-logconcave-transform}
Let $X$ be an isotropic log-concave random variable on $\mathbb R$.
Then, for every $0<\alpha\le1$,
\begin{equation}\label{eq:sharp-logconcave-transform}
 {\mathbb E}\bigl[(1+\alpha|X|)e^{-\alpha|X|}\bigr]
 \le C_\star(\alpha)<1.
\end{equation}
This bound is best possible for every $\alpha$: the symmetric
isotropic Laplace law gives $L(\alpha)$, while $\pm(1-E)$, where
$E$ is standard exponential, give $S(\alpha)$. In particular,
\begin{equation}\label{eq:sharp-logconcave-at-one}
 \begin{split}
 \sup_{\mu\in\mathcal L}\int (1+|x|)e^{-|x|}\,d\mu(x)
 &=2\sqrt2-2\\
 &=0.828427\ldots.
 \end{split}
\end{equation}
\end{theorem}
\begin{proof}
Since $x\mapsto g_\alpha(|x|)$ is bounded and continuous,
\[
 \Phi_\alpha(\mu)=\int g_\alpha(|x|)\,d\mu(x)
\]
is linear, hence convex, and weakly continuous. By
Lemma~\ref{lem:logconcave-extremal-reduction}, it suffices to maximize
$\Phi_\alpha$ over $\mathcal L_2$. Every density in this family can
be written as
\begin{equation}\label{eq:sharp-two-piece-parameters}
 \begin{split}
 f(x)&=\exp\{c+\beta x-\delta(x-m)_+\}\mathbf 1_{[A,B]}(x),\\
 &\hspace{8mm}-\infty\le A<m<B\le\infty,\quad\delta\ge0,
 \end{split}
\end{equation}
subject to normalization, mean zero, and variance one, where
$(x-m)_+=\max\{x-m,0\}$.

The finite-parameter maximization over densities 
\eqref{eq:sharp-two-piece-parameters} is established in the Lean
formalization~\cite{oneshotLean2026}, generated with assistance from
ChatGPT 5.6 Sol Ultra. The declaration
\texttt{theorem2\_family6}, in namespace
\texttt{LogConcaveFamily6}, states that the maximum is
$\max\{S(\alpha),L(\alpha)\}$ for $0<\alpha\le1$.
The formalization includes existence of a maximizer with unbounded
supports allowed. It excludes a genuine kink together with a finite
support endpoint, and excludes compactly supported one-piece
log-affine maximizers. The remaining cases are one-piece
exponentials on half-lines and two-piece exponentials on the whole
line; their objective is bounded by the two stated endpoint values.
This yields \eqref{eq:sharp-logconcave-transform}.

For completeness, the endpoint values can be evaluated directly.
If $Z_L$ has density $2^{-1/2}e^{-\sqrt2|x|}$, then
\[
 {\mathbb E}g_\alpha(|Z_L|)
 =\sqrt2\int_0^\infty(1+\alpha r)e^{-(\sqrt2+\alpha)r}\,dr
 =L(\alpha).
\]
For a standard exponential $E$,
\begin{equation}\label{eq:sharp-shifted-integral}
 \begin{split}
 {\mathbb E}g_\alpha(|E-1|)
 =\frac1e\bigg[&\int_0^1(1+\alpha r)e^{(1-\alpha)r}\,dr\\
 &+\frac{1+2\alpha}{(1+\alpha)^2}\bigg]
 =S(\alpha).
 \end{split}
\end{equation}
This integral expression is also valid at $\alpha=1$, where its
value is $9/(4e)$; reflection gives the same value for $1-E$.
Both laws are isotropic and log-concave, proving sharpness. Since
$g_\alpha(r)<1$ for $r>0$, both endpoint values are strictly less
than $1$. Finally,
$L(1)=2\sqrt2-2>9/(4e)=S(1)$.
\end{proof}

\begin{remark}\label{rem:sharp-transform-not-separation}
Sharpness in Theorem~\ref{th:sharp-logconcave-transform} concerns
the expectation ${\mathbb E}g_\alpha(|X|)$. It does not imply that
$c_{\cal F}(\alpha)=C_\star(\alpha)$, since the bound in
Proposition~\ref{prob:logprod} can be strict. Also, the maximum in
\eqref{eq:sharp-logconcave-constant} cannot in general be replaced
by $L(\alpha)$: for example,
$S(1/2)=0.933534\ldots>L(1/2)=0.931772\ldots$.
\end{remark}
\end{revisionblock}

\begin{revisionblock}
Proposition~\ref{prob:logprod} and
Theorem~\ref{th:sharp-logconcave-transform} give
\[
 c_{\cal F}(\alpha)=\sup_{\mu\in\mathcal F}c_\mu(\alpha)
 \le C_\star(\alpha)<1,\qquad 0<\alpha\le1.
\]
Combining this with Theorem~\ref{th:oneshotprod2} gives the following separation guarantee.
\end{revisionblock}

\begin{theorem}\label{th:logprod}
	Let $\alpha \in (0,1]$, and let ${\mathbb P}=\{{\mathbb P}_1, \dots, {\mathbb P}_n, \dots\}$ be a family of product distributions such that all component distributions are isotropic and log-concave. Then ${\mathbb P}$ has exponential $\alpha$-one-shot separability (see Definition \ref{def:oneshotiid}) with parameters $a_{{\mathbb P},\alpha}=1$ and $c_{{\mathbb P},\alpha}\leq C_\star(\alpha)$. Further, for any $\delta\in(0,1)$, if
	$$
	m < \sqrt{\delta} \left(\frac{1}{\sqrt{C_\star(\alpha)}}\right)^n
	$$ 
	then i.i.d. points $X_1, \dots, X_m$ from ${\mathbb P}_n$ are $\alpha$-linearly separable with probability greater than $1-\delta$, with separation hyperplane for any non-zero point $X_j=(x_1, \dots, x_n)$ given by \eqref{eq:sephyp} with coefficients $c_i$ defined in \eqref{eq:halpha-def-short}:
	$$
		c_i= \frac{\alpha x_i}{1+\alpha|x_i|}, \quad i=1,\dots, n, \quad\quad c_0 = \alpha \sum_{i=1}^n c_i x_i.
	$$
\end{theorem}

%
%
%

Theorem \ref{th:logprod} not only states that exponentially many points from a product of log-concave distributions are linearly separable, but ensures that the separating hyperplane for any point can be constructed without information about other points, and without any information about the component distributions except for the fact that they are isotropic and log-concave. 

For $\alpha=1$, the exponential one-shot separability bound from Theorem \ref{th:logprod} extends by affine invariance to arbitrary log-concave product distributions.

\begin{corollary}\label{cor:logprod}
	Let ${\mathbb P}=\{{\mathbb P}_1, \dots, {\mathbb P}_n, \dots\}$ be a family of product distributions such that all component distributions are log-concave. Then ${\mathbb P}$ has exponential one-shot separability with parameters $a_{{\mathbb P},1}=1$ and $c_{{\mathbb P},1}\leq 2\sqrt{2}-2=0.8284...$. Further, for any $\delta\in(0,1)$, if
	$$
	m < \sqrt{\delta} \left(\frac{1}{\sqrt{2\sqrt{2}-2}}\right)^n = \sqrt{\delta} \left(1.09868...\right)^n 
	$$ 
	then i.i.d. points $X_1, \dots, X_m$ from ${\mathbb P}_n$ are linearly separable with probability greater than $1-\delta$.
\end{corollary}

In \cite{MR4524330}, we announced that $c_{\cal F}(1)<1$ for the class ${\cal F}$ of all log-concave distributions on ${\mathbb R}$, and posed the problem of determining the exact value of $c_{\cal F}(1)$ as an open question. In \cite{MR4524330}, we only reported the upper bound $c_{\cal F}(1) \leq 1-2\cdot 10^{-5}$, as well as the lower bound
$$
c_{\cal F}(1) \geq c_L(1) = \frac{3}{4}+\frac{e}{16}\int_1^\infty \frac{e^{-t}}{t}dt \approx 0.7872,
$$
where $L$ is the Laplace distribution, see Proposition \ref{prop:oneshotdexp}. All other log-concave distributions $\mu$ we investigated satisfy $c_\mu(1) \leq c_L(1)$, hence it may be that $c_{\cal F}(1) = c_L(1)$. 
In recent work \cite{brazitikos2025sharp}, the authors (a) confirmed that $c_\mu(1) \leq c_L(1)$ for all \emph{symmetric} log-concave distributions $\mu$, and (b) proved the upper bound 
	$
		c_{\cal F}(1) \leq 1-(4e)^{-1} \approx 0.908
	$
in the general, non-symmetric case. 
\begin{revisionblock}
In this work, Theorem~\ref{th:sharp-logconcave-transform} improves
the bound to
\[
 c_{\cal F}(1)\le 2\sqrt2-2=0.828427\ldots
\]
The exact value of $c_{\cal F}(1)$ remains open, with the bounds
\[
 0.7872\ldots=c_L(1)\le c_{\cal F}(1)\le2\sqrt2-2.
\]
\end{revisionblock}


\section{Exponential one-shot separability for general log-concave distributions}\label{sec:one-shot:general_log_concave}

Let us now discuss exponential one-shot separability with $\alpha=1$ for an arbitrary family ${\mathbb P}=\{{\mathbb P}_1, \dots, {\mathbb P}_n, \dots\}$ of non-degenerate log-concave distributions. Because log-concavity and $c({\mathbb P}_n,1)$ are invariant under invertible affine transformations, we may assume that all distributions ${\mathbb P}_n$ are isotropic with densities $\rho_n$. Quantity 
$$
L_{{\mathbb P}_n} = \left( \sup\limits_{z \in {\mathbb R}^n} \rho_n(z) \right)^{1/n}
$$
is called the isotropic constant of ${\mathbb P}_n$. Brazitikos, Giannopoulos and Pafis \cite{MR4685699} proved that 
\begin{equation}\label{eq:Brazitikos}
	c({\mathbb P}_n,1) \leq \exp\left(-\frac{a n}{L^2_{{\mathbb P}_n}}\right)
\end{equation}
for some absolute constant $a>0$ and all sufficiently large $n$. 

In 1986, Bourgain asked whether any convex body in ${\mathbb R}^n$ of unit volume has a hyperplane section whose $(n-1)$-dimensional volume is at least a universal constant. This statement, known as \emph{hyperplane conjecture}, or \emph{slicing conjecture}, later proved to be equivalent to several central questions in probability theory and convex geometry. One of its equivalent formulations is an upper bound
\begin{equation}\label{eq:hyp}
	L_{{\mathbb P}_n} \leq C 
\end{equation}
for some constant $0<C<\infty$ independent of the dimension. In a recent breakthrough, Klartag and Lehec \cite{MR4956618} confirmed this conjecture, culminating a long chain of previous partial results. Combining \eqref{eq:Brazitikos} with \eqref{eq:hyp}, we conclude that exponential one-shot separability holds for general log-concave distributions.

\begin{theorem}\label{th:logconc}
An arbitrary family ${\mathbb P}=\{{\mathbb P}_1, \dots, {\mathbb P}_n, \dots\}$ of log-concave distributions has exponential one-shot separability (see Definition \ref{def:oneshotiid}) with some parameters $a_{\mathbb P}<\infty$ and $c_{\mathbb P}\leq c^*$, where $c^*<1$ is a universal constant. In particular, for any $\delta\in(0,1)$, if
$$
m < \sqrt{\frac{\delta}{a_{\mathbb P}}} \left(\frac{1}{\sqrt{c^*}}\right)^n
$$ 
then i.i.d. points $X_1, \dots, X_m$ from ${\mathbb P}_n$ are linearly separable 
with probability greater than $1-\delta$. 
\end{theorem}


Theorem \ref{th:logconc} is a far-reaching generalization of Theorem \ref{th:logprod} from product log-concave distributions to general log-concave distributions. On the other hand, the power of Theorem \ref{th:logprod} is that it provides bounds with fully explicit constants, as well as an explicit method for constructing the separating hyperplanes. We pose the corresponding strengthening of Theorem \ref{th:logconc} as an open problem.

\begin{problem}
	What is the optimal value of constant $c^*$ in Theorem \ref{th:logconc}? How to construct the corresponding separating hyperplanes?
\end{problem} 

To have any explicit $c^*<1$ in Theorem \ref{th:logconc}, we need (a) a version of \eqref{eq:Brazitikos} with explicit constant $a$, and (b) a version of \eqref{eq:hyp} with explicit $C$. In \cite{MR4956618}, the authors comment that ``in principle, one could extract from our proof (of the hyperplane conjecture) an explicit – though absurdly large – upper bound (for $C$)''.

\section{Learnability of one-shot separability and generalization bounds for arbitrary and unknown distributions}\label{sec:learnability}

As follows immediately from Proposition \ref{prop:oneshot} and \ref{prop:oneshotperturb}, an important determinant of successful one-shot learning is the quantity $c(\mathbb{P}_n,\alpha)$ defined in (\ref{eq:expected_separability_error}). This quantity  can be interpreted as expected optimal separability error. It explicitly depends on the knowledge of distribution $\mathbb{P}_n$ and on the value of threshold $\alpha$. In the previous sections of this work we showed how this knowledge can be exploited to derive closed-form solutions to one-shot separability problems. In this section we will focus on the setting in which no prior knowledge of $\mathbb{P}_n$ is available. 

Hence instead of deriving solutions analytically, the central question is:

\begin{itemize}
\item [] {\it Can one-shot separability  be learned from empirical data?}
\end{itemize}

In order to answer this question, we need to specify a class of models implementing learned solutions first. Let $F:\Real^n\rightarrow\Real^n$ be a map associating a point $X$ with a normal vector $F(X)$ defining the halfspace $\boldsymbol{H}_X(F)\in\mathbb{H}$:
\begin{equation}\label{eq:model_half_space}
\boldsymbol{H}_X(F)=\{ Z\in \Real^n \ | \ (Z- X,F(X)) \geq 0 \}
\end{equation}

Let $\mathbb{F}$ be a family of such maps. Here we are interested in the case when the family $\mathbb{F}$ is a family of some appropriately chosen neural networks. Let $\mathcal{NN}(W,L,k,q,d,p,l)$ stand for the class of neural networks with $W$ weights, $L$ layers, $k$ computational units (neurons),  piece-wise polynomial activation functions whose degree is at most $l$ and with no more than $p$ such segments in each activation function, $q$ inputs, and $d$ outputs.  In what follows we will assume that
\[
\mathbb{F}=\mathcal{NN}(W,L,k,n,n,p,l).
\]

Similar to (\ref{eq:expected_separability_error}), one can introduce the following quantities
\begin{equation}\label{eq:separability_error_F:1}
c_{\mathbb{F}}(\mathbb{P}_n,\alpha)=\mathbb{E}[\inf_{F\in\mathbb{F}}\mathbb{P}_n(\boldsymbol{H}_{\alpha X}(F))]
\end{equation}
and
\begin{equation}\label{eq:separability_error_F:2}
\bar{c}_{\mathbb{F}}(\mathbb{P}_n,\alpha)=\inf_{F\in\mathbb{F}}\mathbb{E}[\mathbb{P}_n(\boldsymbol{H}_{\alpha X}(F))].
\end{equation}
Note that $c_{\mathbb{F}}(\mathbb{P}_n,\alpha)\leq \bar{c}_{\mathbb{F}}(\mathbb{P}_n,\alpha)$. This  inequality, however, turns into equality for some families $\mathbb{F}$, e.g., those comprising just one element or containing an $F^\ast\in\mathbb{F}$ for which $\boldsymbol{H}_{\alpha X}(F^\ast)=\boldsymbol{H}^\ast(\alpha X)$ (a minimizer of $\phi$ in (\ref{eq:oneshotphi})). 

In view of (\ref{eq:model_half_space}),  (\ref{eq:separability_error_F:1}), (\ref{eq:separability_error_F:2}), learning one-shot separability translates into the task of identifying a  mapping $F\in\mathbb{F}$, from empirical data, for which the value of $\mathbb{E}[\mathbb{P}_n(\boldsymbol{H}_{\alpha X}(F))]$ is sufficiently close to $\bar{c}_{\mathbb{F}}(\mathbb{P}_n,\alpha)$. A standard approach to inferring such a mapping involves minimization of a suitable empirical risk functional. For a multiset $\mathcal{T}_N$ comprising $N$ independent samples from $\mathbb{P}_n$, $\mathcal{T}_N=\{X_1,\dots,X_N\}$, we will consider the following  empirical risk functional: 
\begin{equation}\label{eq:empirical_risk_one_shot}
\hat{c}(F,\mathcal{T}_N,\alpha)= \frac{1}{{\lfloor{N/2}\rfloor}}\sum_{i=1}^{\lfloor{N/2}\rfloor} e(F,((X_{2i-1},X_{2i}),0), \alpha), 
\end{equation}
where
\[
e(F,((X,Y),\ell),\alpha)=\left\{\begin{array}{ll} 0, & \theta((Y- \alpha X,F(\alpha X)))=\ell \\
1, & \mathrm{otherwise}\end{array}\right.,
\]
\[
\theta(a)=\left\{\begin{array}{ll}
                1, & a\geq 0 \\
                0, & a<0.
            \end{array}
            \right.
\]
If $F$ is such that $\hat{c}(F,\mathcal{T}_N,\alpha)=0$ then the hyperplanes
\[
(Y-\alpha X_{2i-1},F(\alpha X_{2i-1}))=0
\]
successfully separate all pairs $X_{2i},\alpha X_{2i-1}$ with $X_{2i}, \alpha X_{2i-1} \in \mathcal{T}_N$, $i=1,\dots,\lfloor{N/2}\rfloor$. Indeed, the point $\alpha X_{2i-1}$ belongs to the hyperplane whilst  $(X_{2i}-\alpha X_{2i-1},F(\alpha X_{2i-1}))<0$ resulting in the desired separation.

Finally, suppose that there is a training algorithm $\mathcal{A}(\mathcal{T}_N,\mathbb{F})$ (deterministic or randomized)  taking  $\mathcal{T}_N$ as an input and returning an element from $\mathbb{F}$.

Theorem \ref{thm:learning_one_shot} shows that, under some mild conditions, minimization of (\ref{eq:empirical_risk_one_shot}) is sufficient for learning one-shot separability when the distribution $\mathbb{P}_n$ is unknown. In fact, for any neural network $F$ returned by the training algorithm, the expected one-shot separability error $\mathbb{E}[\mathbb{P}_n(\boldsymbol{H}_{\alpha X}(F))]$ is controlled by empirical risk (\ref{eq:empirical_risk_one_shot}) plus an additional term balancing network's capacity and size of the training sample. 

\begin{theorem}\label{thm:learning_one_shot} Let $\delta,\Delta \in (0,1)$, $\alpha\in(0,1]$,  $\mathcal{T}_N$ be a multiset comprising $X_1,\dots,X_N$, $N\geq 2$ i.i.d. points from some unknown distribution $\mathbb{P}_n$, and $F=\mathcal{A}(\mathcal{T}_N,\mathcal{NN}(W,L,k,n,n,p,l))$, $l\geq 2$ be a neural network from $\mathcal{NN}(W,L,k,n,n,p,l)$ derived from $\mathcal{T}_N$. With probability at least $1-\Delta$ (over the draw of $\mathcal{T}_N$), the learned network $F$ satisfies the following property:

\vspace{2mm}

If $m$ is chosen such that

\begin{equation}\label{eq:learned_capacity}
m < \sqrt{\frac{\delta}{\hat{c}(F,\mathcal{T}_N,\alpha) + \epsilon(N,\Delta)}},
\end{equation}
where
\begin{equation}\label{eq:epsilon_N}
\begin{array}{l}
\epsilon(N,\Delta)=\\
2\left[\frac{2}{\lfloor{\frac{N}{2}}\rfloor}\left(\tilde{L}\ln(2)+\tilde{W}\tilde{L}\ln \left(4 e \lfloor{\frac{N}{2}}\rfloor \tilde{k} p (l+1)^{\tilde{L}-1}\right)+\ln\left(\frac{4}{\Delta}\right)\right)\right]^{\frac{1}{2}}\\
\tilde{W}=W + 3n + 2n + (L-1)n + 4n + 3n,  \\ \tilde{L}=L +3, \\ 
\tilde{k}=k +2n + Ln + 3n +1. 
\end{array}
\end{equation}
 then for $m$ i.i.d. points $Z_1,\dots, Z_m$ drawn from $\mathbb{P}_n$, with probability at least $1-\delta$ (over the draw of $Z_1,\dots, Z_m$):

$$(Z_j-\alpha Z_{i},F(\alpha Z_{i}))<0, \ \mbox{for all} \ i,j\in\{1,\dots,m\}, \ j\neq i.$$

\end{theorem}

\begin{proof} The proof is essentially contained in the following lemma.

\begin{lemma}\label{lem:learning_oneshot} Let $\Delta\in(0,1)$, and let 
\[
\mathcal{T}_N= X_1,X_2, \dots X_N, \ N\geq 2,
\]
be a finite sample of points independently drawn from  some distribution $\mathbb{P}_n$. Suppose that
\[
F=\mathcal{A}(\mathcal{T}_N,\mathcal{NN}(W,L,k,n,n,p,l)), \ l\geq 2
\]
is a neural network from $\mathcal{NN}(W,L,k,n,n,p,l)$ derived from $\mathcal{T}_N$.

Then the following holds with probability greater than $1-\Delta$ over the draw of $\mathcal{T}_N$:
\begin{equation}\label{eq:bound_learning}
\bar{c}_{\mathbb{F}}(\mathbb{P}_n,\alpha) \leq\mathbb{E}[\mathbb{P}_n(\boldsymbol{H}_{\alpha X}(F))]\leq  \hat{c}(F,\mathcal{T}_N,\alpha)+\epsilon(N,\Delta),
\end{equation}
\[
\begin{array}{l}
\epsilon(N,\Delta)=\\
\left[\frac{8}{\lfloor{\frac{N}{2}}\rfloor}\left(\tilde{L}\ln(2)+\tilde{W}\tilde{L}\ln \left(4 e \lfloor{\frac{N}{2}}\rfloor \tilde{k} p (l+1)^{\tilde{L}-1}\right)+\ln\left(\frac{4}{\Delta}\right)\right)\right]^{\frac{1}{2}}.
\end{array}
\]
\end{lemma}
\begin{proof} The proof is organized into three steps. In the first step we show that  mappings effectively implementing half-spaces of interest can be realized by an appropriately chosen auxiliary neural network. Note that a training algorithm used to compute $F$ optimizes the weights of $F$ rather than the weights of this latter auxiliary neural network. It  keeps all other parameters of $F$ such as the number of units, layers, and activation functions unchanged. In the second step we demonstrate that the original training sample can be transformed into an i.i.d. sample from a ``virtual'' distribution that is compatible with input-output dimension of the auxiliary network. In the third step, we show that training relevant parameters of the auxiliary neural network on samples from the ``virtual'' distribution is equivalent to learning optimal separability. We complete the proof by presenting relevant generalization bounds in terms of the lengths of the training sample. 

{\it Step 1}. Consider the following mapping :
\[
\begin{split}
&\theta((Y_i-\alpha X_i,F(\alpha X_i)))=\theta(\|Y_i-\alpha X_i+F(\alpha X_i)\|^2-\\
&\|Y_i-\alpha X_i\|^2 - \|F(\alpha X_i)\|^2),\\
& \ F\in \mathcal{NN}(W,L,k,n,n,p,l), \ l\geq 2,
\end{split}
\]
where $F$ is  a neural network with piece-wise polynomial activation functions, and whose highest degree is at most $l$.  Each of the three squared-norm terms is computed by a layer of units with the
\emph{squaring activation}. The activation, as a polynomial, has degree exactly $2$. 

Therefore, the mapping $\theta$ can be implemented by a neural network
\[
\phi(F)\in\mathcal{NN}(\tilde{W}, \tilde{L}, \tilde{k}, 2n, 1,p,l), \ l\geq 2
\]
with 
\[
\begin{array}{l}
\tilde{W}=W + 3n + 2n + (L-1)n + 4n + 3n, \\ \tilde{L}=L +3, \\ \tilde{k}=k +2n + Ln + 3n +1
\end{array}
\]
in which the additional 
\[
3n + 2n + (L-1)n + 4n + 3n
\]
weights are all fixed (see Fig. \ref{fig:neural_net_embedding}).  Indeed, computing $\theta((Y_i-\alpha X_i,F(\alpha X_i)))$  involves: 
\begin{itemize}
\item computational nodes and weights required to compute the mapping $F$($W$ weights, $k$ computational nodes, $L$ layers),
\item $Y_i-\alpha X_i$ ($n$ linear computational units and $2n$ weights),
\item $\alpha X_i$ ($n$ linear computational units and $n$ weights),
\item additional $n$ auxiliary weights (all equal to $1$) needed to ``transfer'' $\alpha X_i$ into $F(\cdot)$, 
\item an auxiliary ``identity'' block $I_n$ ($L$ layers, $Ln$ linear computational nodes, and $(L-1)n$ weights) needed to propagate $Y-\alpha X$ through the network whilst preserving classical feed-forward layered architecture, 
\item $n$ auxiliary weights needed to pass $Y_i-\alpha X_i$ into $I_n$
\item quantities $f^2_1=(Y_i-\alpha X_i)_j^2$, $j=1,\dots,n$ ($n$ computational units with quadratic activation functions and $n$ weights)
\item quantities $f^2_2=(Y_i-\alpha  X_i +  F(\alpha X_i))_j^2$, $j=1,\dots,n$ ($n$ computational units with quadratic activation functions and $2n$ weights)
\item quantities $f^2_3=(F(\alpha X_i))_j^2$, $j=1,\dots,n$ ($n$ computational units with quadratic activation functions and $n$ weights)
\item $3n$ weights to implement $\|Y_i-\alpha X_i+F(\alpha X_i)\|^2-\|Y_i-\alpha X_i\|^2 - \|F(\alpha X_i)\|^2$
\item one threshold computational unit $\theta$.
\end{itemize}

\begin{figure}
\centering
\includegraphics[width=0.95\columnwidth]{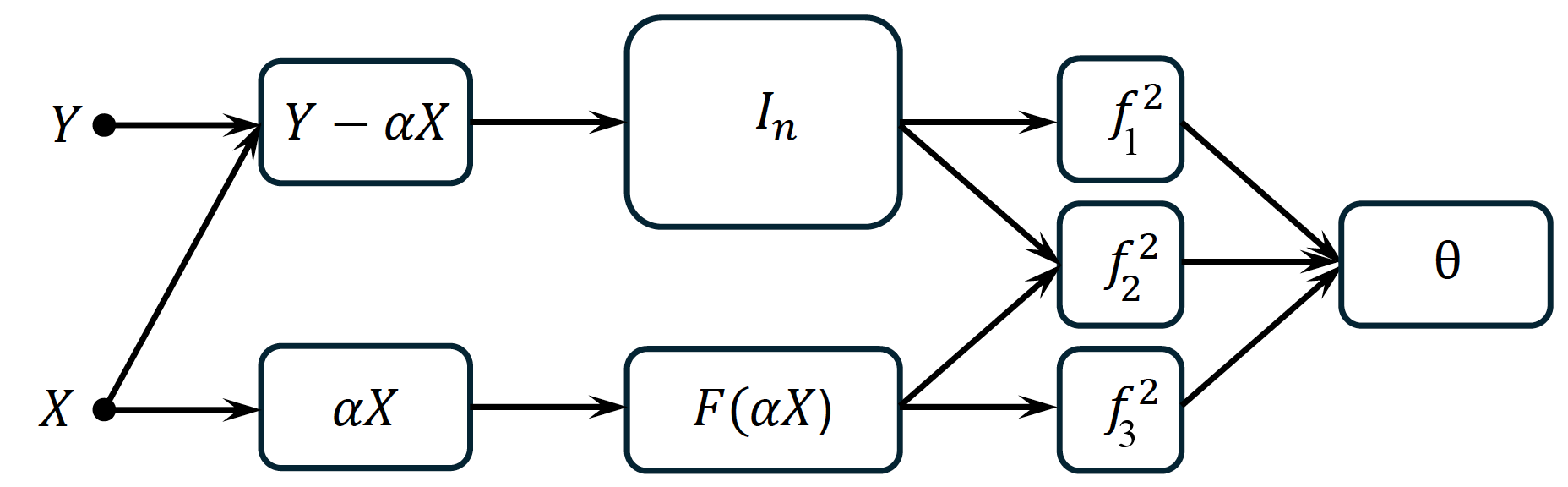}
\caption{A diagram showing implementation of the mapping $\theta((Y-\alpha X,F(\alpha X)))$ by a feedforward neural network with piece-wise polynomial activation functions whose degree is at most $l$, $l\geq 2$. The implementation requires $3n + 2n + (L-1)n + 4n + 3n$ additional weights: $3n$ in the first, $2n$ in the second, $(L-1)n$ in $L$ intermediate layers in the block labeled by $I_n$ consisting of $L$ identity mappings, $4n$ in the subsequent ``squaring'' layer, and $3n$ in the final output layer. The number of layers is $L+3$: the first linear layer, $L$ layers needed to implement $F(\cdot)$, one ``squaring'' layer, and the final  threshold layer.}\label{fig:neural_net_embedding}
\end{figure}

{\it Step 2}. Consider the training sample $\mathcal{T}_N$. Given that $X_1,\dots,X_N$ are all independently drawn from $\mathbb{P}_n$, we can construct a sample $S_{r}$, $r=\lfloor{N/2}\rfloor$ (the number of training pairs),
\[
S_{r}=\{(X_1, X_2, \ell_1), (X_3,X_4,\ell_2) , \dots, (X_{2{r}-1}, X_{2r}, \ell_{r})\}
\]
where $(X_{2i-1}, X_{2i}, \ell_i)$, $i=1,\dots,r$ are points from the virtual product distribution $\tilde{\mathbb{P}}_n= \mathbb{P}_n\times\mathbb{P}_n\times\rho$, $\rho:\{0,1\}\rightarrow \Real$, $\rho(0)=1, \rho(1)=0$. Note that, with probability $1$, 
\[
\ell_i= 0, \ i=1,\dots,r,
\]
and that $(X_{2i-1}, X_{2i}, 0)$, $i=1,\dots,r$ are all independently sampled from $\tilde{\mathbb{P}}_n$ by construction (since the pairs use \emph{disjoint} blocks of indices of the i.i.d.\ sequence
$X_1,\dots,X_N$, the triples $(X_{2i-1},X_{2i},\ell_i)$, $i=1,\dots,r$, are themselves
i.i.d.).

{\it Step 3}. Introduce
\[
er(\phi(F),((X,Y),\ell))=\left\{\begin{array}{ll} 0, & \phi(F,(X,Y))=\ell \\
1, & \mathrm{otherwise}\end{array}\right.
\]
and, recalling (\ref{eq:empirical_risk_one_shot}), observe that, since $\rho(1)=0$,
\[
\hat{c}(F,\mathcal{T}_N,\alpha)= \frac{1}{r}\sum_{i=1}^{r} er(\phi(F),((X_{2i-1},X_{2i}),0)) 
\]
with probability $1$. Furthermore, by our design of $\phi(F)$ and  $er$,
\begin{equation}\label{eq:equivalence_of_expectations}
\begin{split}
\mathbb{E}_{(X,Y,\ell)\sim \tilde{\mathbb{P}}_n}[e(F,((X,Y),\ell),\alpha)]=\\
\mathbb{E}_{(X,Y,\ell)\sim \tilde{\mathbb{P}}_n}[er(\phi(F),((X,Y),\ell))],\\
\mathbb{E}_{(X,Y)\sim \mathbb{P}_n\times \mathbb{P}_n}[e(F,((X,Y),0),\alpha)]=\\\mathbb{E}_{(X,Y)\sim \mathbb{P}_n\times \mathbb{P}_n}[er(\phi(F),((X,Y),0))].
\end{split}
\end{equation}
Moreover, since $\rho(1)=0$,
\[
\begin{split}
\mathbb{E}_{(X,Y,\ell)\sim \tilde{\mathbb{P}}_n}[er(\phi(F),((X,Y),\ell))]=\\
\mathbb{E}_{(X,Y)\sim \mathbb{P}_n\times \mathbb{P}_n} [er(\phi(F),((X,Y),0))]
\end{split}
\]
 with probability $1$.

According to the Fubini theorem
\begin{equation}\label{eq:Fubini}
\begin{split}
\mathbb{E}_{(X,Y)\sim \mathbb{P}_n\times\mathbb{P}_n}[e(F,((X,Y),0),\alpha)]=\\
\mathbb{E}_{X\sim\mathbb{P}_n}[\mathbb{E}_{Y\sim \mathbb{P}_n}[e(F,((X,Y),0),\alpha)]]=\\
\mathbb{E}[\mathbb{P}_n(\boldsymbol{H}_{\alpha X}(F))].
\end{split}
\end{equation}
The class of binary functions from $\Real^{2n}\rightarrow\{0,1\}$  realizable by 
\[
\begin{split}
\theta((Y- \alpha X,F(\alpha X))), (X,Y)\in\Real^{2n},\\   F\in  \mathcal{NN}(W,L,k,n,n,p,l)
\end{split}
\]
is not larger than the class of functions realizable by $\mathcal{NN}(\tilde{W},\tilde{L},\tilde{k},2n,1,p,l)$ with threshold unit at the output. This follows from the fact that the latter class realizes every map $\theta$ above.

Therefore
\[
\begin{split}
&\mathbb{P}\left(|\hat{c}(F,\mathcal{T}_N,\alpha) - \mathbb{E}_{(X,Y)\sim \mathbb{P}_n\times\mathbb{P}_n}[e(F,((X,Y),0),\alpha)]| \geq \epsilon \right. \\ 
& \left. \mbox{for some} \ F\in  \mathcal{NN}(W,L,k,n,n,p,l) \right)= \\
&  \mathbb{P}\left(|\hat{c}(F,\mathcal{T}_N,\alpha) - \mathbb{E}[\mathbb{P}_n(H_{\alpha X}(F))]| \geq \epsilon \right. \\
& \left. \mbox{for some} \ F\in  \mathcal{NN}(W,L,k,n,n,p,l) \right)= \\
& \mathbb{P}\left(|\hat{c}(F,\mathcal{T}_N,\alpha) - \mathbb{E}_{(X,Y)\sim \mathbb{P}_n\times\mathbb{P}_n}[er(\phi(F),((X,Y),0))]| \geq \epsilon \right. \\ 
& \left. \mbox{for some} \ F\in  \mathcal{NN}(W,L,k,n,n,p,l) \right)\leq \\
&\mathbb{P}\left(|\hat{c}(F,\mathcal{T}_N,\alpha) - \mathbb{E}_{(X,Y)\sim \mathbb{P}_n\times\mathbb{P}_n}[er(\phi(F),((X,Y),0))]| \geq \epsilon \right. \\
& \left. \mbox{for some} \ \phi(F) \in  \mathcal{NN}(\tilde{W},\tilde{L},\tilde{k},2n,1,p,l) \right),
\end{split}
\]
where the first equality follows from (\ref{eq:Fubini}), and the second equality follows from (\ref{eq:equivalence_of_expectations}). 
According to Theorem 4.3 \cite{anthony2009neural}, for any $\epsilon\in(0,1)$ the latter probability is bounded from above by
\[
4 \Pi(2r)\exp\left(-\frac{\epsilon^2 r}{8}\right),
\]
where (see \cite{anthony2009neural} Theorem 8.8)
\[
\Pi(s)\leq 2^{\tilde{L}}\left(2 e s \tilde{k} p (l+1)^{\tilde{L}-1}\right)^{\tilde W \tilde L}.
\]
Hence
\[
\begin{split}
&\mathbb{P}\left(|\hat{c}(F,\mathcal{T}_N,\alpha) - \mathbb{E}[\mathbb{P}_n(H_{\alpha X}(F))]| \geq \epsilon \right.\\
& \left. \mbox{for some} \ F\in  \mathcal{NN}(W,L,k,n,n,p,l) \right)\\
&\leq 4 \cdot 2^{\tilde{L}}\left(4 e r \tilde{k} p (l+1)^{\tilde{L}-1}\right)^{\tilde W \tilde L} \exp\left(-\frac{\epsilon^2 r}{8}\right).
\end{split}
\]
Denoting 
\[
2^{\tilde{L}+2}\left(4 e r \tilde{k} p (l+1)^{\tilde{L}-1}\right)^{\tilde W \tilde L} \exp\left(-\frac{\epsilon^2 r}{8}\right)=\Delta
\]
and applying natural logarithm to both sides of the equality we observe that
\[
\frac{8}{r}\left((\tilde{L}+2)\ln(2)+\tilde{W}\tilde{L}\ln \left(4 e r \tilde{k} p (l+1)^{\tilde{L}-1}\right)-\ln(\Delta)\right)=\epsilon^2.
\]

Therefore the following holds, with probability at least $1-\Delta$ 
\[
\bar{c}_{\mathbb{F}}(\mathbb{P}_n,\alpha)\leq \mathbb{E}[\mathbb{P}_n(H_{\alpha X}(F))] \leq \hat{c}(F,\mathcal{T}_N,\alpha) + \epsilon(N,\Delta),
\]
where, recalling $r=\lfloor{N/2}\rfloor$,
\[
\begin{array}{l}
\epsilon(N,\Delta)=\\
\left[\frac{8}{ \lfloor{\frac{N}{2}}\rfloor}\left(\tilde{L}\ln(2)+\tilde{W}\tilde{L}\ln \left(4 e  \lfloor{\frac{N}{2}}\rfloor \tilde{k} p (l+1)^{\tilde{L}-1}\right)+\ln\left(\frac{4}{\Delta}\right)\right)\right]^{\frac{1}{2}}
\end{array}
\]
coincides with the quantity defined in \eqref{eq:epsilon_N}, if $\epsilon(N,\Delta)<1$. For $\epsilon(N,\Delta)\geq 1$ the above inequality holds automatically as $\mathbb{E}[\mathbb{P}_n(H_{\alpha X}(F))]\leq 1$ for all $F$ and $\hat{c}(F,\mathcal{T}_N,\alpha)\geq 0$.
\end{proof}
















Let us now continue with the proof of Theorem \ref{thm:learning_one_shot}. Define the event $E_{\text{train}}$ that the generalization bound established in Lemma \ref{lem:learning_oneshot} holds:

$$E_{\text{train}}: \ \mathbb{E}[\mathbb{P}_n(\boldsymbol{H}_{\alpha X}(F))]\leq \hat{c}(F,\mathcal{T}_N,\alpha) + \epsilon(N,\Delta).$$

According to Lemma \ref{lem:learning_oneshot}, $\mathbb{P}(E_{\text{train}}) \geq 1-\Delta$. Now, assume that $\mathcal{T}_N$ and $F$ are such that the event $E_{\text{train}}$ has occurred.  We now treat the network $F$ and $\mathcal{T}_N$ as fixed. Let $Z_1, \dots, Z_m$ be the new i.i.d. test points. We define the failure event for a pair $(i, j)$ with $i \neq j$ as:

$$B_{ij}: \ Z_j \in \boldsymbol{H}_{\alpha Z_i}(F).$$

The probability of this specific pair failing, conditioned on the training set $\mathcal{T}_N$ and $F$ satisfying $E_{\text{train}}$, is determined by the expected capacity of the fixed network:

$$\mathbb{P}(B_{ij} \mid \mathcal{T}_N, F) = \mathbb{E}_{Z \sim \mathbb{P}_n}[\mathbb{P}_n(\boldsymbol{H}_{\alpha Z}(F))].$$

Since we assumed $E_{\text{train}}$ holds, we have the bound:

$$\mathbb{P}(B_{ij} \mid \mathcal{T}_N, F) \leq \hat{c}(F,\mathcal{T}_N,\alpha) + \epsilon(N,\Delta).$$

We want to bound the probability that any pair fails to separate. There are $m(m-1)$ ordered pairs $(i,j)$ with $i \neq j$. Since $m(m-1) < m^2$, by the Union Bound:

$$
\begin{array}{l}
\mathbb{P}\left(\bigcup_{i \neq j} B_{ij} \Bigg| \mathcal{T}_N, F\right) \leq \sum_{i \neq j} \mathbb{P}(B_{ij} \mid \mathcal{T}_{N}, F) \\
< m^2 \left( \hat{c}(F,\mathcal{T}_N,\alpha) + \epsilon(N,\Delta) \right).
\end{array}
$$

We require this failure probability to be at most $\delta$.  For this, it suffices to have

$$m^2 \left( \hat{c}(F,\mathcal{T}_N,\alpha) + \epsilon(N,\Delta) \right) \leq \delta,$$
which holds whenever
$$m < \sqrt{\frac{\delta}{\hat{c}(F,\mathcal{T}_N,\alpha) + \epsilon(N,\Delta)}}.$$

Thus, provided that $\mathcal{T}_N$, $F$ are such that the training event $E_{\text{train}}$ occurs (which, according to Lemma \ref{lem:learning_oneshot}, happens with probability $\geq 1-\Delta$ for every $F$ from the chosen family of maps), and $m$ satisfies the condition above, the test points are perfectly separated with probability at least $1-\delta$.

\end{proof}


Theorem \ref{thm:learning_one_shot} shows that learning one-shot separability from empirical data may indeed be possible without any knowledge of the distribution $\mathbb{P}_n$. In this respect, it generalizes our earlier statements by going beyond SmAC and log-concave distributions for which the function $F$ admits simple closed-form expression (see Theorem \ref{th:logprod}). We also note that the bound in Theorem \ref{thm:learning_one_shot} suggests that  even when ${\hat{c}(F,\mathcal{T}_N,\alpha)}=0$,  separating exponentially many points may potentially require exponentially large training datasets $\mathcal{T}_N$. 

The next theorem shows that this is indeed the case:  even for the  ''easy'' setting, when $\alpha=1$, for every training algorithm there is a distribution on which the algorithm fails to construct a model capable of separating exponentially many points  unless the size of the training sample grows exponentially in $n$. Yet, for this distribution exponentially many points could be successfully separated by a mere affine map. In the statement, ``$F$ separates $Z_1,\dots,Z_m$'' means that $(Z_j-Z_i,F(Z_i))<0$ for all $i\neq j$, as in Theorem \ref{thm:learning_one_shot} with $\alpha=1$. 

\begin{theorem}\label{thm:lower_bound_one_shot}
Let $\delta\in(0,1)$, $k\ge1$, and let $m$ and $n$ be positive integers with $m\ge120$ and $m^2\le 2^{\,n-k}$. Let $\mathbb{F}$ be an arbitrary family of maps $F:\Real^n\rightarrow\Real^n$, and let $\mathcal{A}(\mathcal{T}_N,\mathbb{F})$ be an arbitrary training algorithm, deterministic or randomized, that takes a multiset $\mathcal{T}_N=\{X_1,\dots,X_N\}$ as an input and returns an element of $\mathbb{F}$. Suppose that
\begin{equation}\label{eq:N_linear_in_m}
N\ \le\ \frac{3}{256\ln 2}\,\Bigl\lfloor \frac m2\Bigr\rfloor\,\ln\frac1\delta .
\end{equation}
Then there exists a probability measure $\mathbb{P}_n$ on $\Real^n$ with the following two properties.
\begin{itemize}
\item[(a)] The support of $\mathbb{P}_n$ is a finite linearly separable set, and there is an affine map $F^\ast:\Real^n\rightarrow\Real^n$ such that $(Z-X,F^\ast(X))<0$ for all distinct points $X,Z$ of the support. Consequently $F^\ast$ separates $m$ i.i.d. points $Z_1,\dots,Z_m$ from $\mathbb{P}_n$ with probability at least $1-m^2 2^{-n}\ge 1-2^{-k}$.
\item[(b)] If $X_1,\dots,X_N$ are i.i.d. points from $\mathbb{P}_n$, then with probability at least $\delta/2$, over the draw of $\mathcal{T}_N$ and the internal randomness of $\mathcal{A}$, the map $F=\mathcal{A}(\mathcal{T}_N,\mathbb{F})$ separates $m$ i.i.d. points $Z_1,\dots,Z_m$ from $\mathbb{P}_n$ with probability at most $1/2$.
\end{itemize}
In particular, for every $b\in(1,\sqrt2)$, every integer
\begin{equation}\label{eq:n0}
n\ \ge\ n_0(b):=\max\Bigl\{\log_b120,\ \frac{2}{1-2\log_2b}\Bigr\},
\end{equation}
and every $\delta\in(0,1/2)$, with $m=\lceil b^n\rceil$: there is a distribution $\mathbb{P}_n$ on $\Real^n$ on which an affine map separates $m$ i.i.d. test points with probability at least $1-2(b^2/2)^n$, whereas no training algorithm can guarantee, with probability at least $1-\Delta$
over the training sample for some $\Delta<\delta/2$, one-shot separation of
$m$ i.i.d.\ test points with probability at least $1-\delta$ for every such
distribution unless
\[
N\ >\ \frac{3}{256\ln 2}\,\Bigl\lfloor \frac{b^n}2\Bigr\rfloor\,\ln\frac1\delta .
\]
\end{theorem}

\begin{proof}
The proof is essentially contained in the following lemma.

\begin{lemma}\label{lem:two_worlds}
Let $n\ge2$, $\delta\in(0,1)$, $\varepsilon\in(0,1/2]$, and let $N$ be a positive integer with
\begin{equation}\label{eq:N_small}
N\ \le\ \frac{\ln(1/\delta)}{2\varepsilon}.
\end{equation}
Let $\mathbb{F}$ and $\mathcal{A}$ be as in Theorem \ref{thm:lower_bound_one_shot}. Then there exist two finitely supported probability measures $\mathbb{P}_n^{+1}$, $\mathbb{P}_n^{-1}$ on $\Real^n$ such that:
\begin{itemize}
\item[(i)] for each $\sigma\in\{-1,+1\}$ there is an affine map $F^{\sigma}:\Real^n\rightarrow\Real^n$ with $(Z-X,F^{\sigma}(X))<0$ for all distinct $X,Z$ in the support of $\mathbb{P}_n^{\sigma}$;
\item[(ii)] there is $\sigma\in\{-1,+1\}$ such that, if $X_1,\dots,X_N$ are i.i.d. points from $\mathbb{P}_n^{\sigma}$, then with probability at least $\delta/2$ over the draw of $\mathcal{T}_N$ and the internal randomness of $\mathcal{A}$, the map $F=\mathcal{A}(\mathcal{T}_N,\mathbb{F})$ satisfies
\begin{equation}\label{eq:error_lower}
\mathbb{E}\bigl[\mathbb{P}_n^{\sigma}(\boldsymbol{H}_X(F))\bigr]\ \ge\ \frac{3}{64}\,\varepsilon(1-\varepsilon),
\end{equation}
where the expectation is over $X\sim\mathbb{P}_n^{\sigma}$;
\item[(iii)] for each $\sigma\in\{-1,+1\}$, if $X$ and $X'$ are independent points from $\mathbb{P}_n^{\sigma}$, then
\begin{equation}\label{eq:coincidence}
\prob(X=X')=2^{1-n}\bigl((1-\varepsilon)^2+\varepsilon^2\bigr)\ \le\ 2^{1-n}.
\end{equation}
\end{itemize}
\end{lemma}

\begin{proof}
The proof is organized into six steps. In the first step we construct the two measures and the two affine maps, and verify (iii); each measure is supported on points of two kinds, carrying mass $1-\varepsilon$ and $\varepsilon$ respectively, which we call heavy and light. In the second step we verify (i). The third step presents an anti-concentration bound for Rademacher sums. In the fourth step we observe that a training sample containing no light point has the same law under both measures. In the fifth step we show that at every heavy point, at least one of the two measures makes the learned map fail on a constant fraction of the light points. The sixth step selects the measure and produces estimate (\ref{eq:error_lower}) in (ii).

{\it Step 1: construction.} Put
\begin{equation}\label{eq:lambda_n}
\lambda_n=2\bigl(\sqrt{n-1}+1\bigr),\qquad C_n=\lambda_n(n-1),
\end{equation}
and let $\boldsymbol{Q}=\{-1,1\}^{n-1}$ be the vertex set of the $(n-1)$-dimensional cube. For $\sigma\in\{-1,+1\}$ define $\mathbb{P}_n^{\sigma}$ by
\begin{equation}\label{eq:two_worlds}
\begin{split}
\mathbb{P}_n^{\sigma}\bigl((x',0)\bigr)&=\frac{1-\varepsilon}{2^{\,n-1}},\\ 
\mathbb{P}_n^{\sigma}\bigl((\lambda_n v,\sigma)\bigr)&=\frac{\varepsilon}{2^{\,n-1}},\  x',v\in\boldsymbol{Q},
\end{split}
\end{equation}
where $(x',0)=(x_1,\dots,x_{n-1},0)$ and $(\lambda_n v,\sigma)=(\lambda_n v_1,\dots,\lambda_n v_{n-1},\sigma)$. We call the $2^{n-1}$ points $(x',0)$ {\it heavy} and the $2^{n-1}$ points $(\lambda_n v,\sigma)$ {\it light}. The two measures have the same heavy part; $\mathbb{P}_n^{+1}$ places its light mass $\varepsilon$ on the face $\{y_n=+1\}$ and $\mathbb{P}_n^{-1}$ on the face $\{y_n=-1\}$. Property (iii) follows: if $X,X'$ are independent points from $\mathbb{P}_n^{\sigma}$, the event $\{X=X'\}$ is the disjoint union over all $2^n$ atoms $Y$ of the support, of the events $\{X=Y,X'=Y\}$, hence
\[
\begin{split}
\prob(X=X')&=\sum_{Y}\mathbb{P}_n^{\sigma}(\{Y\})^2=2^{n-1}\Bigl(\frac{1-\varepsilon}{2^{n-1}}\Bigr)^2+2^{n-1}\Bigl(\frac{\varepsilon}{2^{n-1}}\Bigr)^2\\
&=2^{1-n}\bigl((1-\varepsilon)^2+\varepsilon^2\bigr),
\end{split}
\]
where the sum runs over all $2^n$ atoms, and $(1-\varepsilon)^2+\varepsilon^2\le1$. Finally, define the affine maps
\begin{equation}\label{eq:Fsigma}
\begin{split}
F^{\sigma}(Y)&=\bigl(y_1,\dots,y_{n-1},\ C_n(2y_n-\sigma)\bigr),\\
Y&=(y_1,\dots,y_n)\in\Real^n,
\end{split}
\end{equation}
so that $F^{\sigma}(X)=(x',-\sigma C_n)$ at a heavy point $X=(x',0)$ and $F^{\sigma}(Z)=(\lambda_n v,\sigma C_n)$ at a light point $Z=(\lambda_n v,\sigma)$. Note that $F^{+1}$ and $F^{-1}$ coincide on the heavy points up to the sign of the last coordinate, and that both have zero empirical risk (\ref{eq:empirical_risk_one_shot}) on every training sample without light points and without duplicates, by Step 2 below. 

{\it Step 2: verification of (i).} Every point of the support of $\mathbb{P}_n^{\sigma}$ is of the form $(\hat{x},0)$ (heavy) or $(\lambda_n\hat{x},\sigma)$ (light) for a unique vertex $\hat{x}\in\boldsymbol{Q}$, which we call the vertex of the point. Let $X\neq Z$ be in the support, let $\hat{x},\hat{z}\in\boldsymbol{Q}$ be their vertices, and let $k\ge0$ be the number of coordinates in which $\hat{x}$ and $\hat{z}$ differ, so that $(\hat{z},\hat{x})=(n-1)-2k$. If both points are heavy, then $k\ge1$ and
$(Z-X,F^{\sigma}(X))=(\hat{z}-\hat{x},\hat{x})=(\hat{z},\hat{x})-(n-1)=-2k<0$.
If $X=(\hat{x},0)$ is heavy and $Z=(\lambda_n\hat{z},\sigma)$ is light, then, since the last coordinate of $F^{\sigma}(X)$ is $-\sigma C_n$,
\[
\begin{array}{l}
(Z-X,F^{\sigma}(X))=\lambda_n(\hat{z},\hat{x})-(n-1)-C_n\ \le\\
(\lambda_n-1)(n-1)-\lambda_n(n-1)=-(n-1)<0.
\end{array}
\]
If $X=(\lambda_n\hat{x},\sigma)$ is light and $Z=(\hat{z},0)$ is heavy, then $F^{\sigma}(X)=(\lambda_n\hat{x},\sigma C_n)$ and
\[
\begin{array}{l}
(Z-X,F^{\sigma}(X))=\lambda_n(\hat{z},\hat{x})-\lambda_n^2(n-1)+(0-\sigma)\sigma C_n\le\\
\lambda_n(n-1)(1-\lambda_n)-C_n<0 ,
\end{array}
\]
because $\lambda_n>1$. If both points are light, then $k\ge1$, both last coordinates equal $\sigma$, and $(Z-X,F^{\sigma}(X))=\lambda_n^2\bigl((\hat{z},\hat{x})-(n-1)\bigr)=-2\lambda_n^2k<0$. This proves (i).

{\it Step 3: anti-concentration.} We claim that for every $f=(f_1,\dots,f_{n-1})\in\Real^{n-1}$ with $\rho=\|f\|>0$, and $v$ uniformly distributed on $\boldsymbol{Q}$,
\begin{equation}\label{eq:anticonc}
\prob\Bigl((v,f)>\frac{\rho}{2}\Bigr)\ \ge\ \frac{3}{32}.
\end{equation}
Indeed, put $S=(v,f)=\sum_{i=1}^{n-1}v_if_i$. Since the $v_i$ are independent with $\mathbb{E}v_i=0$ and $\mathbb{E}v_i^2=\mathbb{E}v_i^4=1$,
\[
\begin{array}{l}
\mathbb{E}S^2=\rho^2,\ \mathbb{E}S^4=\sum_if_i^4+3\sum_{i\neq j}f_i^2f_j^2\\ \le\ 3\Bigl(\sum_if_i^2\Bigr)^2=3\rho^4.
\end{array}
\]
Let $Z=S^2\ge0$ and $\theta=1/4$. By the Cauchy--Schwarz inequality,
\[
\begin{array}{l}
\rho^2=\mathbb{E}Z=\mathbb{E}\bigl[Z\,\mathbf{1}_{\{Z\le\theta\rho^2\}}\bigr]+\mathbb{E}\bigl[Z\,\mathbf{1}_{\{Z>\theta\rho^2\}}\bigr]
 \le\theta\rho^2+\\
\sqrt{\mathbb{E}Z^2}\,\sqrt{\prob(Z>\theta\rho^2)}
\ \le\ \theta\rho^2+\sqrt3\,\rho^2\sqrt{\prob(Z>\theta\rho^2)},
\end{array}
\]
whence $\prob(S^2>\rho^2/4)\ge(1-\theta)^2/3=3/16$. The law of $S$ is symmetric, because $v$ and $-v$ have the same distribution, so $\prob(S>\rho/2)=\frac12\prob(|S|>\rho/2)\ge3/32$, which is (\ref{eq:anticonc}).

{\it Step 4: a heavy-only training sample reveals nothing about $\sigma$.} Let $E_0$ be the event that $\mathcal{T}_N$ contains no light point. Since $\ln(1-\varepsilon)\ge-2\varepsilon$ for $\varepsilon\in(0,1/2]$, (\ref{eq:N_small}) gives
\[
\mathbb{P}_n^{\sigma}(E_0)=(1-\varepsilon)^N\ \ge\ \e^{-2\varepsilon N}\ \ge\ \delta\ \mbox{for both}\ \sigma\in\{-1,+1\}.
\]
Conditionally on $E_0$, the points $X_1,\dots,X_N$ are i.i.d. uniform on the heavy support $\{(x',0)\ |\ x'\in\boldsymbol{Q}\}$, and this conditional law does not depend on $\sigma$. We may therefore realise the two training experiments on a common probability space on which the event $E_0$ and, on $E_0$, the sample $\mathcal{T}_N$ and the output $F=\mathcal{A}(\mathcal{T}_N,\mathbb{F})$ (including the internal randomness of $\mathcal{A}$) are the same for $\sigma=+1$ and $\sigma=-1$. In what follows, probabilities over the draw of $\mathcal{T}_N$ refer to this common space.

{\it Step 5: at every heavy point, at least one of the two measures makes $F$ fail.} Fix a sample in $E_0$ and the resulting map $F$. For a heavy point $X=(x',0)$ write
\[
\begin{array}{l}
F(X)=\bigl(f_1(X),\dots,f_{n-1}(X),f_n(X)\bigr),\\  f'(X)=\bigl(f_1(X),\dots,f_{n-1}(X)\bigr),\qquad \rho(X)=\|f'(X)\|,
\end{array}
\]
where all $f_j(X)$ are real numbers determined by the algorithm; nothing is assumed about how they depend on $X$. Define two subsets of the heavy support,
\begin{equation}\label{eq:B_sigma}
\boldsymbol{B}_{\sigma}(F)=\bigl\{X=(x',0)\ \big|\ \sigma f_n(X)\ \ge\ -\rho(X)\bigr\},\ \sigma\in\{-1,+1\}.
\end{equation}
For every single heavy point $X$, the number $f_n(X)$ satisfies $f_n(X)\ge-\rho(X)$ or $-f_n(X)\ge-\rho(X)$ (both if $|f_n(X)|\le\rho(X)$). Hence
\begin{equation}\label{eq:B_cover}
\boldsymbol{B}_{+1}(F)\cup\boldsymbol{B}_{-1}(F)=\bigl\{(x',0)\ |\ x'\in\boldsymbol{Q}\bigr\}.
\end{equation}
We claim that
\begin{equation}\label{eq:light_fail}
\mathbb{P}_n^{\sigma}\bigl(\{Z\ \mbox{light}\ |\ Z\in\boldsymbol{H}_X(F)\}\bigr)\ \ge\ \frac{3}{32}\,\varepsilon\ \mbox{for all}\ X\in\boldsymbol{B}_{\sigma}(F).
\end{equation}
Indeed, let $X\in\boldsymbol{B}_{\sigma}(F)$ and let $Z=(\lambda_n v,\sigma)$ be a light point of $\mathbb{P}_n^{\sigma}$. Then
\begin{equation}\label{eq:fail_coord}
\begin{array}{l}
(Z-X,F(X))=\lambda_n\bigl(v,f'(X)\bigr)-\bigl(x',f'(X)\bigr)+\sigma f_n(X)
\ \ge\\
\lambda_n\bigl(v,f'(X)\bigr)-\sqrt{n-1}\,\rho(X)-\rho(X),
\end{array}
\end{equation}
where we used $|(x',f'(X))|\le\|x'\|\,\|f'(X)\|=\sqrt{n-1}\,\rho(X)$ and the defining inequality of $\boldsymbol{B}_{\sigma}(F)$. If $\rho(X)=0$, the right-hand side of (\ref{eq:fail_coord}) is $0$, so every light point lies in $\boldsymbol{H}_X(F)$. If $\rho(X)>0$, then on the event $(v,f'(X))>\rho(X)/2$ the right-hand side is at least $(\lambda_n/2-\sqrt{n-1}-1)\rho(X)=0$ by (\ref{eq:lambda_n}), so again $Z\in\boldsymbol{H}_X(F)$; by Step 3 this event has probability at least $3/32$ when $v$ is uniform on $\boldsymbol{Q}$, which is the law of the light part of $\mathbb{P}_n^{\sigma}$ normalised to mass one. Since the light part has mass $\varepsilon$, (\ref{eq:light_fail}) follows. We emphasise that (\ref{eq:B_sigma})--(\ref{eq:light_fail}) are statements about one heavy point $X$ at a time: $f_n$ may change sign from one heavy point to another, in which case some heavy points belong to $\boldsymbol{B}_{+1}(F)$ only, some to $\boldsymbol{B}_{-1}(F)$ only, and some to both.

{\it Step 6: choice of $\sigma$ and conclusion.} For a sample in $E_0$ and the resulting $F$, the heavy support has mass $1-\varepsilon$ under either measure, so by (\ref{eq:B_cover}) at least one of $\boldsymbol{B}_{+1}(F)$, $\boldsymbol{B}_{-1}(F)$ has mass at least $(1-\varepsilon)/2$. Define
\[
G_{\sigma}=E_0\cap\Bigl\{\mathbb{P}_n^{\sigma}\bigl(\boldsymbol{B}_{\sigma}(F)\bigr)\ge\frac{1-\varepsilon}{2}\Bigr\},\qquad\sigma\in\{-1,+1\},
\]
so that $G_{+1}\cup G_{-1}=E_0$ and $\prob(G_{+1})+\prob(G_{-1})\ge\prob(E_0)\ge\delta$. Fix $\sigma$ with $\prob(G_{\sigma})\ge\delta/2$; by Step 4 this probability is the same whether the sample is drawn from $\mathbb{P}_n^{+1}$ or from $\mathbb{P}_n^{-1}$. Now let the sample be drawn from $\mathbb{P}_n^{\sigma}$ and suppose that $G_{\sigma}$ occurs. Restricting the outer expectation to heavy $X\in\boldsymbol{B}_{\sigma}(F)$ and the inner probability to light $Z$, and using (\ref{eq:light_fail}),
\[
\begin{array}{l}
\mathbb{E}\bigl[\mathbb{P}_n^{\sigma}(\boldsymbol{H}_X(F))\bigr]\ \ge\\
\sum_{X\in\boldsymbol{B}_{\sigma}(F)}\mathbb{P}_n^{\sigma}(\{X\})\,\mathbb{P}_n^{\sigma}\bigl(\{Z\ \mbox{light}\ |\ Z\in\boldsymbol{H}_X(F)\}\bigr)\\ \ge\ \frac{1-\varepsilon}{2}\cdot\frac{3}{32}\,\varepsilon,
\end{array}
\]
which is (\ref{eq:error_lower}). This proves (ii).
\end{proof}

Let us now continue with the proof of Theorem \ref{thm:lower_bound_one_shot}. Put
\begin{equation}\label{eq:eps_choice}
\varepsilon=\frac{128\ln2}{3\lfloor m/2\rfloor};
\end{equation}
then $\varepsilon\le1/2$ because $\lfloor m/2\rfloor\ge60>\frac{256\ln2}{3}$, and (\ref{eq:N_linear_in_m}) is (\ref{eq:N_small}). Apply Lemma \ref{lem:two_worlds} with this $\varepsilon$, let $\sigma$ be as in (ii), and set $\mathbb{P}_n=\mathbb{P}_n^{\sigma}$, $F^\ast=F^{\sigma}$.

{\it Proof of (a).} The support of $\mathbb{P}_n$ is finite, and $F^\ast$ separates every pair of distinct support points by Lemma \ref{lem:two_worlds}(i); in particular the support is linearly separable. If $Z_1,\dots,Z_m$ are i.i.d. from $\mathbb{P}_n$ and no two of them coincide, then $(Z_j-Z_i,F^\ast(Z_i))<0$ for all $i\neq j$. It remains to bound the probability of a coincidence. For $i\neq j$ the points $Z_i,Z_j$ are independent, so $\prob(Z_i=Z_j)\le2^{1-n}$ by Lemma \ref{lem:two_worlds}(iii), and by the union bound over the $\binom m2$ pairs,
\[
\prob\bigl(Z_i=Z_j\ \mbox{for some}\ i\neq j\bigr)\ \le\ \binom m2\,2^{1-n}\ \le\ m^2 2^{-n}\ \le\ 2^{-k} ,
\]
since $m^2\le2^{n-k}$.

{\it Proof of (b).} Let $\mathcal{T}_N$ be drawn from $\mathbb{P}_n$ and suppose that the event of Lemma \ref{lem:two_worlds}(ii), which has probability at least $\delta/2$, occurs; fix the resulting $F$. Let $Z_1,\dots,Z_m$ be i.i.d. from $\mathbb{P}_n$, and for $t=1,\dots,\lfloor m/2\rfloor$ let $D_t$ be the event $(Z_{2t}-Z_{2t-1},F(Z_{2t-1}))<0$. The events $D_t$ are independent, since they involve disjoint pairs of test points, and by (\ref{eq:error_lower})
\[
\prob(D_t)=1-\mathbb{E}\bigl[\mathbb{P}_n(\boldsymbol{H}_{Z_{2t-1}}(F))\bigr]\ \le\ 1-\frac{3}{64}\,\varepsilon(1-\varepsilon).
\]
The event that $F$ separates $Z_1,\dots,Z_m$ is contained in $\bigcap_tD_t$, hence, by (\ref{eq:eps_choice}) and $1-\varepsilon\ge1/2$,
\[
\begin{array}{l}
\prob\bigl(F\ \mbox{separates}\ Z_1,\dots,Z_m\bigr)\ \le\ \Bigl(1-\frac{3}{64}\,\varepsilon(1-\varepsilon)\Bigr)^{\lfloor m/2\rfloor}\ \\ \le \exp\Bigl(-\frac{3}{64}\,\varepsilon(1-\varepsilon)\Bigl\lfloor\frac m2\Bigr\rfloor\Bigr)=\e^{-2\ln2\,(1-\varepsilon)}\ \le\ \frac12 
\end{array}.
\]

{\it The exponential statement.} Let $b\in(1,\sqrt2)$, let $n\ge n_0(b)$ as in (\ref{eq:n0}), $\delta\in(0,1/2)$ and $m=\lceil b^n\rceil$. Put $\gamma=1-2\log_2b\in(0,1)$ and $k=\lfloor n\gamma\rfloor-1$. We check the hypotheses of (a) and (b). First, $n\ge2/\gamma$ gives $\lfloor n\gamma\rfloor\ge2$, i.e. $k\ge1$. Second, $n\ge\log_b120$ gives $m\ge b^n\ge120$. Third, $n-k\ge n-n\gamma+1=2n\log_2b+1$, so $2^{\,n-k}\ge2\,b^{2n}$, while $m^2\le(b^n+1)^2\le2\,b^{2n}$ because $b^n\ge120\ge1+\sqrt2$; hence $m^2\le2^{\,n-k}$. Thus (a) and (b) apply with this $k$. Moreover $2^{-k}\le2\cdot2^{-n\gamma}=2(b^2/2)^n$, which gives the stated success probability of the affine map $F^\ast$ in (a). If $N$ satisfies (\ref{eq:N_linear_in_m}) with this $m$, then by (b) the output of the algorithm fails to separate $m$ test points with probability at least $1/2>\delta$, with positive probability over the training sample, on a distribution admitting the separating affine map $F^\ast$. Hence, for such $N$, no training algorithm can guarantee that, with
probability at least $1-\Delta$ over the training sample for some
$\Delta<\delta/2$, the learned map separates $m$ i.i.d.\ test points with
probability at least $1-\delta$.
\end{proof}

Theorem \ref{thm:lower_bound_one_shot} complements Theorem \ref{th:logprod} and Corollary \ref{cor:logprod}. If it is known that $\mathbb{P}_n$ is a product of isotropic log-concave distributions, the universal map (\ref{eq:halpha-def-short}) \revision{separates any $m<\sqrt\delta\,(1.098684\ldots)^n$ i.i.d. points with probability greater than $1-\delta$}, and no training data are needed at all. Without such structural knowledge, Theorem \ref{thm:lower_bound_one_shot} shows that every training algorithm, whatever the class $\mathbb{F}$ it searches and whatever inductive bias it has, needs a training sample whose size grows at least linearly with the number of points to be separated, and hence exponentially in $n$ when that number does. This is the theoretical counterpart of the empirical observation of \cite{udandarao2024no} that zero-shot capabilities require exponentially large training sets. The theorem does not assume that the algorithm minimizes the empirical risk (\ref{eq:empirical_risk_one_shot}), and it is not an artefact of regularization, since the two maps $F^{\pm1}$ in the proof of Lemma \ref{lem:two_worlds} have the same norm at every point of the common part of the two supports (the heavy points, in the terminology of that proof) and both have zero empirical risk on every training sample that contains no point from the parts of mass $\varepsilon$ (the light points).

\section{Examples}\label{sec:all-examples}

\subsection{One-shot separability of CLIP embeddings}\label{sec:clip-examples}

We return to the embeddings described in the Introduction and compare them with the theory, again for $\alpha=1$. The image embeddings were centred and whitened by principal components, so that the empirical covariance is the identity as in the isotropic setting of Sections~\ref{sec:one-shot:log-concave}--\ref{sec:one-shot:general_log_concave}, and the dependence on dimension was examined by retaining the $n$ leading principal components, ordered by eigenvalue. The label embeddings were treated in the same way for the dependence on dimension; the counts in the full $512$-dimensional space, where whitening would amplify the low-variance directions, use the label embeddings projected onto the unit sphere and centred, which is the geometry in which CLIP uses them. For a set of $N$ points and a map $X\mapsto c(X)$ we estimated $c({\mathbb P}_n,1)$ by the fraction of ordered pairs $(X_i,X_j)$, $j\neq i$, with $(X_j-X_i,c(X_i))\ge0$, over $2{,}500$ random anchors $X_i$ for the images, $1{,}000$ for the WordNet vocabularies, all $1{,}000$ points for the ImageNet classnames and all $N-1$ other points, with $N=10{,}000$, $112{,}058$ (or $51{,}911$ for the cleaned vocabulary) and $1{,}000$ respectively. The counts in the full space use all ordered pairs. In the capacity
experiment each sampled set of $m$ labels is checked on all of its ordered
pairs ($200$ trials for $n\leqslant 100$, $100$ for $n\geqslant 150$), while
$\hat c$ in the estimated bound is the $1{,}000$-anchor estimate.


{\it The zero-shot rule as a halfspace classifier.} We first quantify the statement made in the Introduction; the numbers are collected in Table~\ref{tab:clip-auc}. On the raw embeddings, without normalisation or centring, the score $(g(z),f(u))$ separates the $100$ images of class $z$ from the $9{,}900$ others with ROC AUC $0.982$ on average over the $100$ classes; $96$ classes exceed $0.95$, and the lowest value, $0.914$, is attained by ``flatfish''. With a threshold $\theta_z$ chosen per class the halfspace $\{x:(g(z),x)\ge\theta_z\}$ captures $95.7\%$ of its own images and $6.4\%$ of the others; the optimal thresholds vary by only $9\%$ across classes, and a single threshold common to all classes loses two points of balanced accuracy. The argmax rule over the $100$ classes gives $72.9\%$ accuracy with raw inner products and $75.8\%$ with cosine similarity. The normal vector $g(z)$ of each halfspace is a proxy for the centroid of the class: after removing the translation common to all classes (the modality gap of \cite{liang2022mind}), the nearest class centroid of every $g(z)$ is the centroid of class $z$ for all $100$ classes in cosine similarity, although the remaining class-specific difference is about half the norm of $g(z)$. The rest of this subsection concerns the question this raises: how many such halfspaces, each built from one representative, can coexist, and how this depends on the dimension.

\begin{table*}[tb]
\centering
\begin{tabular}{lccccccc}
\hline
ROC AUC over the 100 classes & min & 10\% & 25\% & median & 75\% & 90\% & max \\
\hline
 & 0.914 & 0.964 & 0.976 & 0.985 & 0.992 & 0.996 & 0.999 \\
\hline
\end{tabular}
\\[2mm]
\begin{tabular}{lccc}
\hline
Halfspace $\{x:(g(z),x)\ge\theta\}$ & balanced accuracy & own images captured & other images captured \\
\hline
threshold $\theta_z$ chosen per class & 0.946 & 95.7\% & 6.4\% \\
one threshold $\theta$ for all classes & 0.927 & 92.7\% & 7.3\% \\
\hline
\end{tabular}
\caption{The zero-shot rule as a halfspace classifier on the raw CLIP embeddings of the CIFAR-100 test set ($10{,}000$ images, $100$ classes). Top: distribution over classes of the ROC AUC of the score $(g(z),f(u))$ for separating the images of class $z$ from all others; the lowest values are ``flatfish'' (0.914), ``man'' (0.934), ``worm'' (0.945), the highest ``bicycle'' (0.999), ``pickup truck'' (0.999), ``sunflower'' (0.999). Bottom: balanced accuracy, recall and false-inclusion rate of the halfspace with the threshold maximising balanced accuracy, chosen per class or common to all classes. The argmax rule over the $100$ classes has accuracy 72.9\% with raw inner products and 75.8\% with cosine similarity.}
\label{tab:clip-auc}
\end{table*}

\begin{figure*}[tb]
\centering
\includegraphics[width=0.6\textwidth]{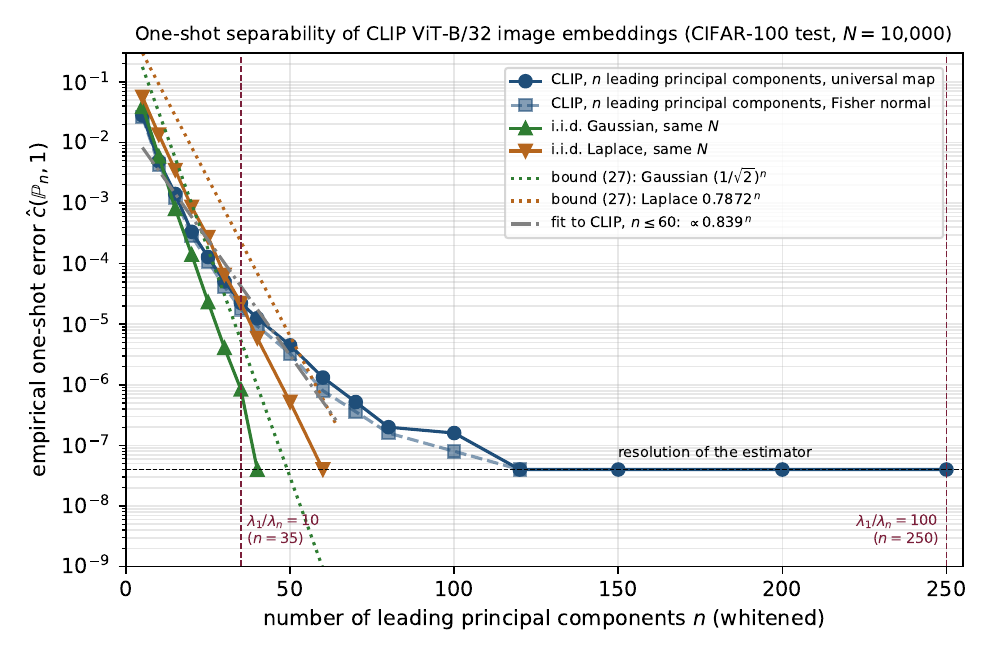}
\caption{Empirical one-shot separability error $\hat c({\mathbb P}_n,1)$ of CLIP image embeddings (CIFAR-100 test set, $N=10{,}000$) in the subspace of the $n$ leading principal components after whitening, with i.i.d. Gaussian and Laplace samples of the same size, the bounds (\ref{eq:cpnleqcmu}) for these two laws, and a fit $\propto0.839^{\,n}$ to the CLIP data for $n\le60$. The vertical lines mark the dimensions at which the condition number $\lambda_1/\lambda_n$ of the retained components reaches $10$ and $100$; the figure is cut at the latter.}\label{fig:clip-decay}
\end{figure*}

{\it Images.} Figure~\ref{fig:clip-decay} shows $\hat c({\mathbb P}_n,1)$ as a function of the number $n$ of leading principal components. For $n\le60$ it decays as $0.839^{\,n}$; in the notation of Table~\ref{tab2} this is $c_{\mathbb P}\approx0.84$ and $b_{\mathbb P}\approx0.09$, slower than the normal ($0.707$) and Laplace ($0.787$) laws \revision{and above the universal bound $C_\star(1)=2\sqrt2-2\approx0.8284$ of Theorem~\ref{th:logprod}. This comparison does not contradict the theorem as CLIP coordinates are not guaranteed to be independent, whereas the theorem assumes a product distribution}. From $n\approx120$ on, the estimate is at the resolution of the estimator ($4\cdot10^{-8}$, one violating pair), and in the full $512$-dimensional space all $9{,}999$ distinct images are one-shot separable; the two violating ordered pairs there are a duplicated image, i.e. the coincidence of two sample points that no hyperplane can separate (cf. the footnote to Proposition~\ref{prop:oneshot}). The figure is cut at $n=250$, where the condition number $\lambda_1/\lambda_n$ of the retained components reaches $100$; it reaches $10$ already at $n=35$, which is marked for orientation. Beyond these points whitening divides the data by ever smaller eigenvalues ($\lambda_1/\lambda_n\approx750$ at $n=448$, and the last component is degenerate, $\lambda_{512}\approx7\cdot10^{-10}$), so that the whitened trailing coordinates are increasingly dominated by whatever noise the encoder leaves in its low-variance directions; we therefore read the exponent from the well-conditioned range $n\le60$ and regard the counts at larger $n$ only as confirmation that nothing changes when further components are added. 

Which family of Sections~\ref{sec:one-shot:special} - \ref{sec:one-shot:general_log_concave} does the leading subspace correspond to? Its coordinates are close to log-concave individually (median excess kurtosis $0.6$, log-density concave on $85\%$ of its range), its radius $\|X\|^2/n$ concentrates about as for a Gaussian sample of the same size, and the excess of the rate over the Gaussian one is entirely due to dependence between the coordinates: permuting each coordinate independently, which replaces the distribution by the product of its marginals, brings the rate down to $0.70^{\,n}$. 

In the language of \cite{grechuk2021general}, the embeddings have ``sets of small volume with large probability'', which is precisely what the density ratio in Proposition~\ref{prop:oneshotperturb} controls: the support is bounded, the uniform distribution in a ball is an admissible reference family, and, with this reference family ($c_{\mathbb P}=1/2$), the observed rate
corresponds to a majorisation constant $b^n$ with
$b=\sqrt{0.84/0.5}\approx 1.30$, within the range
$b<1/\sqrt{c_{\mathbb P}}=\sqrt2$ in which the proposition yields
exponential one-shot separability.

\begin{figure*}[tb]
\centering
\includegraphics[width=0.98\textwidth]{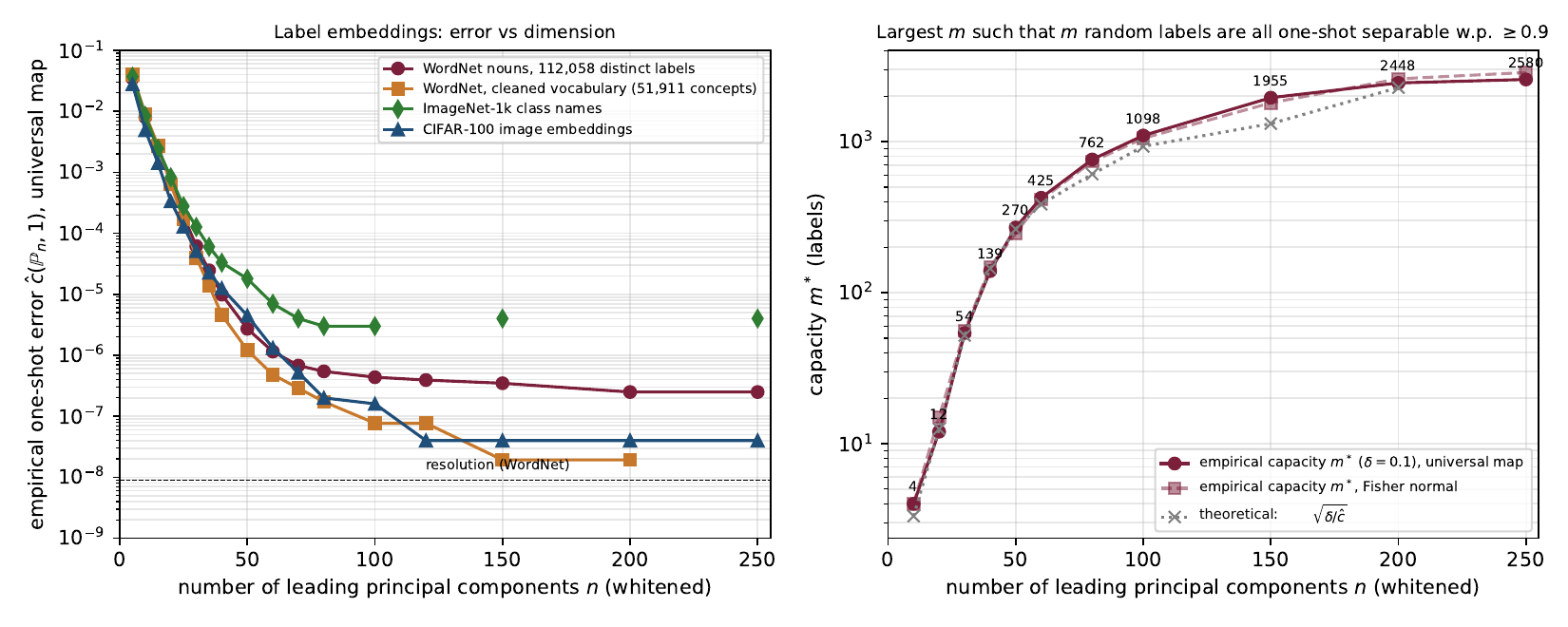}
\caption{Left: $\hat c(\mathbb{P}_n,1)$ for the embeddings of the
$112{,}058$ distinct WordNet nouns, of the cleaned vocabulary of $51{,}911$
concepts and of the $1{,}000$ ImageNet class names, in the subspace of the
$n$ leading whitened principal components, compared with the image
embeddings of Figure~\ref{fig:clip-decay}. The WordNet curves are estimated from $1{,}000$
random anchors and the ImageNet curve from all $999{,}000$ ordered pairs.
Beyond $n\approx 100$ every label curve rests on a few violating pairs: one
to four for the cleaned vocabulary, while the ImageNet values switch between
zero and four as components are added. Values with no violating pair
($\hat c=0$) cannot be shown on the logarithmic scale and are omitted, which
interrupts the ImageNet curve at $n=120$ and $200$ and removes the
cleaned-vocabulary point and the bound at $n=250$.
Right: the largest $m$ such that $m$ random labels of the cleaned vocabulary
are all one-shot separable with probability $0.9$ (universal map and Fisher
normal), against the bound $\sqrt{\delta/\hat c}$ of Proposition~\ref{prop:oneshot}. The bound
uses $\hat c$ from an independent draw of $1{,}000$ anchors and can therefore
differ from the left panel by a few pairs.}\label{fig:clip-labels}

\end{figure*}

\emph{Labels.} For the WordNet vocabularies the decay with the number of
leading components is at least as fast as for the images up to
$n\approx 60$. For the $1{,}000$ ImageNet class names it is somewhat slower
($7\cdot10^{-6}$ at $n=60$, i.e. seven violating ordered pairs). The decay then stalls (Figure~\ref{fig:clip-labels}, left).


In the full space, in the sphere-centred geometry, $1.98\%$ of the WordNet nouns are not separable from some other noun ($3{,}258$ unordered pairs among $112{,}058$ labels). Keeping one lemma (a single representative word) per WordNet synset reduces this to $1.11\%$, and excluding plant and animal taxa to $0.41\%$, with the universal map and the Fisher normal agreeing to within a few pairs. The remaining inseparable pairs are a term and its modification (``cassette''--``cassette tape'', ``icosahedron''--``regular icosahedron''), a hypernym inside the halfspace of its hyponym (``frog''--``leopard frog''), or ordinal variants (``phase I''--``phase II clinical trial''): the text encoder does not separate what the captions it was trained on did not separate. 

The capacity of the label space, i.e. the largest $m$ for which $m$ random labels of the cleaned vocabulary are all one-shot separable with probability $0.9$, grows from $4$ at $n=10$ to $54$ at $n=30$, $425$ at $n=60$, $1{,}098$ at $n=100$ and $2{,}580$ at $n=250$ (Figure~\ref{fig:clip-labels}, right). Up to $n\approx60$ it follows the bound $m<\sqrt{\delta/\hat c}$ of Proposition~\ref{prop:oneshot}. Beyond that the bound becomes visibly conservative, which is expected of a sufficient condition.

\subsection{One-shot separability: examples for specific distributions}\label{sec:one-shot:examples}

We now apply the theory from previous sections to some specific examples. We first illustrate the technique by reproving well-known separation theorems for normal distribution and uniform distribution in a cube.

\begin{proposition}\label{prop:oneshotnormal}
For any $\alpha\in(0,1]$, the family ${\mathbb P}=\{{\mathbb P}_1, \dots, {\mathbb P}_n, \dots\}$ of non-degenerate centered\footnote{In this and all the following examples, the condition ``centered'' can be removed for $\alpha=1$, because in this case exponential one-shot separability is shift-invariant.} normal distributions has exponential $\alpha$-one-shot separability with parameters $a_{{\mathbb P},\alpha}=1$ and $c_{{\mathbb P},\alpha}=1/\sqrt{1+\alpha^2}$. In particular, for any $\delta\in(0,1)$, if
$$
m < \sqrt{\delta} \left(\sqrt[4]{1+\alpha^2}\right)^n,
$$ 
then i.i.d. points $X_1, \dots, X_m$ from ${\mathbb P}_n$ are $\alpha$-linearly separable 
with probability greater than $1-\delta$. 
Moreover, if the distribution is standard normal, then any non-zero point $X_j$ with coordinates $(x_1, \dots, x_n)$ can be separated from other points with margin $\alpha$ by a hyperplane \eqref{eq:sephyp} with $c_i=\alpha x_i, i=1,\dots,n$, and $c_0 = \alpha \sum_{i=1}^n c_i x_i$.
\end{proposition} 
\begin{proof}
By applying linear transformation if necessary, we may assume that the distribution is standard normal, which is a product distribution with component distribution $\mu$ being one-dimensional standard normal. Then
$$
\begin{array}{l}
{\mathbb E}[\exp(c(Z-\alpha x))]=\frac{1}{\sqrt{2\pi}}\int_{-\infty}^\infty \exp(c(z-\alpha x)-z^2/2)dz \\
= \exp\left(\frac{1}{2}c^2-c\alpha x\right),
\end{array}
$$
hence
$$
\begin{array}{l}
\psi_\mu(\alpha x)= \inf_{c \in {\mathbb R}} {\mathbb E}[\exp(c(Z-\alpha x))] \\
= \inf_{c \in {\mathbb R}} \exp\left(\frac{1}{2}c^2-c\alpha x\right) = e^{-(\alpha x)^2/2},
\end{array}
$$
where the infimum is attained for $c=\alpha x$. Now,
$$
\begin{array}{l}
c_\mu(\alpha) = {\mathbb E}[\psi_\mu(\alpha X)] = {\mathbb E}[e^{-(\alpha X)^2/2}] \\
= \frac{1}{\sqrt{2\pi}}\int_{-\infty}^\infty \exp(-(\alpha x)^2/2-x^2/2)dx = \frac{1}{\sqrt{1+\alpha^2}} < 1,
\end{array}
$$
and the statement of the Proposition follows from Theorem \ref{th:oneshotprod}.
\end{proof} 


\begin{proposition}\label{prop:oneshotcube}
For any $\alpha\in(0,1]$, the family ${\mathbb P}=\{{\mathbb P}_1, \dots, {\mathbb P}_n, \dots\}$ of uniform distributions in centered $n$-dimensional cubes has exponential $\alpha$-one-shot separability with parameters $a_{{\mathbb P},\alpha}=1$ and 
$$
c_{{\mathbb P},\alpha}=\int_{-1/2}^{1/2} \left(\inf_{c \in {\mathbb R}}e^{-c(\alpha x+1/2)}\frac{e^c-1}{c}\right) dx,
$$ 
where we define $\frac{e^c-1}{c}=1$ at $c=0$ by continuity. 
In particular, for any $\delta\in(0,1)$, if
\begin{equation}\label{eq:boundcube}
m < \sqrt{\delta} \left(\frac{1}{\sqrt{c_{{\mathbb P},\alpha}}}\right)^n 
\end{equation} 
then i.i.d. points $X_1, \dots, X_m$ from ${\mathbb P}_n$ are $\alpha$-linearly separable with probability greater than $1-\delta$. In particular, for $\alpha=1$, $c_{{\mathbb P},1}\approx 0.6103$, and \eqref{eq:boundcube} reduces to $m<\sqrt{\delta} \left(1.2800\right)^n$. 

Moreover, if the cube is rescaled to be $[-1/2,1/2]^n$, then any non-zero point $X_j$ in the cube interior with coordinates $(x_1, \dots, x_n)$ can be separated from other points with margin $\alpha$ by a hyperplane \eqref{eq:sephyp} with $c_i=h_\alpha(x_i), i=1,\dots,n$, and $c_0 = \alpha \sum_{i=1}^n c_i x_i$, where
$$
	h_\alpha(x) := \arg \min_{c \in {\mathbb R}}e^{-c(\alpha x+1/2)}\frac{e^c-1}{c}.
$$
\end{proposition} 
\begin{proof}
By applying affine transformation if necessary, we may assume that the cube is given by 
$$
\{(x_1, \dots, x_n) \in {\mathbb R}^n\, | \, -1/2\leq x_i \leq 1/2, \, i=1,\dots,n\}.
$$
Then ${\mathbb P}_n$ is a product probability measure with component distribution $\mu$ being uniform on $[-1/2,1/2]$. Then
$$
{\mathbb E}[\exp(c(Z-\alpha x))]=\int_{-1/2}^{1/2} e^{c(z-\alpha x)}dz = e^{-c(\alpha x+1/2)}\frac{e^c-1}{c}.
$$
Hence
$$
\psi_\mu(\alpha x)= \inf_{c \in {\mathbb R}}e^{-c(\alpha x+1/2)}\frac{e^c-1}{c},
$$
and
$$
c_\mu(\alpha) = \int_{-1/2}^{1/2} \psi_\mu(\alpha x) dx < 1.
$$
It remains to apply Theorem \ref{th:oneshotprod}.
\end{proof} 

We remark that Theorem \ref{cor:unifcube} implies Fisher separability with $\alpha=1$ provided that 
$$
m < \sqrt{\delta}\exp(\gamma(1)n) \approx \sqrt{\delta}\exp(0.23319 \cdot n) \approx \sqrt{\delta}(1.2626)^n.  
$$
Hence, if
$$
\sqrt{\delta}(1.2626)^n < m < \sqrt{\delta} \left(1.2800\right)^n,
$$
then $m$ points uniformly distributed in the $n$-dimensional cube are not known to be Fisher separable with probability $1-\delta$, but are still linearly separable with probability greater than $1-\delta$.

Normal distribution and the uniform distribution in the cube satisfy the SmAC condition. We next move to distributions for which the SmAC condition does not hold. 

\begin{proposition}\label{prop:oneshotexp}
Let $\alpha\in(0,1]$, and let ${\mathbb P}_n$ be the product measure of $n$ (one-dimensional) centered exponential distributions. Then family ${\mathbb P}=\{{\mathbb P}_1, \dots, {\mathbb P}_n, \dots\}$ has exponential $\alpha$-one-shot separability with parameters $a_{{\mathbb P},\alpha}=1$ and 
$$
c_{{\mathbb P},\alpha}=\frac{(1+\alpha-\alpha^2)e^\alpha}{(1+\alpha)^2}.
$$ 
In particular, for any $\delta\in(0,1)$, if
$$
m < \sqrt{\delta} \left(\frac{1+\alpha}{\sqrt{1+\alpha-\alpha^2}e^{\alpha/2}}\right)^n 
$$ 
then i.i.d. points $X_1, \dots, X_m$ from ${\mathbb P}_n$ are $\alpha$-linearly separable with probability greater than $1-\delta$. 

Moreover, if the component distributions have density $\rho(z)=e^{-z-1}, z\geq -1$, then any non-zero point $X_j$ with coordinates $(x_1, \dots, x_n)$ can be separated from other points with margin $\alpha$ by a hyperplane \eqref{eq:sephyp} with $c_i=\frac{\alpha x_i}{1+\alpha x_i}, i=1,\dots,n$, and $c_0 = \alpha \sum_{i=1}^n c_i x_i$.
\end{proposition} 
\begin{proof}
By applying linear transformation if necessary, we may assume that the component distributions are identical with density $\rho(z)=e^{-z-1}, z\geq -1$. Then
$$
\begin{array}{l}
{\mathbb E}[\exp(c(Z-\alpha x))]=\int_{-1}^\infty e^{c(z-\alpha x)}e^{-z-1}dz\\
= \frac{e^{-c(1+\alpha x)}}{1-c}, \quad c<1.
\end{array}
$$
Hence
$$
\psi_\mu(\alpha x)= \inf_{c \in (-\infty,1)} \frac{e^{-c(1+\alpha x)}}{1-c} = (1+\alpha x) e^{-\alpha x},
$$
where the infimum is attained for $c=\frac{\alpha x}{1+\alpha x}$. Now,
$$
\begin{array}{l}
c_\mu(\alpha) = {\mathbb E}[\psi_\mu(\alpha X)] = \int_{-1}^\infty (1+\alpha x) e^{-\alpha x} e^{-x-1} dx\\
= \frac{(1+\alpha-\alpha^2)e^\alpha}{(1+\alpha)^2} < 1.
\end{array}
$$
It remains to apply Theorem \ref{th:oneshotprod}.
\end{proof} 

We next consider the family of centered Gamma distributions, which are distributions with support $x\in(-k \theta,+\infty)$ and density
$$
f(x) = \frac{1}{\Gamma(k) \theta^k}(x+k \theta)^{k-1}e^{-k-x/\theta}, \quad\quad x>-k \theta, 
$$ 
where $k>0$ and $\theta>0$ are parameters and $\Gamma(k) = \int_0^\infty x^{k-1}e^{-x}dx$ is the gamma function. To avoid technicalities, we will only consider the case $\alpha=1$.

\begin{proposition}\label{prop:oneshotgamma}
Let ${\mathbb P}_n$ be the product measure of $n$ gamma distributions. Then family ${\mathbb P}=\{{\mathbb P}_1, \dots, {\mathbb P}_n, \dots\}$ has exponential one-shot separability with parameters $a_{{\mathbb P},1}=1$ and 
$
c_{{\mathbb P},1}=\frac{1}{\sqrt{2}}.
$ 
In particular, for any $\delta\in(0,1)$, if
$$
m < \sqrt{\delta} \left(\sqrt[4]{2}\right)^n \approx \sqrt{\delta} \left(1.1892\right)^n,
$$ 
then i.i.d. points $X_1, \dots, X_m$ from ${\mathbb P}_n$ are linearly separable 
with probability greater than $1-\delta$. 
If, moreover, after rescaling to $\theta=1$, all component shape parameters satisfy
$
k_{i,n}\leq K
$
for some fixed constant $K<\infty$ independent of $i$ and $n$, then the sharper estimate
\[
c({\mathbb P}_n,1) \leq \left[ \left(\frac{e}{4K}\right)^K \frac{\Gamma(2K)}{\Gamma(K)} \right]^n
\]
holds. Hence it is enough to assume
\[
m < \sqrt{\delta} \left( \left(\frac{4K}{e}\right)^{K/2} \sqrt{\frac{\Gamma(K)}{\Gamma(2K)}} \right)^n.
\]
After rescaling to $\theta=1$, any non-zero point $X_j$ with coordinates $(x_1, \dots, x_n)$ can be separated from other points by a hyperplane \eqref{eq:sephyp} with $c_i=\frac{x_i}{x_i + k_i}, i=1,\dots,n$, and $c_0 = \sum_{i=1}^n c_i x_i$.
\end{proposition} 
\begin{proof}
By applying affine transformation if necessary, we may assume that all the component distributions have parameter $\theta=1$. 
If $Z$ has gamma distribution $\mu$ with parameters $\theta=1$ and $k$, then
$$
\begin{array}{l}
{\mathbb E}[\exp(c(Z-x))]=\int_{-k}^\infty e^{c(z-x)} \frac{1}{\Gamma(k)}(z+k)^{k-1}e^{-z-k} dz\\
= \frac{e^{-c(x+k)}}{(1-c)^k}, \quad c<1.
\end{array}
$$
Hence
$$
\psi_\mu(x)= \inf_{c \in (-\infty,1)} \frac{e^{-c(x+k)}}{(1-c)^k} = \frac{(x+k)^k e^{-x}}{k^k},
$$
where the infimum is attained for $c=\frac{x}{x+k}$. Now,
\[
\begin{array}{l}
c_\mu(1) = {\mathbb E}[\psi_\mu(X)] \\
= \int_{-k}^\infty 
\frac{(x+k)^k e^{-x}}{k^k} \frac{1}{\Gamma(k)}(x+k)^{k-1}e^{-k-x} dx \\
= \left(\frac{e}{4k}\right)^k \frac{\Gamma(2k)}{\Gamma(k)} := f(k).
\end{array}
\]
We have
\[
\begin{array}{l}
\frac{d}{dk}\log f(k) = 2\psi(2k)-\psi(k)-\log(4k) =\\
\psi\left(k+\frac12\right)-\log k > 0,
\end{array}
\]
where $\psi(k):=\frac{d}{dk} \log \Gamma(k)$ is the digamma function, and the second equation follows from the duplication formula for $\psi$. Thus $f$ is increasing on $(0,\infty)$.


We have
$$
\lim_{k\to 0} f(k) = \lim_{k\to 0} \left(\frac{e}{4k}\right)^k  \lim_{k\to 0} \frac{\Gamma(2k)}{\Gamma(k)} = 1 \cdot \frac{1}{2} = \frac{1}{2},
$$
and, from Stirling's approximation for gamma function,
$$
\lim_{k\to \infty} f(k) = \lim_{k\to \infty} \left(\frac{e}{4k}\right)^k  \frac{\sqrt{2\pi/(2k)}\left(2k/e\right)^{2k}}{\sqrt{2\pi/k}\left(k/e\right)^k} = \frac{1}{\sqrt{2}}.
$$
Hence, $c_\mu(1)<\frac{1}{\sqrt{2}}$ for all $k$, and the result follows from  Theorem \ref{th:oneshotprodgen}.
\end{proof}

Next we consider product of Laplace (also known as double-exponential)  distributions, which is exactly the distribution from Example \ref{ex:logprod}.

\begin{proposition}\label{prop:oneshotdexp}
Let $\alpha\in(0,1]$, $b>0$, and let ${\mathbb P}_n$ be the distribution with density
$$
\rho(x)=\frac{1}{(2b)^n}e^{-||x||_1/b}, \quad x \in {\mathbb R}^n,
$$
where $||x||_1 = \sum_{i=1}^n |x_i|$ for $x=(x_1, \dots, x_n)$. Then family ${\mathbb P}=\{{\mathbb P}_1, \dots, {\mathbb P}_n, \dots\}$ has exponential $\alpha$-one-shot separability with parameters $a_{{\mathbb P},\alpha}=1$ and 
\begin{equation}\label{eq:oneshotdexp}
c_{{\mathbb P},\alpha}=\frac{2}{\alpha} \int_0^1 \frac{1 + u^2}{(1-u^2)^3} \exp\left(-\frac{2u\left(u + 1/\alpha\right)}{1 - u^2} \right) \, du
\end{equation}
In particular, for any $\delta\in(0,1)$, if
\begin{equation}\label{eq:mbounddexp}
m < \sqrt{\delta} \left(\frac{1}{\sqrt{c_{{\mathbb P},\alpha}}}\right)^n 
\end{equation} 
then i.i.d. points $X_1, \dots, X_m$ from ${\mathbb P}_n$ are $\alpha$-linearly separable with probability greater than $1-\delta$. Further, after rescaling to $b=1$, any point $X_j$ with non-zero coordinates $(x_1, \dots, x_n)$ can be separated from other points with margin $\alpha$ by a hyperplane \eqref{eq:sephyp} with $c_i=\frac{\sqrt{1+\alpha^2 x_i^2}-1}{\alpha x_i}, i=1,\dots,n$, and $c_0 = \alpha \sum_{i=1}^n c_i x_i$.
\end{proposition} 
\begin{proof}
By applying affine transformation if necessary, we may assume that all the component distributions have parameter $b=1$.
Then ${\mathbb P}_n$ is the product distribution of the Laplace distributions with density $\rho(z)=\frac{1}{2}e^{-|z|}, z\in {\mathbb R}$. Then
$$
\begin{array}{l}
{\mathbb E}[\exp(c(Z-\alpha x))]=\frac{1}{2}\int_{-\infty}^\infty e^{c(z-\alpha x)}e^{-|z|}dz = \frac{e^{-c\alpha x}}{1-c^2},\\
 -1<c<1.
\end{array}
$$
Hence
$$
\psi_\mu(\alpha x)= \inf_{c \in (-1,1)} \frac{e^{-c\alpha x}}{1-c^2} = \frac{1}{2}e^{1-\sqrt{1+\alpha^2 x^2}}(1+\sqrt{1+\alpha^2 x^2}),
$$
where the infimum is attained for $c=\frac{\sqrt{1+\alpha^2 x^2}-1}{\alpha x}$. Now,
$$
\begin{array}{l}
c_\mu(\alpha) = {\mathbb E}[\psi_\mu(\alpha X)] =\\
\frac{1}{4} \int_{-\infty}^\infty e^{1-\sqrt{1+(\alpha x)^2}}(1+\sqrt{1+(\alpha x)^2}) e^{-|x|} dx,
\end{array}
$$
which simplifies to \eqref{eq:oneshotdexp} after substitution $x=\frac{2u}{\alpha(1-u^2)}$.
\end{proof} 

We remark that for $\alpha=1$, expression \eqref{eq:oneshotdexp} simplifies to
$$
c_{{\mathbb P},1}=\frac{3}{4}+\frac{e}{16}\int_1^\infty \frac{e^{-t}}{t}dt = 0.7872...,
$$
and the bound \eqref{eq:mbounddexp} takes the form 
$$
m < \sqrt{\delta} \left(1.1270...\right)^n.
$$

Proposition \ref{prop:oneshotdexp} suggests the following more general picture for the product of generalized Gaussian distributions with density
\begin{equation}\label{eq:gengauss}
f(x) = \frac{\beta}{2\gamma \Gamma(1/\beta)}e^{-(|x|/\gamma)^\beta},
\end{equation}
where $\gamma>0$ and $\beta\geq 1$ are parameters. By applying a linear transformation, we may assume that $\gamma=1$. 
Numerical computations indicate that, for each fixed $\alpha\in(0,1]$, the value of $c_\mu(\alpha)$ decreases as $\beta$ increases.  
Under this monotonicity assertion, the critical case is $\beta=1$, which is precisely the Laplace distribution considered in Proposition \ref{prop:oneshotdexp}.


Our next example is for a distribution with one-sided heavy tail. We say that a (one-dimensional) distribution of a random variable $Z$ has a heavy right tail if the moment generating function $M_Z(t)$ is infinite for all $t>0$. An example is Pareto distribution with parameters $x_m > 0$ and $\gamma>0$, which has density
$
\rho(x) = \frac{\gamma x_m^\gamma}{x^{\gamma+1}}.
$
Note that the expectation is infinite for $\gamma\leq 1$. 
By applying affine transformation if necessary, we may assume that $x_m=1$. Then the product distribution has support $\boldsymbol{D}=\{x=(x_1, \dots, x_n)\in{\mathbb R}^n,\,|\,x_i \geq 1, i=1,\dots, n\}$ and density
\begin{equation}\label{eq:prodpar}
\rho_n(x) = \gamma^n (x_1 x_2 \dots x_n)^{-\gamma-1}, \quad x \in \boldsymbol{D}.
\end{equation}

\begin{proposition}\label{prop:prodpar}
Let $\alpha\in(0,1]$, and let ${\mathbb P}_n$ be the distribution with density \eqref{eq:prodpar}. Then family ${\mathbb P}=\{{\mathbb P}_1, \dots, {\mathbb P}_n, \dots\}$ has exponential $\alpha$-one-shot separability with parameters 
$a_{{\mathbb P},\alpha}=1$ and 
\begin{equation}\label{eq:oneshotpareto}
\begin{array}{l}
c_{{\mathbb P},\alpha}=\gamma \alpha^\gamma \int_1^\infty x^{-\gamma-1}\psi_\mu(x) dx, \\
\text{where} \quad \psi_\mu(x)= \inf_{c<0} \gamma\int_1^\infty e^{c(z-x)}z^{-\gamma-1}dz.
\end{array}
\end{equation}
Note that $c_{{\mathbb P},\alpha} = \alpha^\gamma c_{{\mathbb P},1}$. 
In particular, for any $\delta\in(0,1)$, if
\begin{equation}\label{eq:mboundpareto}
m < \sqrt{\delta} \left(\frac{1}{\sqrt{c_{{\mathbb P},\alpha}}}\right)^n  = \sqrt{\delta} \left(\frac{1}{\sqrt{\alpha^\gamma c_{{\mathbb P},1}}}\right)^n
\end{equation}
then i.i.d. points $X_1, \dots, X_m$ from ${\mathbb P}_n$ are $\alpha$-linearly separable 
with probability greater than $1-\delta$. As an example, for $\gamma=1$, $c_{{\mathbb P},1} \approx 0.73388$, and \eqref{eq:mboundpareto} reduces to 
$$
m <  \sqrt{\delta} \left(\alpha^{-1/2} \cdot 1.1673... \right)^n
$$
\end{proposition} 
\begin{proof}
We have
$$
{\mathbb E}[\exp(c(Z-x))]=\int_1^\infty e^{c(z-x)}\frac{\gamma}{z^{\gamma+1}}dz, \quad c<0,
$$
and 
$$
\psi_\mu(x)= \inf_{c<0} \int_1^\infty e^{c(z-x)}\frac{\gamma}{z^{\gamma+1}}dz.
$$
If $x\leq 1$, $e^{c(z-x)}$ tends to $0$ as $c \to -\infty$, hence $\psi_\mu(x)=0$. 

Now,
$$
c_\mu(\alpha) = {\mathbb E}[\psi_\mu(\alpha X)] = \int_1^\infty \psi_\mu(\alpha x) \gamma x^{-\gamma-1} dx. 
$$
With $y=\alpha x$, this becomes
$$
\begin{array}{l}
c_\mu(\alpha) =  \int_\alpha^\infty \psi_\mu(y) \gamma (y/\alpha)^{-\gamma-1} (dy/\alpha) =\\
\gamma \alpha^\gamma \int_1^\infty \psi_\mu(y) y^{-\gamma-1} dy,
\end{array}
$$
where we have used that $\psi_\mu(y)=0$ for $y\leq 1$. The claim now follows from Theorem \ref{th:oneshotprod}.  For $\gamma=1$, the value $c_{{\mathbb P},1} \approx 0.73388$ follows from numerical integration.
\end{proof} 

Our next example is uniform distribution in simplices. For simplicity, we assume that $\alpha=1$.

\begin{proposition}\label{prop:prodsim}
Let ${\mathbb P}_n$ be the uniform distribution in an $n$-dimensional simplex. Then family ${\mathbb P}=\{{\mathbb P}_1, \dots, {\mathbb P}_n, \dots\}$ has exponential one-shot separability. Specifically, for any $\delta\in(0,1)$, if
$$
m < \frac{\sqrt{\delta}}{e\sqrt{n}} \left(\frac{2}{\sqrt{e}}\right)^n = \frac{\sqrt{\delta}}{e\sqrt{n}} \left(1.2130...\right)^n,
$$ 
then i.i.d. points $X_1, \dots, X_m$ from ${\mathbb P}_n$ are linearly separable 
with probability greater than $1-\delta$. 
\end{proposition} 
\begin{proof}
After applying affine transformation, we may assume that simplex is given by
$$
\boldsymbol{S}_n = \left\{(x_1, \dots, x_n) \in {\mathbb R}^n, \,|\, \sum_{i=1}^n x_i \leq n, \,\, x_i \geq 0, \forall i\right\}.
$$
The volume of this simplex is $\frac{n^n}{n!}$, hence the density of the uniform distribution is $\rho_s(x)=\frac{n!}{n^n}, \, x\in \boldsymbol{S}_n$. Let $\rho_e(x)$ be the density of product of exponential distributions with density $\rho(x)=e^{-x}$, $x\geq 0$. Then
$$
\frac{\rho_s(x)}{\rho_e(x)} \leq \frac{n!/n^n}{e^{-n}} = n!\left(\frac{e}{n}\right)^n \leq e n^{n+1/2} e^{-n} \left(\frac{e}{n}\right)^n = e \sqrt{n}.
$$ 
Hence, for any half-space $\boldsymbol{H} \subset {\mathbb R}^n$,
$$
{\mathbb P}_n(\boldsymbol{H}) \leq e \sqrt{n} {\mathbb P}'_n(\boldsymbol{H}), 
$$
where ${\mathbb P}'_n$ is the product measure of exponentials.
Hence, for every $x\in{\mathbb R}^n$,
\[
\phi({\mathbb P}_n,x) = \inf_{\boldsymbol{H}\in{\mathbb H}_x}{\mathbb P}_n(\boldsymbol{H}) \leq
e\sqrt{n}\inf_{\boldsymbol{H}\in{\mathbb H}_x}{\mathbb P}'_n(\boldsymbol{H}) = e\sqrt{n}\,\phi({\mathbb P}'_n,x).
\]
Therefore
\[
\begin{aligned}
	c({\mathbb P}_n,1)
	&=\int_{{\mathbb R}^n}\phi({\mathbb P}_n,x)\rho_s(x)\,dx \\
	&\leq
	\int_{{\mathbb R}^n} e\sqrt{n}\,\phi({\mathbb P}'_n,x)\,e\sqrt{n}\,\rho_e(x)\,dx \\
	&=
	e^2 n\,c({\mathbb P}'_n,1)
	\leq
	e^2 n\left(\frac{e}{4}\right)^n.
\end{aligned}
\]
where the last inequality follows from Proposition \ref{prop:oneshotexp} with $\alpha=1$. At $\alpha=1$, the values of $c(\mathbb{P}'_n)$ are invariant under affine transformations and hence Proposition \ref{prop:oneshotexp} applies to non-centered exponentials at this value of $\alpha$. It remains to apply Proposition \ref{prop:oneshot}. 
\end{proof}

In contrast to the one-sided Pareto example in Proposition \ref{prop:prodpar}, two-sided heavy tails may destroy exponential one-shot separability. The product of standard Cauchy distributions provides a simple example.

\begin{proposition}\label{prop:oneshotcauchy}
Let $\alpha\in(0,1]$, and let ${\mathbb P}_n$ be the product measure of $n$ standard Cauchy distributions, that is,
$$
\rho_n(x)=\prod_{i=1}^n \frac{1}{\pi(1+x_i^2)}, \quad x\in {\mathbb R}^n.
$$
Then $c_\mu(\alpha)=1$ in \eqref{eq:cmudef}, and family ${\mathbb P}=\{{\mathbb P}_1, \dots, {\mathbb P}_n, \dots\}$ does \emph{not} have exponential $\alpha$-one-shot separability. 
In fact, for any non-zero $X=(x_1,\dots,x_n)\in{\mathbb R}^n$, the optimal halfspace for $\phi({\mathbb P}_n,\alpha X)$ is obtained by choosing an index $j$ with $|x_j|=\|X\|_\infty$ and taking
\[
\boldsymbol{H}^*_\alpha(X) = \left\{ z=(z_1,\dots,z_n)\in{\mathbb R}^n \,\middle|\, \operatorname{sign}(x_j)z_j\geq \alpha |x_j|
\right\},
\]
which results in polynomial decay of $c({\mathbb P}_n,\alpha)$. In particular, for $\alpha=1$, one has
$$
c({\mathbb P}_n,1)=\frac{1}{2(n+1)},
$$
hence, by Proposition \ref{prop:subexp}, the probability that $m_n=12n(n+1)+1$ points sampled from ${\mathbb P}_n$ are in convex position tends to $0$ as $n\to \infty$.
\end{proposition}

\begin{proof}
Let $\mu$ be the one-dimensional standard Cauchy distribution, and let $Y\sim \mu$. Then, for every $x\in {\mathbb R}$ and every $c\neq 0$,
$$
{\mathbb E}[e^{c(Y-x)}]=\frac{e^{-cx}}{\pi}\int_{-\infty}^{\infty}\frac{e^{cz}}{1+z^2}\,dz=\infty,
$$
because the integrand is not integrable at $+\infty$ if $c>0$, and is not integrable at $-\infty$ if $c<0$. Therefore
$$
\psi_\mu(x)=\inf_{c\in {\mathbb R}} {\mathbb E}[e^{c(Y-x)}]=1,
$$
with the infimum attained at $c=0$. This implies that $c_\mu(\alpha)=1$ in \eqref{eq:cmudef}, and Theorem \ref{th:oneshotprod} is not applicable.

We now compute the exact halfspace depth. Let $Z=(Z_1,\dots,Z_n)\sim {\mathbb P}_n$, let $X\in {\mathbb R}^n$, and let $c=(c_1,\dots,c_n)\neq 0$. Consider the halfspace
$$
\boldsymbol{H}_c(\alpha X)=\{z\in {\mathbb R}^n\, |\, \langle c,z\rangle \geq \alpha\langle c,X\rangle\}.
$$
The characteristic function of the standard Cauchy distribution is $e^{-|t|}$. Hence
$$
{\mathbb E}[e^{it\langle c,Z\rangle}] = \prod_{i=1}^n {\mathbb E}[e^{it c_i Z_i}] = \prod_{i=1}^n e^{-|t c_i|} = e^{-|t|\sum_{i=1}^n |c_i|}.
$$
Therefore $\langle c,Z\rangle$ is a centered Cauchy random variable with scale parameter $\|c\|_1=\sum_{i=1}^n |c_i|$. Its distribution function is
$$
{\mathbb P}[\langle c,Z\rangle \leq t]=\frac{1}{2}+\frac{1}{\pi}\arctan\left(\frac{t}{\|c\|_1}\right).
$$
Consequently,
$$
{\mathbb P}_n(\boldsymbol{H}_c(\alpha x))
=\frac{1}{2}-\frac{1}{\pi}\arctan\left(\alpha\frac{\langle c,X\rangle}{\|c\|_1}\right).
$$
To minimize this probability, we need to maximize $\langle c,X\rangle/\|c\|_1$. 
We have
$$
\langle c,X\rangle \leq \sum_{i=1}^n |c_i||x_i| \leq \sum_{i=1}^n |c_i|\|X\|_\infty = \|c\|_1 \|X\|_\infty.
$$
If $X\neq 0$, this upper bound is attained by choosing any index $j$ such that $|x_j|=\|X\|_\infty$ and taking $c_j=\operatorname{sign}(x_j)$ and $c_i=0$ for $i\neq j$. If $X=0$, any nonzero $c$ gives $\langle c,X\rangle/\|c\|_1=0$. Therefore
$$
\phi({\mathbb P}_n,\alpha X)=\frac{1}{2}-\frac{1}{\pi}\arctan(\alpha\|X\|_\infty).
$$

Next, for $X\sim {\mathbb P}_n$ and any $t\geq 0$,
$$
{\mathbb P}[\|X\|_\infty\leq t]=\left({\mathbb P}[|X_1|\leq t]\right)^n = \left(\frac{2}{\pi}\arctan t\right)^n,
$$
because $|X_1|$ has distribution function $\frac{2}{\pi}\arctan t$ on $[0,\infty)$. Hence
$$
c({\mathbb P}_n,\alpha)=\int_0^\infty \left(\frac{1}{2}-\frac{1}{\pi}\arctan(\alpha t)\right) d\left(\frac{2}{\pi}\arctan t\right)^n.
$$
Integrating by parts, we obtain
$$
c({\mathbb P}_n,\alpha)=\frac{\alpha}{\pi}\int_0^\infty \frac{1}{1+\alpha^2 t^2}\left(\frac{2}{\pi}\arctan t\right)^n dt.
$$
In particular, for $\alpha=1$ 
$$
c({\mathbb P}_n,1)= \frac{1}{2(n+1)},
$$
which implies that the family does not have exponential one-shot separability. This can be proved by computing the integral, or observing directly that point $Z=(z_1,\dots, z_n)$ is not one-shot separable from $X$ if (i) $|z_j| > \max(|x_1|, \dots, |x_n|)$ and (ii) $z_j$ has the same sign as $x_j$. Because all $z_j, x_1, \dots, x_n$ are i.i.d. with continuous distribution, the probability of event (i) is $\frac{1}{n+1}$, the probability of event (ii) is $1/2$, and these events are independent. Hence, $c({\mathbb P}_n,1)= \frac{1}{2(n+1)}$.
\end{proof}

\subsection{One-shot separability: numerical illustration} \label{sec:one-shot:numerical_example}

In this section, we will assume that $\alpha=1$. Proposition \ref{prop:oneshot} states that if the family ${\mathbb P}=\{{\mathbb P}_1, \dots, {\mathbb P}_n, \dots\}$ is a family of probability measures that satisfies Definition \ref{def:oneshotiid} with some constants $a_{\mathbb P}<\infty$, $c_{{\mathbb P}} \in (0,1)$, then $m$ i.i.d. points from ${\mathbb P}_n$ are one-shot separable (and in particular linearly separable) provided that
$$
m < \sqrt{\frac{\delta}{a_{\mathbb P}}} \left(\frac{1}{\sqrt{c_{\mathbb P}}}\right)^n.
$$  
It is convenient to rewrite this upper bound as
\begin{equation}\label{eq:mboundgen}
m < \sqrt{\frac{\delta}{a_{\mathbb P}}} e^{b_{\mathbb P} n},
\end{equation}  
where
\begin{equation}\label{eq:bpdef}
b_{\mathbb P} = \log \frac{1}{\sqrt{c_{\mathbb P}}} = -\frac{1}{2}\log c_{\mathbb P}. 
\end{equation}
Table \ref{tab2} summarises the values of $a_{\mathbb P}$, $c_{\mathbb P}$, $\frac{1}{\sqrt{c_{\mathbb P}}}$, and $b_{\mathbb P}$ for various families of distributions.

\begin{table*}[tb]
\small
\caption{Summary of the values of $a_{\mathbb P}$, $c_{\mathbb P}$, $\frac{1}{\sqrt{c_{\mathbb P}}}$, and $b_{\mathbb P}$ for various families of distributions}\label{tab2}
\begin{center}
\begin{tabular}{|c|c|c|c|c|c|} 
 \hline
 Family of distributions & $a_{\mathbb P}$ & $c_{\mathbb P}$ & $\frac{1}{\sqrt{c_{\mathbb P}}}$ & $b_{\mathbb P}$ & $c_i(x_i)$\\ 
 \hline
 Uniform in balls (Th. \ref{th:ballknown}) & $0.5$ & $0.5$ & $\sqrt{2}\approx1.4142$ &  $0.3466$ & $c_i=\alpha x_i$\\ 
 \hline
 Uniform in cubes (Prop. \ref{prop:oneshotcube}) & $1$ & $0.6103$ & $1.2800$ & $0.2468$ & No explicit formula\\ 
 \hline
  Uniform in simplices (Prop. \ref{prop:prodsim}) & $e^2n$ & $\frac{e}{4}\approx 0.6796$ & $\frac{2}{\sqrt{e}}\approx 1.2130$ & $0.1931$ & No explicit formula\\
 \hline
  Normal (Prop. \ref{prop:oneshotnormal}) & $1$ & $\frac{1}{\sqrt{2}}\approx 0.7071$ & $\sqrt[4]{2}\approx 1.1892$ & $0.1732$ & $c_i=\alpha x_i$ \\ 
 \hline
  Product exponentials (Prop. \ref{prop:oneshotexp}) & $1$ & $\frac{e}{4}\approx 0.6795$ & $\frac{2}{\sqrt{e}}\approx 1.2130$ & $0.1931$ & $c_i=\frac{\alpha x_i}{1+\alpha x_i}$\\
 \hline
  Product Laplace (Prop. \ref{prop:oneshotdexp}) & $1$ & $0.7872$ & $1.1270$ & $0.1195$ & $c_i=\frac{\sqrt{1+\alpha^2 x_i^2}-1}{\alpha x_i}$ \\
 \hline
  Product Pareto, $\gamma=1$ (Prop. \ref{prop:prodpar}) & $1$ & $0.7339$ & $1.1673$ & $0.1547$ & No explicit formula\\
 \hline
\end{tabular}
\end{center}  
\end{table*}

The smaller value $c_{\mathbb P}$, the larger is $b_{\mathbb P}$, the faster the bound \eqref{eq:mboundgen} grows with $n$, hence more points are linearly separable with high probability. We can see that out of the listed distributions, the uniform distribution in a ball has the best separability properties, while the product of Laplace distributions - the worst ones. 

Table \ref{tab3} lists the upper bounds for $m$ in \eqref{eq:mboundgen} for different distributions for $\delta=0.01$ and various dimensions $n$.

\begin{table*}[tb]
\caption{The upper bounds for $m$ in \eqref{eq:mboundgen} for different distributions for $\delta=0.01$ and various dimensions $n$}\label{tab3}
\begin{center}
\begin{tabular}{ |c|c|c|c|c|c|} 
 \hline
 Family of distributions & $n=10$ & $n=30$ & $n=50$ & $n=100$ & $n=200$ \\ 
 \hline
 Uniform in balls (Th. \ref{th:ballknown}) & $4.52$ & $4,634$ & $4.7 \cdot 10^6$ &  $1.6 \cdot 10^{14}$ & $1.8 \cdot 10^{29}$ \\ 
 \hline
 Uniform in cubes (Prop. \ref{prop:oneshotcube}) & $1.18$ & $164$ & $22,935$ & $5.2 \cdot 10^9$ & $2.8 \cdot 10^{20}$ \\ 
 \hline
  Uniform in simplices (Prop. \ref{prop:prodsim}) & $0.08$ & $2.21$ & $81$ & $9 \cdot 10^5$ & $1.6 \cdot 10^{14}$ \\
 \hline
  Normal (Prop. \ref{prop:oneshotnormal}) & $0.57$ & $18$ & $579$ & $3.4 \cdot 10^6$ & $1.1 \cdot 10^{14}$ \\ 
 \hline
  Product exponentials (Prop. \ref{prop:oneshotexp}) & $0.69$ & $32$ & $1,563$ & $2.4 \cdot 10^7$ & $6.0 \cdot 10^{15}$ \\
 \hline
  Product Laplace (Prop. \ref{prop:oneshotdexp}) & $0.33$ & $3.6$ & $40$ & $15,623$ & $2.4 \cdot 10^9$ \\
 \hline
  Product Pareto (Prop. \ref{prop:prodpar}) & $0.47$ & $10.4$ & $229$ & $523,207$ & $2.74 \cdot 10^{12}$ \\
 \hline
\end{tabular}
\end{center}  
\end{table*}

We can see that for the uniform distribution in the $50$-dimensional ball, millions of points are linearly separable with probability over $99\%$. In dimension $n=100$, this effect can be observed for most of the listed distributions. In dimension $n=200$, billions of points from any of the listed distributions are linearly separable with high probability. 




\begin{figure*} [tb]
\centering
\includegraphics[width=0.99\textwidth]{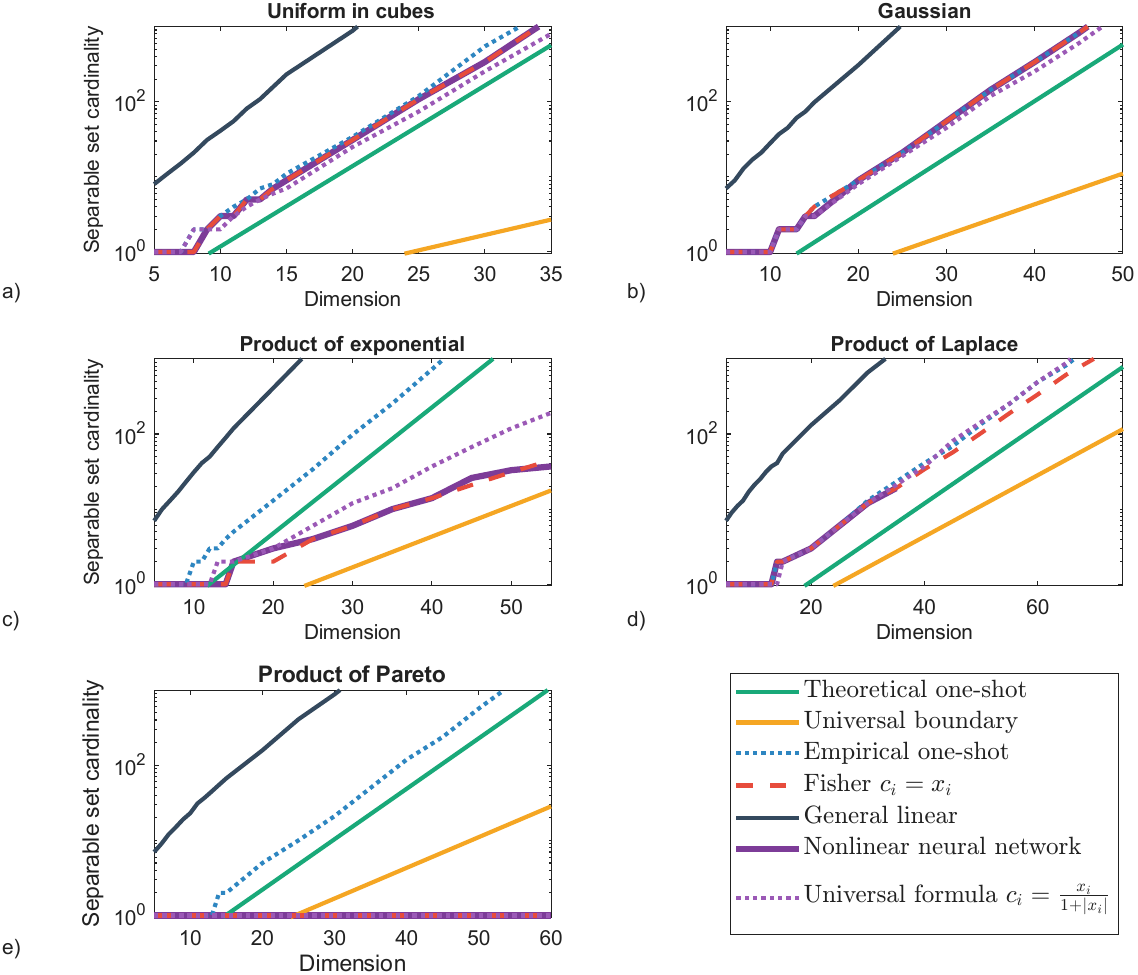}
\caption{
The number of points that are separable with probability 99\% for five distributions: a) uniform in $[-1,1]^n$, b) Gaussian (normal), c) product of exponentials with rate $\lambda=1$, d) product of Laplace distributions with $b=1$, and e) product of Pareto distributions with $\gamma=1$. Each panel presents graphs for several models: theoretical one-shot separability based on values from Table~\ref{tab2} and formula~\eqref{eq:mboundgen}; universal boundary defined in Cor.~\ref{cor:logprod}; empirical one-shot separability based on formulae for $c_i(x_i)$ from Table~\ref{tab2}
and from numerically tabulated $\psi_\mu(x) = \inf_{c\in {\mathbb R}} {\mathbb E}[\exp(c(z-x))]$, for which no explicit formula is available; empirical Fisher separability defined by  $c_i=x_i$; general linear separability computed by testing convexity of the point set via standard linear programming; a neural network trained as per Theorem~\ref{thm:learning_one_shot}; and the universal model based on Theorem~\ref{th:logprod}. Further details about experiments and the source code used to produce these plots can be accessed via the link  \url{ https://github.com/Mirkes/OneShotSeparabilityTheorem}.}
\label{Fig:probsepall}
\end{figure*}


\section{Conclusion}\label{sec:conclusion}

In this paper we presented a formal framework for theoretical assessment and analysis of the phenomenon of zero- and one-shot learning. At the heart of this framework is the notion of \emph{one-shot separability} (Definition~\ref{def:oneshotiid}) tailored specifically for the analysis of modern zero- and one-shot learning paradigms such as CLIP~\cite{radford2021learning}. The notion sits strictly between classical linear separability and the more restrictive Fisher separability \cite{gorban2021high}, \cite{Gorbetal2018}. It retains the operational advantage of Fisher separability in that a separating hyperplane for any point can be constructed from the point alone, without knowledge of the remaining sample. Yet, it enables dealing with distribution families on which Fisher separability provably fails (cf.\ Example~\ref{ex:logprod}).
 
Our central technical result, Theorem~\ref{th:linear-oneshot}, establishes that exponential $\alpha$-one-shot separability is both necessary and sufficient for $\alpha$-linear separability of exponentially many i.i.d.\ points.  Proposition~\ref{prop:oneshotperturb} further shows that this property is stable under multiplicative perturbations of distributions, so one-shot separability for a known reference family transfers to any family majorised by it; in particular, separation procedures designed for a tractable proxy distribution remain valid under model misspecification within a bounded tolerance.
 
Using this framework we resolved several open cases. For arbitrary product distributions with identical non-constant non-negative components, Theorem~\ref{th:oneshotprod} together with Corollary~\ref{cor:nonneg} establishes exponential one-shot separability with an explicit rate. Prior to this work, an answer to the question of  linear separability of exponentially many points sampled from such distributions was not known. For products of (possibly non-identical) log-concave distributions we proved exponential one-shot separability with a \emph{universal} constant.  Crucially, in the context of exponential one-shot separability, we presented a single universal separating map~\eqref{eq:halpha-def-short} defining a separating hyperplane for every product log-concave distribution simultaneously (Theorem~\ref{th:logprod}).

\begin{figure*}[tb] 
\centering
\includegraphics[width=0.8\textwidth]{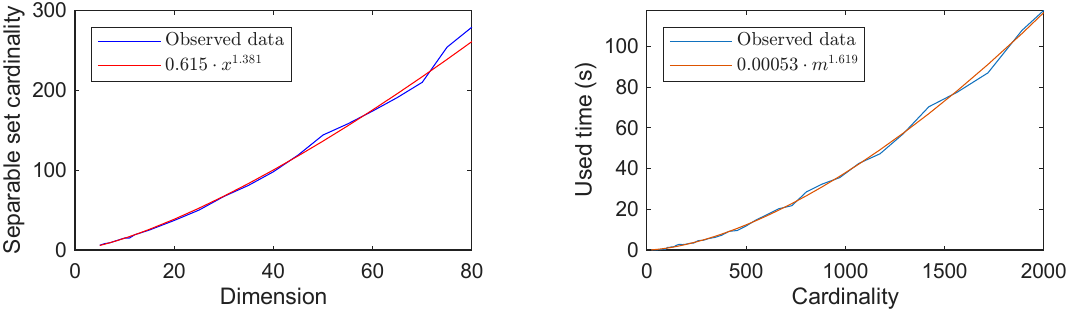}
\caption{Left panel presents observed and approximated growth of the number of linearly separable points for Cauchy distribution as a function of dimension. Right panel shows the time needed to test linear separability of sets of points as a function of their cardinality.
\label{Fig:CauchyTime}}
\end{figure*}

For general (not necessarily product) log-concave distributions, we combined the halfspace-depth bound of Brazitikos--Giannopoulos--Pafis~\cite{MR4685699} with the recent affirmative resolution of Bourgain's hyperplane conjecture by Klartag and Lehec~\cite{MR4956618} to establish exponential one-shot separability with a universal constant (Theorem~\ref{th:logconc}). To the best of our knowledge, this is the first time the slicing problem has been used to obtain dimension-free separability guarantees in high-dimensional learning.

When no analytical handle on the data distribution is available, Theorem~\ref{thm:learning_one_shot} shows that one-shot separability is nevertheless \emph{learnable}: a neural-network-parameterised family of separating maps trained by empirical risk minimisation on $N$ samples achieves the expected one-shot separation error up to a VC-type residual. This gives a distribution-agnostic counterpart to the closed-form constructions of separating hyperplanes. We also show (Theorem \ref{thm:lower_bound_one_shot}) that guaranteed learning to separate exponentially many points requires exponentially large training sets. This clarifies earlier empirical suggestions on the volume of data needed to build high-quality and high-capacity zero-shot learning models (cf. \cite{udandarao2024no}) when  underlying distributions are unknown.

The left panel of Figure~\ref{Fig:CauchyTime} illustrates Proposition~\ref{prop:oneshotcauchy} in that the number of linearly separable points grows slower than a polynomial of the second degree (empirically observed degree is $1.381$). The right panel of Figure~\ref{Fig:CauchyTime} shows the  time spent on checking linear (not necessarily one-shot) separability of the set of points as a function of the number of points tested.  In contrast to this, the complexity of testing  one-shot separability grows linearly with data.

Our experiments summarized in Figure \ref{Fig:probsepall} showed that neural networks demonstrated good results for three distributions: uniform in cubes, Gaussian and product of exponentials. For the product of Laplace distributions, this approach works for small dimensions (below 35). For higher dimensions, the numbers of not separable pairs after models' initializations were extremely small, and consequently,  training was not efficient. This confirms previously reported empirical observation \cite{udandarao2024no} that huge training sets may indeed be needed to learn one-shot separability from data in high dimension.  Remarkably, our universal formula was largely on par and in some cases significantly outperformed neural-net-based solutions. Furthermore, its shape is sigmoid and coincides with activation functions proposed and studied in \cite{gorban1998neuroinformatics} (see also a more recent work  \cite{boulle2020rational}).

Taken together, these results provide a quantitative explanation for the empirical success of CLIP-style architectures and other one-shot mechanisms~\cite{vinyals2016matching,romera2015embarrassingly,pourpanah2022review}: for a broad class of distributions, in any dimension $n$, an exponentially long list of candidate labels can be associated with novel inputs through a single inner product against a fixed reference, with failure probability decaying exponentially in $n$, under relevant assumptions.  Numerical illustrations confirm our theory and suggest that the regime in which one-shot separability ``switches on'' is reached at moderate, empirically relevant dimensions.
 
Several questions remain open.  As  stated in Section~\ref{sec:one-shot:general_log_concave}, it would be interesting to determine a sharp bound on the universal constant $c^*$ in Theorem~\ref{th:logconc} together with an explicit construction of the corresponding separating hyperplane. Resolving this would require, on the one hand, an effective version of the Klartag--Lehec bound~\cite{MR4956618} on the isotropic constant, and, on the other, a uniform analogue of the explicit map~\eqref{eq:halpha-def-short} beyond the product setting. Recent work of Brazitikos and Chasapis~\cite{brazitikos2025sharp} confirms our earlier conjecture from~\cite{MR4524330} that, for symmetric log-concave distributions on $\mathbb{R}$, the Laplace distribution is extremal for $c_\mu(1)$. This result can be  extended to every $\alpha\in(0,1]$, but whether the same is true without symmetry is unclear. Finally, the learnability bound of Theorem~\ref{thm:learning_one_shot} treats the architecture class of neural networks considered in the statement in its full generality. Obtaining tighter, architecture-specific bounds could be a  direction for future work.


\section*{Acknowledgment}

IT and EM were supported by the RScF grant No. 25-71-30008.

\revision{The authors are grateful to Alexander Panchenko, Ilseyar Alimova, Elisei Rykov, and Ekaterina Solodnyova for their enormous help with numerical experiments for this work.} 

\bibliographystyle{elsarticle-harv}
\bibliography{sepref}

\end{document}